%% file: arxiv.tex
\pdfoutput=1
\documentclass[letterpaper]{article} 
\usepackage[preprint]{aaai2027}
\usepackage[hyphens]{url}  
\usepackage{graphicx} 
\usepackage{natbib}  
\usepackage{caption} 
\usepackage{algorithm}
\usepackage{algorithmic}

\usepackage{newfloat}
\usepackage{listings}
\DeclareCaptionStyle{ruled}{labelfont=normalfont,labelsep=colon,strut=off} 
\floatstyle{ruled}
\newfloat{listing}{tb}{lst}{}
\floatname{listing}{Listing}

\usepackage{booktabs}

\usepackage{amsmath}
\usepackage{amssymb}
\usepackage{amsthm}
\usepackage{multirow}
\usepackage{makecell}
\usepackage{xcolor}
\usepackage{colortbl}
\usepackage{tcolorbox}
\usepackage{pifont}
\usepackage{siunitx}
\usepackage{enumitem}
\tcbuselibrary{skins,breakable}
\tcbset{takeawaybox/.style={
  enhanced,
  breakable,
  colback=white,
  colframe=black,
  boxrule=0.4pt,
  arc=1pt
}}

\theoremstyle{plain}
\newtheorem{theorem}{Theorem}
\newtheorem{lemma}{Lemma}

\newtheorem{corollary}{Corollary}
\theoremstyle{definition}
\newtheorem{assumption}{Assumption}

\def\BibTeX{{\rm B\kern-.05em{\sc i\kern-.025em b}\kern-.08em
    T\kern-.1667em\lower.7ex\hbox{E}\kern-.125emX}}

\title{AAFT: Anatomy-Aware Federated Fine-Tuning for \\ Communication-Efficient VLM Adaptation}
\author {
    Weiying Zheng\textsuperscript{\rm 1},
    Pengxin Guo\textsuperscript{\rm 1},
    Zhiqi Yu \textsuperscript{\rm 1}, 
    Jinkai Zheng, \textsuperscript{\rm 2}, 
    Mengting Liu, \textsuperscript{\rm 3} \corresponding, 
    Liangqiong Qu \textsuperscript{\rm 1}\corresponding
}
\affiliations {
    \textsuperscript{\rm 1}The University of Hong Kong,\\
    \textsuperscript{\rm 2}Hangzhou Dianzi University,
    \textsuperscript{\rm 3}SUN YAT-SEN UNIVERSITY,\\
    weiyingzheng@connect.hku.hk,
    liumt55@mail.sysu.edu.cn,
    lianggqu@hku.hk}

\begin{document}

\maketitle

\input{sec/0_abstract}

\input{sec/1_intro}

\input{sec/2_related_work}

\input{sec/3_empirical_study}

\input{sec/4_framework}

\input{sec/5_experiment}

\input{sec/6_conclusion}

\section*{Acknowledgments}
This study was supported by the National Natural Science Foundation of China (62306253, 62671639), the Early Career Fund (27207025), the Joint Research Scheme (JRS) under the National Natural Science Foundation of China (NSFC) and the Research Grants Council (RGC) of Hong Kong (N HKU7109/26), and the Guangdong Natural Science Fund-General Program (2024A1515010233).

\bibliography{aaai2027}

\newpage
\input{sec/supp}

\end{document}

%% file: sec/0_abstract.tex
\begin{abstract}
Federated fine-tuning offers a privacy-preserving way to adapt Vision-Language Models (VLMs), but its prohibitive communication overhead remains a pressing challenge. Existing communication-efficient FL methods treat parameter reduction as an isolated optimization problem, applying uniform compression or static selection rules that ignore the internal adaptation dynamics of VLMs. We challenge this view and ask: can federated communication be allocated according to which VLM modules are actually adapting, how important they are for downstream performance, and when their updates become redundant? To answer this question, we conduct an empirical study of federated VLM fine-tuning and reveal three consistent asymmetries: adaptation concentrates in deeper layers, attention value projections and FFN up-projections are more performance-critical, and LoRA $A$ matrix stabilizes earlier than $B$ matrix. Guided by these findings, we propose \textbf{Anatomy-Aware Federated Fine-Tuning (AAFT)}, a communication-efficient framework that aligns communication with module-level adaptation dynamics. AAFT uses Dual-Factor Stability Gating to identify stable modules, Adaptive Asynchronous Freezing to stop synchronizing redundant updates, and Energy-Preserving Rank Slicing to remove unnecessary LoRA ranks while preserving dominant parameter energy. Experiments on comprehensive multimodal federated benchmarks show that AAFT reduces average communication overhead by 63\% compared with full LoRA transmission, while matching or improving baseline performance.
\end{abstract}

%% file: sec/1_intro.tex
\section{Introduction}
\label{sec:intro}
Large Vision-Language Models (VLMs)~\cite{team2023gemini,bai2023qwen,liu2023visual,zhang2024vision} are increasingly pivotal for multimodal tasks, yet domain adaptation often relies on siloed data due to privacy and proprietary constraints. Federated Learning (FL)~\cite{kairouz2021advances,li2021model,guo2025new,guo2025exploring,zheng2025fedvlmbench,zhang2025subspace,zhang2026geometryaware} offers a collaborative solution without sharing raw data, but remains critically constrained by communication costs~\cite{wang2022accelerating,zhang2026coupled} given the massive scale of VLMs. Even with Low-Rank Adaptation (LoRA)~\cite{hu2021lora}, repeatedly synchronizing updates across rounds is still expensive in bandwidth-constrained healthcare~\cite{johnson2019mimic,guan2024federated,pfitzner2021federated} and edge~\cite{wang2019adaptive,yu2021toward} networks.

Current communication-efficient FL methods reduce transmitted parameters via uniform compression (e.g., quantization or sparsification)~\cite{hu2025fedqlora,singhal2025fed,yi2024fedcomloc,liu2025ecolora,kuo2024federated} or through static parameter‑selection rules~\cite{guo2025selective,sun2024improving}. While effective in general FL settings, these methods largely share a common limitation: they treat communication reduction in FL as an \textbf{isolated optimization problem}, divorced from the VLM's intrinsic adaptation mechanisms. This black-box treatment is not well aligned with VLM fine-tuning because it overlooks the inherent modularity of VLMs. A VLM is not a uniform parameter block, but a structured system composed of functionally distinct modules, including Attention query/key/value projections and feed-forward networks (FFNs) up-/down-projections. These components play different roles in representation learning and domain adaptation, and can differ substantially in adaptation capacity and convergence behavior during federated fine-tuning. Existing methods, however, fail to consider \textit{which} VLM components are truly adapting, \textit{how} they adapt, and \textit{when} their adaptation remains communication-worthy during federated fine-tuning. Consequently, existing methods tend to over-compress critical modules, degrading downstream performance, while wasting bandwidth on redundant or already-stabilized components.
\begin{figure*}[t] 
    \centering
    \includegraphics[width=0.9\textwidth]{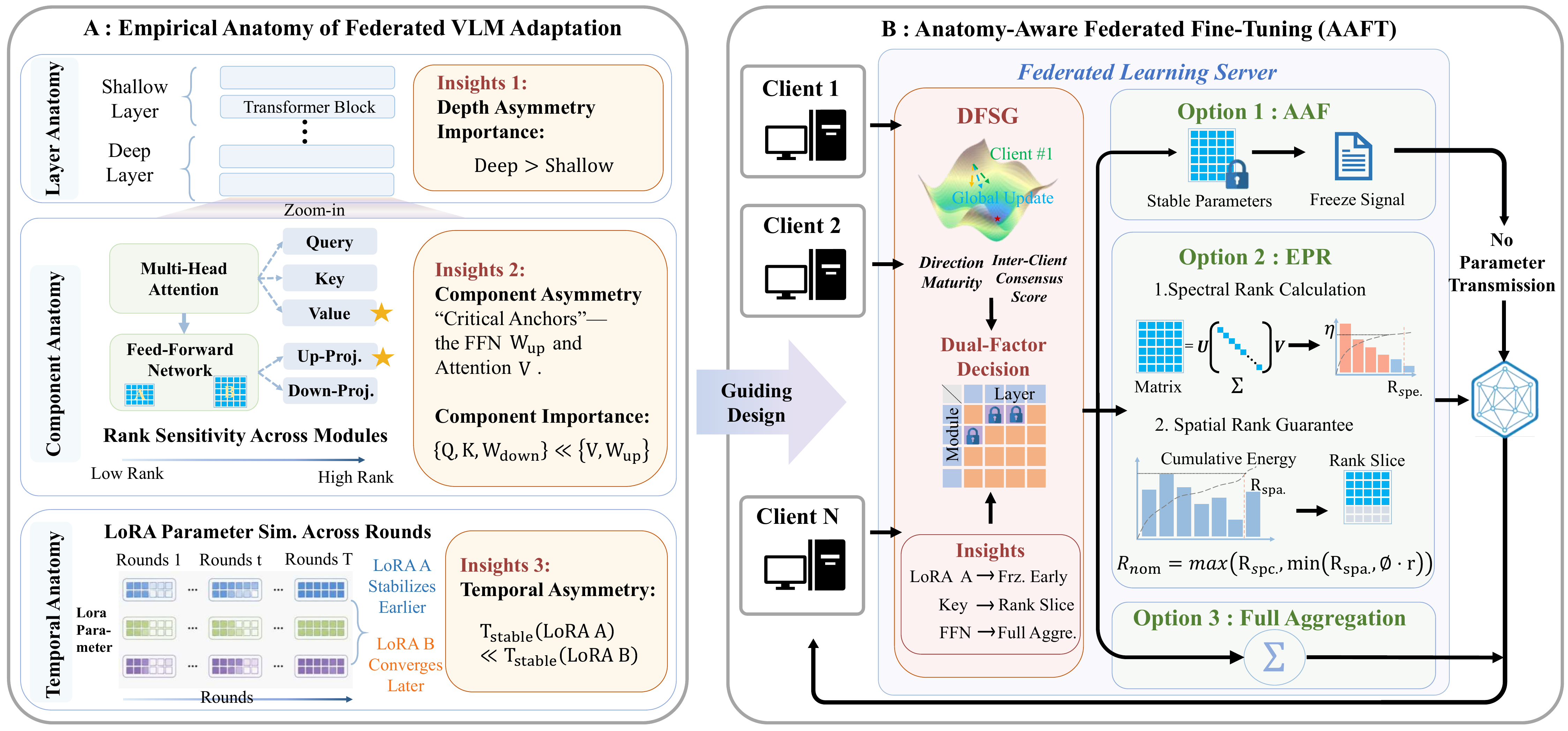}
\caption{Overview of Anatomy-Aware Federated Tuning (AAFT). Motivated by our anatomy observations (three insights), AAFT introduces three coordinated mechanisms. Dual-Factor Stability Gating (DFSG) monitors module stability to determine when communication can be reduced. It then activates Adaptive Asynchronous Freezing (AAF) to remove temporal redundancy and applies Energy-Preserving Rank Slicing (EPR) to progressively reduce spatially redundant LoRA ranks.} 
\label{Fig:overview} 
\end{figure*}

To break this bottleneck, we argue that efficient communication reduction strategies must be intrinsically aligned with the VLM's own adaptation mechanisms, which requires a deep understanding of its internal dynamics.
Thus, we first perform a systematic empirical anatomy of VLM federated fine-tuning. Rather than using ablation merely as a diagnostic tool, we use it to identify communication-relevant redundancy for algorithm design. Specifically, we analyze FL VLM adaptation along two axes. The first is a \emph{spatial} axis, covering layer-, module-, and component-level sensitivity. The second is a \emph{temporal} axis, tracking the evolution of LoRA factors across communication rounds. Our anatomy yields three core insights (Fig.~\ref{Fig:overview} and Sec.~\ref{sec:empirical_study}). First, federated VLM adaptation is \textbf{depth-asymmetric}: deeper layers account for a larger portion of the adaptation. Second, federated VLM adaptation is \textbf{component-asymmetric}: the Value ($V$) projections in the Attention module and the FFN up-projections ($W_{up}$) are the primary contributors to domain adaptation and strongly affect downstream performance, whereas other modules exhibit considerable redundancy. Third, LoRA updates are \textbf{temporally asymmetric}: the LoRA $A$ matrix stabilizes early, while the LoRA $B$ matrix continues to adapt throughout training. 

Guided by these anatomical observations, we propose Anatomy-Aware Federated Fine-tuning (\textbf{AAFT}) (Fig.~\ref{Fig:overview}), a communication-efficient framework for federated VLM fine-tuning. Moving beyond black-box compression, AAFT seamlessly integrates three coordinated mechanisms tailored to our empirical findings. The core of AAFT is \textbf{Dual-Factor Stability Gating (DFSG)}, which identifies whether a module is sufficiently stable by evaluating both inter-client consensus and directional maturity. Once stability is detected, DFSG activates two complementary strategies: \textbf{Adaptive Asynchronous Freezing (AAF)} and \textbf{Energy-Preserving Rank Slicing (EPR)}. Specifically, AAF leverages depth-asymmetry (Insight i) and temporal asymmetry (Insight iii) to cease the transmission of stabilized components. In parallel, EPR progressively reduces spatial rank redundancy by slicing LoRA $B$ matrices based on energy-retention criteria. {We further provide a controlled-error interpretation, showing that AAFT incurs only a
controlled stationarity penalty relative to FedAvg.}
In summary, our contributions are:
\begin{enumerate}
    \item We perform the first unified empirical anatomy of VLM federated fine-tuning, revealing depth, component, and temporal asymmetries that expose communication-relevant redundancy in VLM adaptation.
    \item We propose AAFT, a novel anatomy-aware framework that reframes communication-efficient federated VLM tuning from uniform parameter reduction to adaptation-aligned synchronization. AAFT moves beyond black-box compression by aligning FL communication strategies with VLM module-level adaptation dynamics, and integrates stability-aware asynchronous freezing with energy-preserving rank slicing to reduce both synchronization redundancy and rank-capacity redundancy. 
    \item  We validate AAFT on multimodal FL benchmarks, achieving over 63\% average communication savings over full LoRA transmission while matching or exceeding the baseline performance.

\end{enumerate}

%% file: sec/2_related_work.tex
\begin{figure*}[t]
  \centering
  \begin{minipage}[b]{0.32\textwidth}
    \centering
    \includegraphics[width=0.95\linewidth]{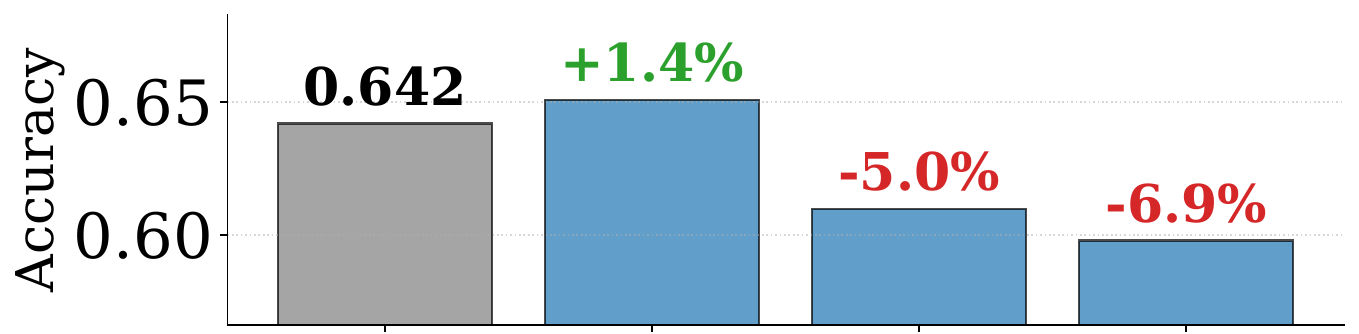}
    {\footnotesize (a) Layer-wise (IID)\par}
  \end{minipage}
  \hfill
  \begin{minipage}[b]{0.32\textwidth}
    \centering
    \includegraphics[width=0.95\linewidth]{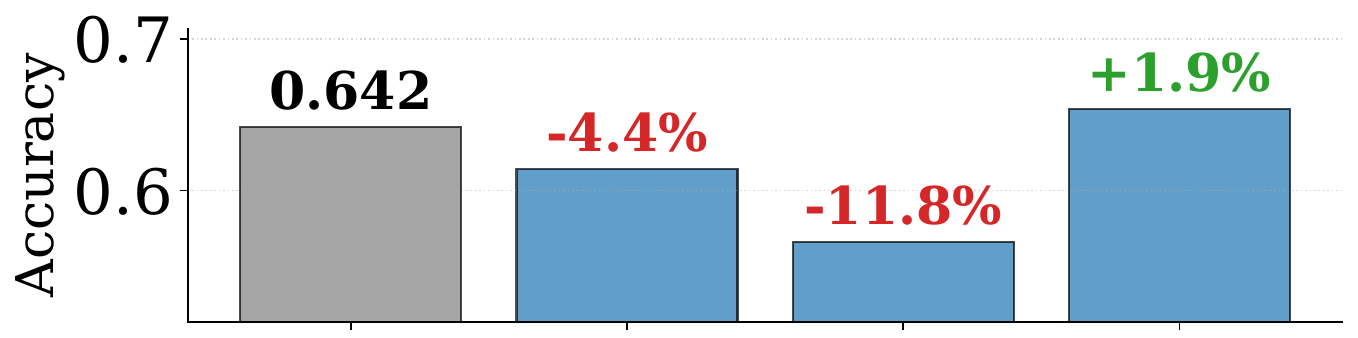}
    {\footnotesize (b) Module-wise (IID)\par}
  \end{minipage}
  \hfill
  \begin{minipage}[b]{0.32\textwidth}
    \centering
    \includegraphics[width=0.95\linewidth]{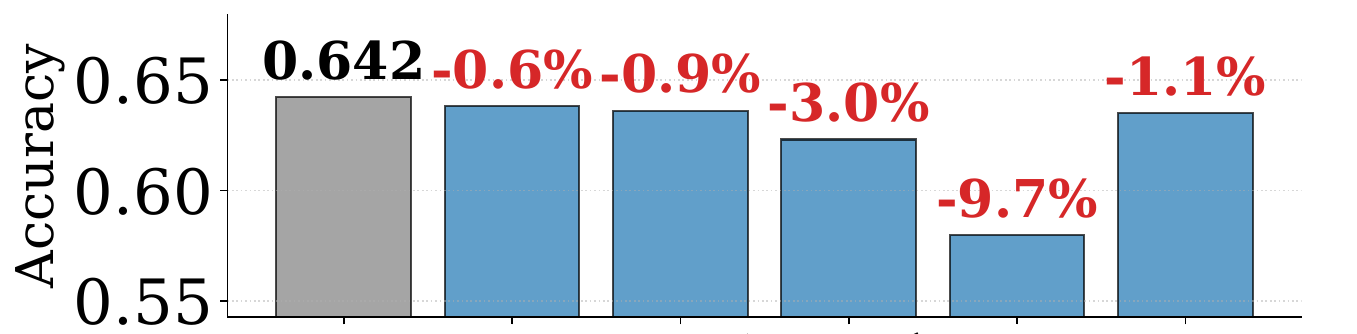}
    {\footnotesize (c) Component-wise (IID)\par}
  \end{minipage}

  \begin{minipage}[b]{0.32\textwidth}
    \centering
    \includegraphics[width=0.95\linewidth]{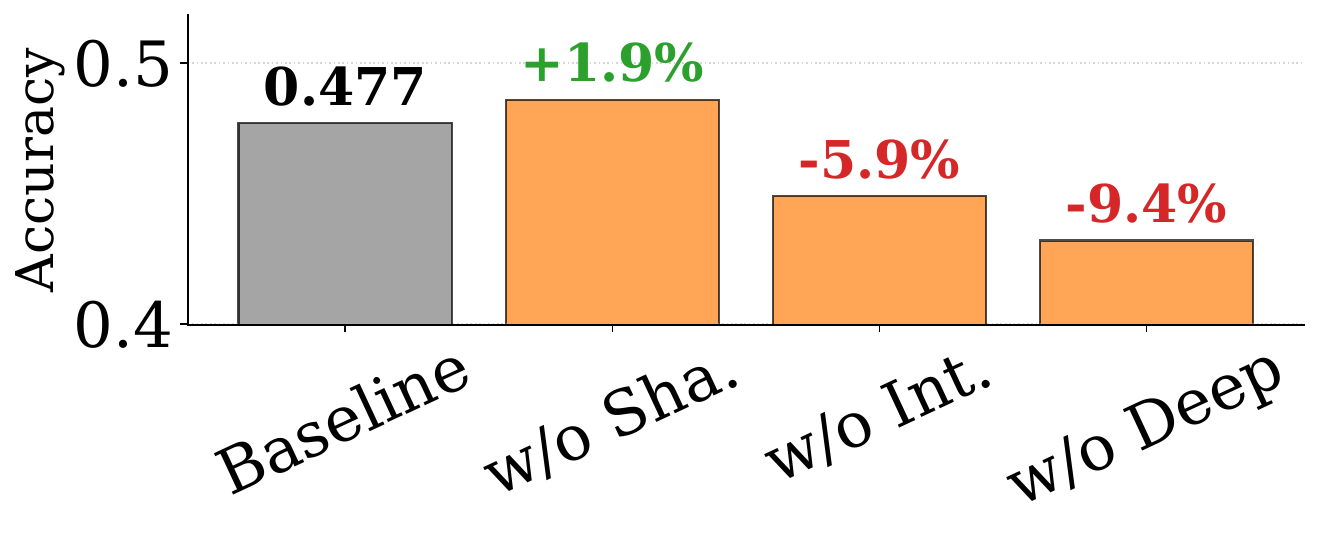}
    {\footnotesize (d) Layer-wise (Non-IID)\par}
  \end{minipage}
  \hfill
  \begin{minipage}[b]{0.32\textwidth}
    \centering
    \includegraphics[width=0.95\linewidth]{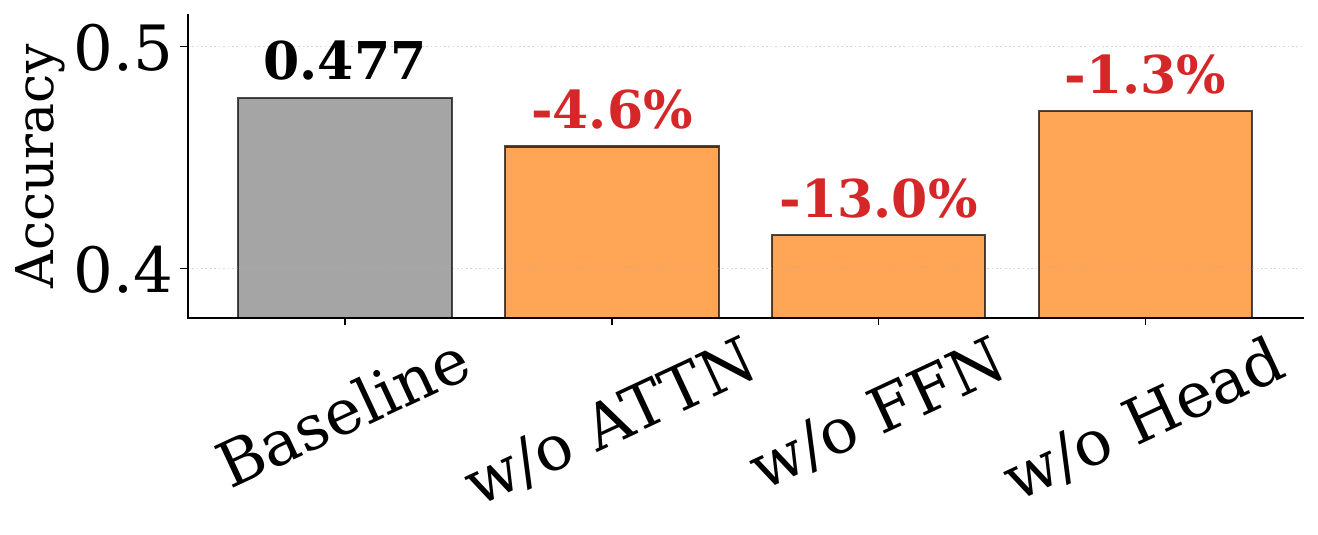}
    {\footnotesize (e) Module-wise (Non-IID)\par}
  \end{minipage}
  \hfill
  \begin{minipage}[b]{0.32\textwidth}
    \centering
    \includegraphics[width=0.95\linewidth]{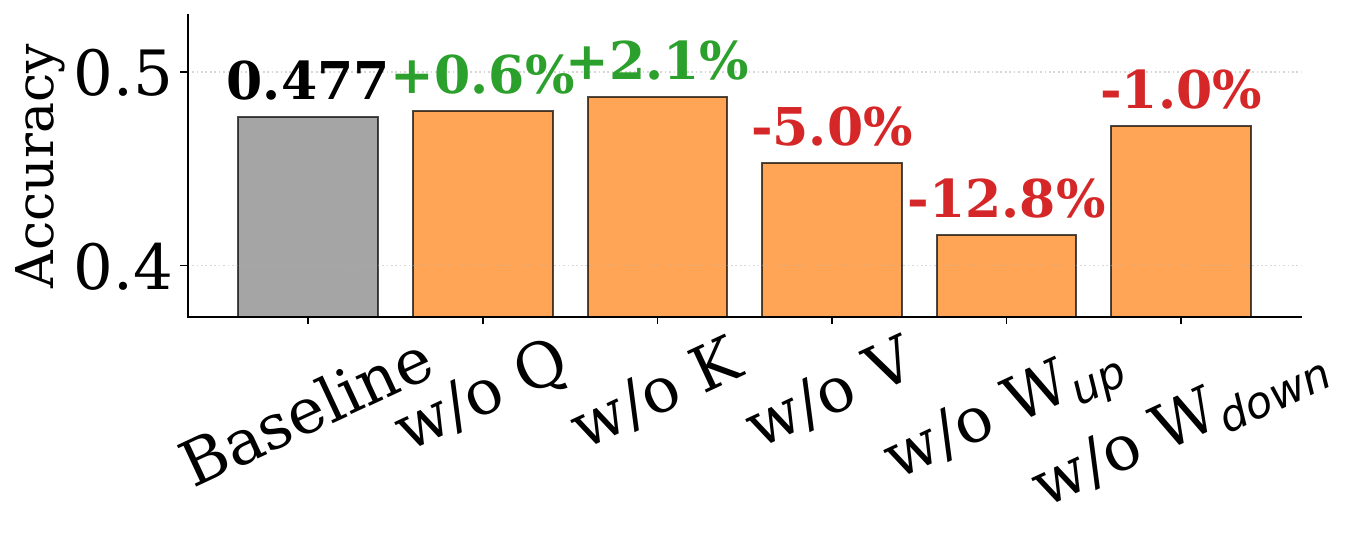}
    {\footnotesize (f) Component-wise (Non-IID)\par}
  \end{minipage}
  
  \caption{\textbf{Empirical ablation in federated VLM Fine-tuning.} Experiments are evaluated on Fed-FGVC dataset under IID (a-c) and Non-IID (d-f) settings. "w/o" indicates the corresponding parameters are frozen during FL fine-tuning. (a)(d) Layer-wise fine-tuning. (b)(e) Module-wise fine-tuning. (c)(f) Component-wise fine-tuning. \textbf{Key finding:} VLM fine-tuning is inherently depth-asymmetric. The FFN up-projection ($W_{up}$) and Attention value ($V$) matrices serve as critical structural anchors.}
  \label{fig:ablation_different_granularity}

\end{figure*}

\section{Related Work}
\label{sec:related-work}

\noindent\textbf{Parameter-Efficient Fine-Tuning.}
Parameter-efficient fine-tuning (PEFT) adapts foundation models by updating only a small subset of parameters while preserving strong performance~\cite{han2024parameter}. Among existing PEFT methods~\cite{fu2023effectiveness,ding2023parameter,xu2026parameter,zhang2023adalora,sarfi2025communication}, LoRA~\cite{hu2021lora} is widely used for its simplicity, low training overhead, and zero additional inference cost. LoRA-style methods have been extended to VLMs~\cite{zanella2024low,wang2025vision,nguyen2024flora} and federated learning~\cite{cho2024heterogeneous,bai2024federated,yi2023pfedlora}. However, existing LoRA-based FL mainly reduces trainable parameters, leaving communication redundancy in federated VLM fine-tuning underexplored.

\noindent\textbf{Communication-Efficient Federated Fine-Tuning.}
Existing communication-efficient FL methods reduce transmission through quantization, sparsification, or selective communication of LoRA factors~\cite{kuo2024federated,liu2025ecolora,singhal2025fed,yi2024fedcomloc,hu2025fedqlora,sun2024improving,guo2025selective}. FedSA-LoRA exploits A/B asymmetry for selective aggregation, while FLASC and Fed-SB use sparse transmission and structured low-rank parameterization, respectively. AAFT introduces a different anatomy-aware allocation principle: module-level spatial sensitivity and temporal stability jointly determine when to stop synchronization and where to preserve rank capacity.

%% file: sec/3_empirical_study.tex
\section{Empirical Anatomy of \\ Federated VLM Adaptation}
\label{sec:empirical_study}

\begin{figure*}[t]
  \centering
 \begin{minipage}[t]{0.18\textwidth}
    \centering
    \includegraphics[width=\linewidth]
    {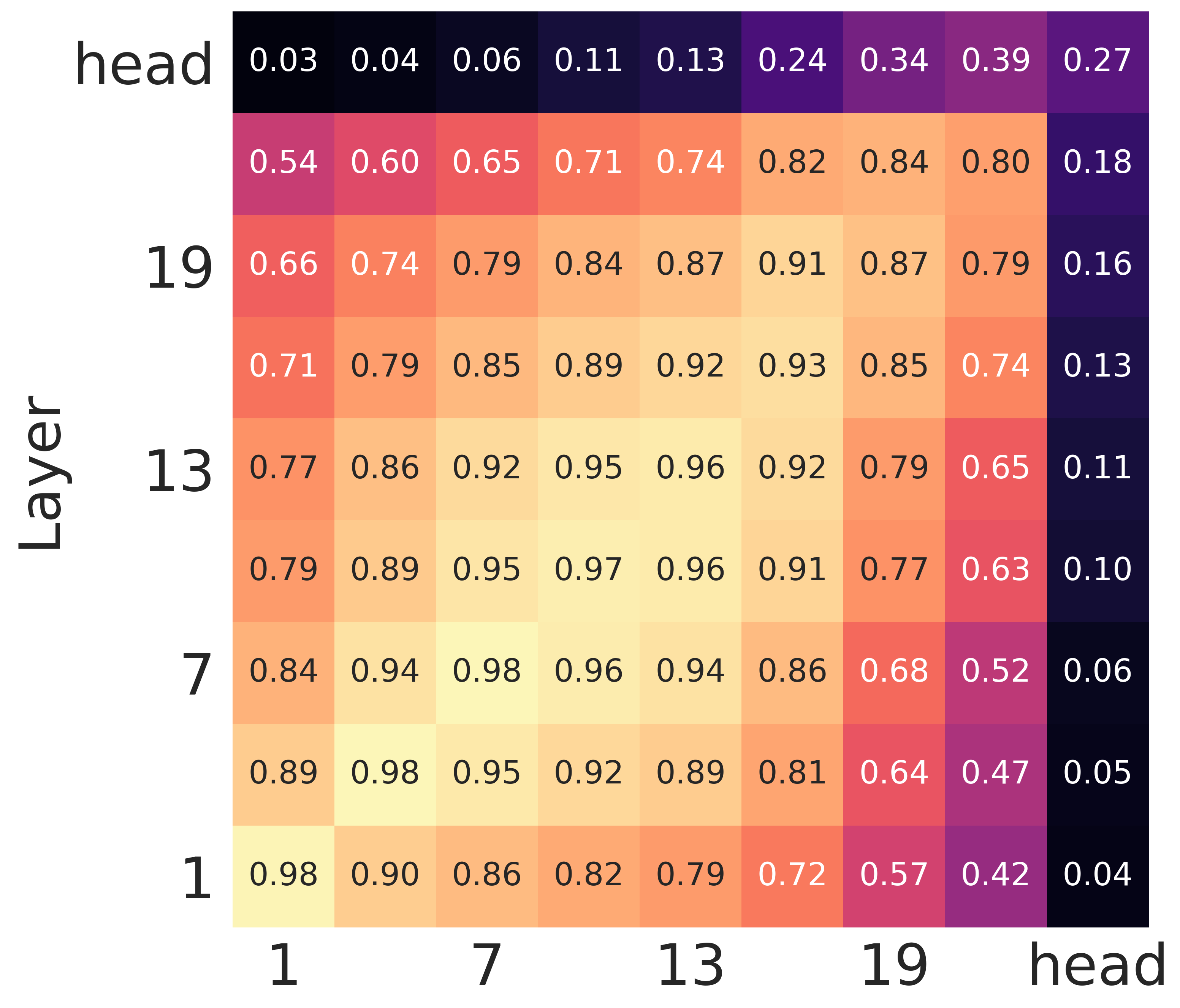}
    {\footnotesize (a) Layer-wise CKA\par}
    \end{minipage}
  \raisebox{1.5\baselineskip}[0pt][0pt]{%
    \includegraphics[height=0.1\textwidth]{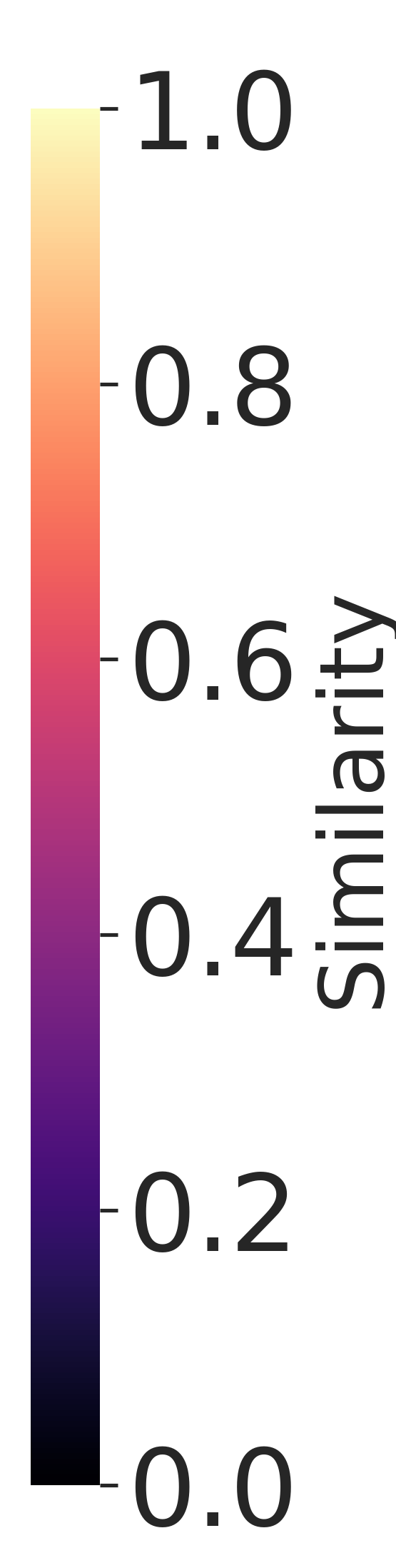}
  }
  \hfill
  \begin{minipage}[t]{0.25\textwidth}
    \centering
    \includegraphics[width=\linewidth]
    {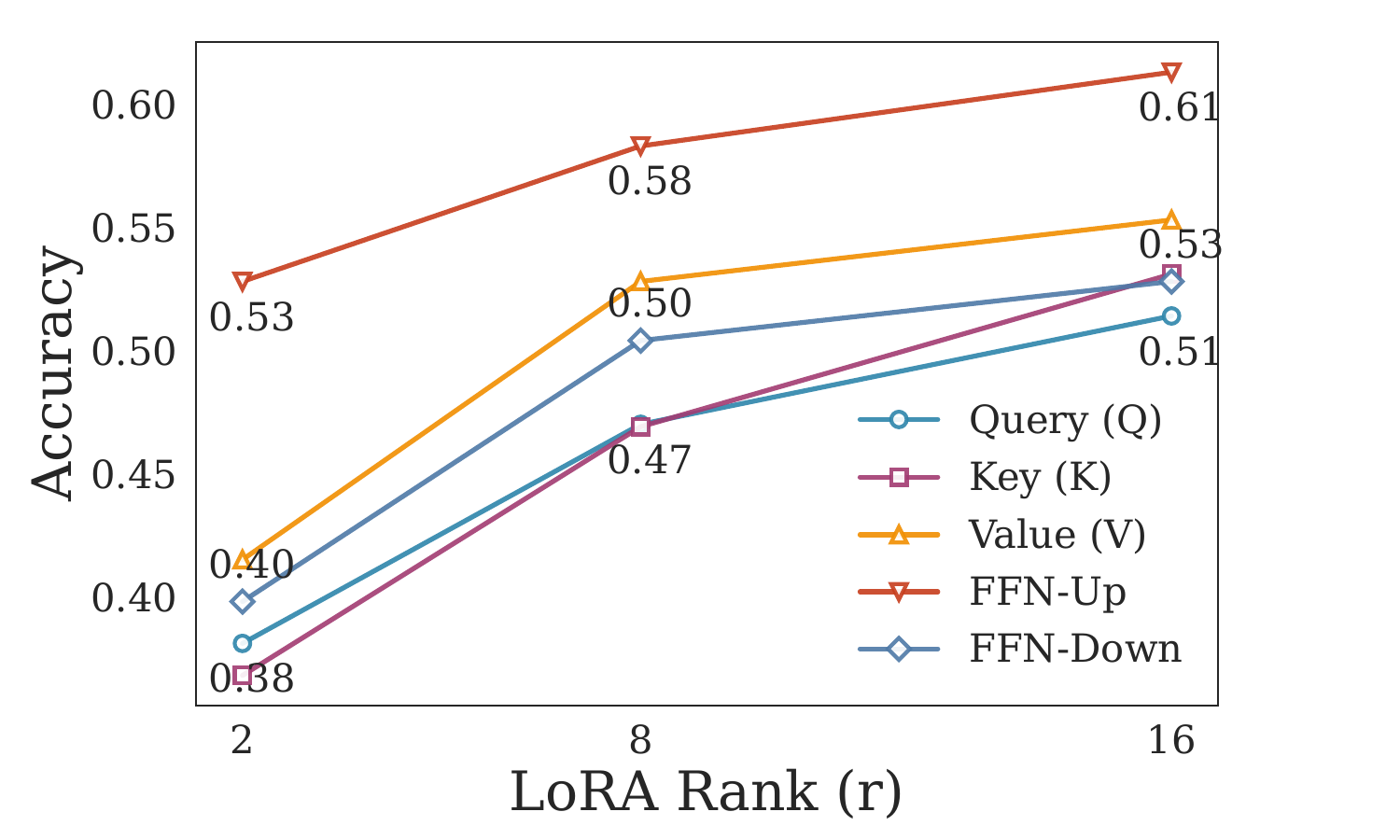}
    {\footnotesize (b) Rank sensitivity\par}
  \end{minipage}
  \hfill
  \begin{minipage}[t]{0.25\textwidth}
    \centering
    \includegraphics[width=\linewidth]
    {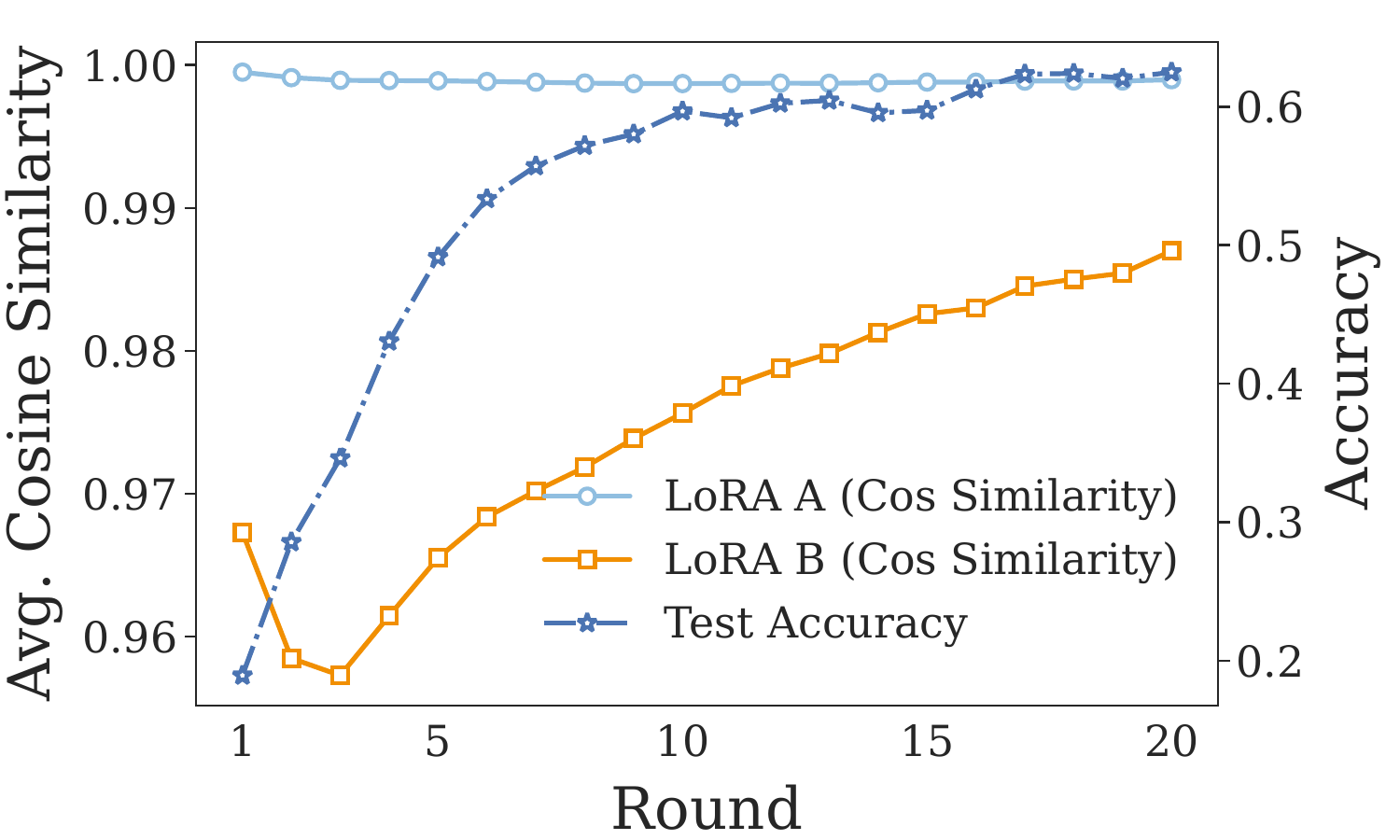}
    {\footnotesize (c) Cosine similarity\par}
  \end{minipage}
  \hfill
  \begin{minipage}[t]{0.25\textwidth}
    \centering
    \includegraphics[width=\linewidth]
    {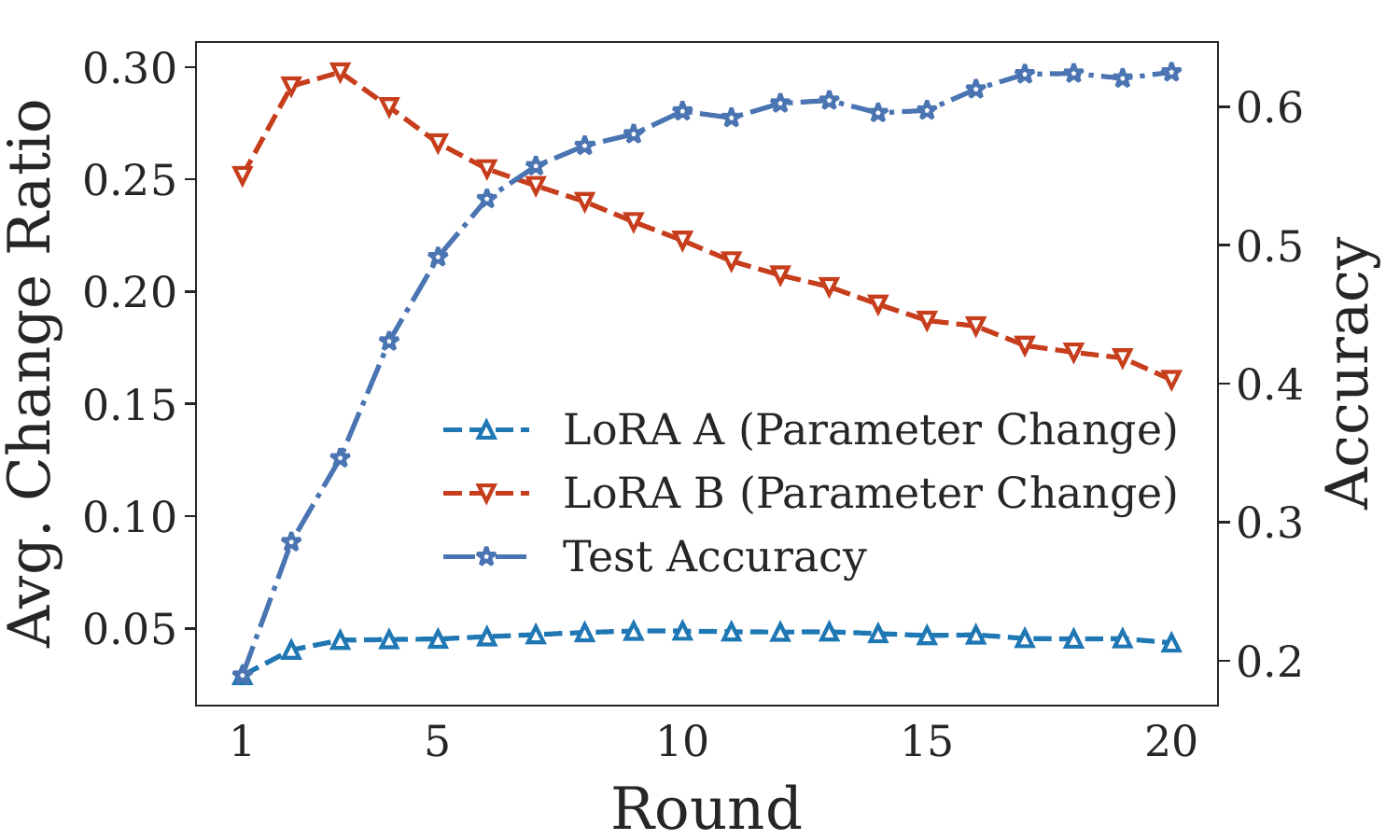}
    {\footnotesize (d) Relative change ratio\par}
  \end{minipage}
  \caption{\textbf{Empirical anatomy of federated VLM adaptation on Fed-FGVC.}
  (a) Layer-wise CKA similarity between IID and non-IID finetuning baselines.
  (b) Rank sensitivity across projection components.
  (c--d) Temporal dynamics of LoRA matrices $A$ and $B$. \textbf{Key finding:} Dual asymmetry: spatially, rank bottlenecks reside fundamentally in $W_{up}$ and $V$; temporally, matrix $A$ achieves stability significantly earlier than $B$, exposing substantial temporal transmission redundancy.}

  \label{fig:dynamics_view}
\end{figure*}

Prior studies \cite{jia2022visual,li2024vision} on centralized VLM adaptation show that different layers and modules in VLM contribute unevenly to downstream adaptation. However, it remains unclear which VLM components actually require communication during federated adaptation, and which ones can be frozen or compressed with little impact. Existing federated fine-tuning methods largely bypass this question by treating the VLM as a homogeneous parameter block, applying uniform compression or manually specified parameter-selection rules across modules. We therefore ask a simple question: where and when is communication actually needed during federated VLM fine-tuning?

To answer this question, we conduct an empirical anatomy of federated VLM adaptation along two axes: a \textit{spatial} axis, covering layer-, module-, and component-level sensitivity; and a \textit{temporal} axis, covering the evolution of LoRA parameters across communication rounds. 
Our study spans two VLM backbones, Show-O~\cite{xie2024show} and Qwen2.5-VL~\cite{bai2025qwen25vltechnicalreport}, two multimodal federated benchmarks, Fed-FGVC and Fed-SLAKE, under both IID and Non-IID partitions. We report Show-O on Fed-FGVC as the representative setting in the main text, with complete results and implementation details provided in the Appendix B.

\subsection{Layer Anatomy: Where Does Adaptation Concentrate?}
\label{subsec:macro_where}

We first examine where adaptation occurs along model depth. We divide the VLM into shallow, intermediate, and deep layers.  Fig.~\ref{fig:ablation_different_granularity}(a)(d) shows a clear depth-dependent pattern. Freezing shallow-layer adapters leads to nearly unchanged performance compared with full LoRA fine-tuning, while reducing the communication cost by approximately $33\%$. In contrast, freezing intermediate or deep layers degrades performance, especially for deep layers under non-IID data.
To further understand this depth asymmetry, we analyze the layer-wise representations using Centered Kernel Alignment 
(CKA)~\cite{kornblith2019similarity} between models adapted under IID and Non-IID partitions.
As shown in Fig.3(a) and Fig.5 (Appendix), shallow and intermediate layers remain highly aligned across the two models (high CKA), whereas deeper layers exhibit substantially lower similarity (low CKA).  This indicates that shallow layers provide shared multimodal representations that are stable across client data distributions, while deeper layers absorb more task- and client-specific changes, leading to our first design principle for communication-efficient federated fine-tuning:

\begin{tcolorbox}[takeawaybox, boxsep=2pt, top=1pt, bottom=1pt, left=3pt, right=3pt]
\label{insghts1}
  \textbf{Insight 1 (Design Principle 1):}  Federated VLM adaptation is depth-asymmetric. Shallow layers are largely reusable and can be synchronized less frequently, whereas deep layers should retain sufficient adaptation capacity.
\end{tcolorbox}

\subsection{Component Anatomy: Which Structures Serve as Adaptation Anchors?}
\label{subsec:micro_architecture}

We next examine the internal structure of the trainable layers to identify which modules and projection matrices carry adaptation-critical capacity.

\noindent \textbf{Module-Level Sensitivity.} We first compare Attention, FFN, and LLM Head modules by freezing each module independently. As shown in Fig.~\ref{fig:ablation_different_granularity}(b)(e), freezing the FFN leads to the largest performance drop, especially under Non-IID data (e.g., a 13\% drop compared to 11.8\% in IID). This suggests that FFNs act as the main carriers of domain-specific knowledge in federated fine-tuning, consistent with prior views of Transformer FFNs as key-value memories~\cite{geva2021transformer}. Attention modules, in contrast, are more robust to freezing. CKA analysis provided in Appendix B.2 further supports this trend, showing that frozen Attention remains closer to full fine-tuning than frozen FFNs, especially in deeper layers.

\noindent \textbf{Component-Level Sensitivity.} The module-level result still leaves an important question open: within a sensitive module, are all projection matrices equally responsible for adaptation? This matters because LoRA capacity is assigned at the matrix level. We therefore further decompose Attention and FFN into individual weight matrices and freeze them separately. 
Fig.~\ref{fig:ablation_different_granularity}(c)(f) shows that, within Attention, freezing the value matrix $V$ is more harmful than freezing the query ($Q$) or key ($K$) matrices. This suggests that query-key matching patterns are well learned during pre-training and transfer relatively well, whereas value projections need to be recalibrated to downstream federated data. Within the FFN, the up-projection matrix $W_{up}$ is more sensitive than $W_{down}$. Since $W_{up}$ expands representations into a higher-dimensional hidden space, freezing it limits activation and storage of new task-relevant features, whereas $W_{down}$ mainly aggregates expanded features back to the model dimension and is less sensitive. These results identify $W_{up}$ and $V$ as key structural anchors for federated VLM adaptation.

\noindent \textbf{Rank Sensitivity.}
We further compare critical components ($W_{up}$ and $V$) with secondary components ($Q$, $K$, and $W_{down}$) under comparable rank budgets to examine whether structural anchors require more rank capacity.
As shown in Fig.~\ref{fig:dynamics_view}(b), increasing the rank of $W_{up}$ and $V$ consistently improves performance, while increasing the rank of secondary matrices yields limited gains, confirming that LoRA rank budgets should not be allocated uniformly.

\begin{tcolorbox}[takeawaybox, boxsep=2pt, top=1pt, bottom=1pt, left=3pt, right=3pt]
\label{insghts2}
  \textbf{Insight 2 (Design Principle 2):}  Federated VLM adaptation is component-asymmetric. The FFN $W_{up}$ and Attention $V$ matrices serve as capacity-critical anchors and should retain sufficient rank capacity, while $Q$, $K$, and $W_{down}$ exhibit substantial rank-capacity redundancy and are better candidates for rank compression.
\end{tcolorbox}

\subsection{Temporal Anatomy: When Does Synchronization Become Redundant?}
\label{subsec:dynamics}

The above analysis identifies \textit{where} spatial redundancy exists,  but it does not answer \textit{when} communication becomes unnecessary.  
We therefore track two LoRA factors, $A$ and $B$, across communication rounds using inter-client parameter cosine similarity and relative change ratio. As shown in Fig.~\ref{fig:dynamics_view}(c)(d), the two matrices exhibit different temporal behavior. The $A$ matrix stabilizes early, with high inter-client similarity and a rapidly decreasing change ratio, whereas the $B$ matrix continues to evolve throughout training. This pattern is consistent with their functional roles: $A$ maps input features into a low-dimensional adaptation subspace and stabilizes once a shared subspace is identified, while $B$ maps this subspace back to the model space and continues to fit client- and task-specific residuals. This observation is also consistent with recent theoretical analysis~\cite{guo2025selective}.

\begin{tcolorbox}[takeawaybox, boxsep=2pt, top=1pt, bottom=1pt, left=3pt, right=3pt]
\label{insghts3}
  \textbf{Insight 3 (Design Principle 3):}  Federated LoRA updates are temporally asymmetric. Matrix $A$ stabilizes rapidly and can be frozen after convergence, whereas $B$ requires continued synchronization to support ongoing task- and client-specific adaptation. 
\end{tcolorbox}

%% file: sec/4_framework.tex
\section{Anatomy-Aware Federated Fine-Tuning}
\label{sec:methodology}

The empirical study above suggests that communication in federated VLM fine-tuning is redundant in two different ways. First, some parameters become stable early and do not need to be repeatedly synchronized (Insights 1 \& 3). We refer to this as \textit{synchronization redundancy}. Second, some components are less important for adaptation and do not require the same rank capacity as structural anchors (Insight 2). We refer to this as \textit{rank-capacity redundancy}. 

Based on these observations, we propose \textbf{Anatomy-Aware Federated Fine-Tuning (AAFT)} (Fig.~\ref{Fig:overview}), which adapts synchronization and rank allocation to each module's anatomical role and training state via three coordinated mechanisms. First, \textbf{Dual-Factor Stability Gating (DFSG)} determines when a module has achieved stable cross-client behavior and is eligible for communication reduction. Second, \textbf{Adaptive Asynchronous Freezing (AAF)} stops synchronizing early-stabilized modules, especially shallow layers and LoRA $A$ matrices. Third, \textbf{Energy-Preserving Rank Slicing (EPR)} reduces rank-capacity redundancy by compressing the LoRA $B$ matrices of stabilized secondary components while preserving full rank for the critical anchors $W_{up}$ and $V$.

\subsection{Dual-Factor Stability Gating (DFSG)}
A central challenge in AAFT is deciding when a module is suitable for freezing or compression. Simple rules based on the communication round or training loss are unreliable in FL because different clients may converge at different speeds and local updates can be highly variable under Non-IID data. We therefore introduce \textbf{Dual-Factor Stability Gating (DFSG)}, a module-wise stability surrogate that decides whether a parameter module is eligible for reduction. DFSG evaluates stability from two complementary perspectives: whether the module follows a consistent global update direction, and whether this update is supported by agreement across clients.

Consider a parameter module $m$ at communication round $t$. Let $\Delta W_{i,t}^{m}$ denote the update of client $i$ for module $m$, and $\Delta \bar{W}_{t}^{m}$ denote the server-aggregated update over the active client set $\mathcal{C}_t$. DFSG declares module $m$ stable only when two conditions are satisfied:
$
\mathcal{G}_{t}^{m}
=
\mathbf{1}
\left[
\rho_{t}^{m} > \tau_{\rho}
\;\wedge\;
\nu_{t}^{m} > \tau_{\nu}
\right],
$
where $\rho_{t}^{m}$ measures directional maturity and $\nu_{t}^{m}$ measures inter-client consensus.

\noindent \textbf{Directional Maturity ($\rho_{t}^{m})$.} The first factor measures whether the current local updates follow the established global update direction: 
\begin{equation}
\rho_{t}^{m}
=
\frac{1}{|\mathcal{C}_t|}
\sum_{i \in \mathcal{C}_t}
\frac{
\left\langle
\mathrm{vec}(\Delta W_{i,t}^{m}),
\mathrm{vec}(\Delta \bar{W}_{t-1}^{m})
\right\rangle
}{
\left\|
\mathrm{vec}(\Delta W_{i,t}^{m})
\right\|_2
\left\|
\mathrm{vec}(\Delta \bar{W}_{t-1}^{m})
\right\|_2
+
\epsilon
}.
\end{equation}

$\epsilon$ is a small constant. A high $\rho_t^m$ indicates that most client updates align with the recent global trajectory rather than unstable or conflicting directions.

\noindent\textbf{Inter-Client Consensus $({\nu}_{t}^{m})$.}
Directional consistency alone is insufficient because a small or noisy update may appear directionally stable. 
To counteract this, ${\nu}_{t}^{m}$ acts as a magnitude-based filter. It calculates the signal-to-noise ratio of the update: the power of the global consensus signal (numerator) against the inter-client variance (denominator):
\begin{equation}
\nu_{t}^{m}
=
\frac{
\left\| \Delta \bar{W}_{t-1}^{m} \right\|_F^2
}{
\frac{1}{|\mathcal{C}_t|-1}
\sum_{i \in \mathcal{C}_t}
\left\|
\Delta W_{i,t}^{m}
-
\Delta \bar{W}_{t-1}^{m}
\right\|_F^2
+
\epsilon
}.
\end{equation}

A high ${\nu}_{t}^{m}$ ensures convergence reflects robust global agreement rather than low-magnitude noise. In practice, once $\mathcal{G}_t^m=1$, AAFT triggers role-specific reduction.

\subsection{Adaptive Asynchronous Freezing (AAF)}
DFSG enables AAFT to remove synchronization redundancy through \textbf{Adaptive Asynchronous Freezing} (AAF). 
The goal of AAF is simple: once a module is marked as stable by DFSG, it should no longer be repeatedly trained, uploaded, or downloaded. 
Unlike static freezing, AAF is module-wise and asynchronous: different layers and LoRA factors may stop communication at different rounds depending on their own stability. In practice, AAF targets two types of parameters motivated by Insights 1 and 3: shallow layer adapters and LoRA $A$ matrices. For shallow layers, AAF freezes the corresponding adapters after they are stabilized, exploiting their weak task-specific drift (Insight 1). 
For non-shallow modules, AAF freezes the LoRA $A$ matrix once it stabilizes, exploiting its early temporal stabilization (Insight 3). 
Importantly, AAF does not freeze LoRA $B$ by default. Matrix $B$ remains trainable so that the model can continue adapting to client-specific and task-specific residuals. 
This module-wise asynchronous policy cuts temporal communication redundancy without sacrificing ongoing adaptation capacity.

\subsection{Energy-Preserving Rank Slicing (EPR)}

Following the adoption of AAF, the remaining communication bottleneck lies in the transmission of the active LoRA $B$ matrices. However, Insight 2 reveals substantial \textit{rank-capacity redundancy} within these matrices: $B$ matrices associated with $W_{up}$ and $V$ serve as capacity-critical anchors, while those associated with secondary components such as $Q$, $K$, and $W_{down}$ do not require full rank. To mitigate this without compromising model accuracy, we propose \textbf{Energy-Preserving Rank Slicing (EPR)}.

For critical anchors $\mathcal{M}_{\mathrm{crit}} = \{V, W_{up}\}$, EPR preserves full-rank LoRA $B$ matrices throughout fine-tuning. This design follows Insight~2: $V$ is crucial for recalibrating visual-semantic values, while $W_{up}$ activates and stores task-relevant features. Compressing these anchors can therefore directly limit the representation capacity of the adapted model. 

For the remaining secondary components ($Q$, $K$, and $W_{down}$), Insight~2 suggests that their LoRA $B$ matrices do not require the full preset rank to maintain performance. However, dynamically reducing their rank is non-trivial. The LoRA rank is fixed before training, and each column of $B$ is coupled with the corresponding row of $A$; arbitrary rank reshaping would break this alignment. After AAF freezes early-stabilized $A$ matrices, however, the active communication mainly comes from $B$, whose columns naturally correspond to physical rank channels. Therefore, EPR aims to answer a key question: \emph{without changing the original LoRA basis, what is the minimum number of physical columns of $B$ that should remain active to preserve the dominant parameter energy?}

We first estimate this minimum rank in an ideal spectral basis. 
Given the aggregated active parameter block $\bar{B}$ of a secondary LoRA $B$ matrix, the Eckart--Young--Mirsky theorem~\cite{eckart1936approximation,mirsky1960symmetric} implies that the best rank-$R$ approximation preserves the largest singular energies.
We therefore define the spectral rank $R_{\mathrm{spe}}$ as the minimum rank required to retain an energy fraction $\eta$:
\begin{equation}
    R_{\mathrm{spe}} = \arg\min_R \left\{ R \mid 
    \frac{\sum_{i=1}^R \sigma_i^2}{\|\bar{B}\|_F^2} \geq \eta \right\},
\end{equation}
where $\sigma_i$ are the singular values of $\bar{B}$.
This spectral rank provides an energy-preserving lower bound under the optimal SVD basis. However, directly using the SVD basis would rotate the LoRA rank channels. 
Since each column of $B$ is coupled with the corresponding row of $A$, such SVD-based reparameterization would change the original LoRA coordinate system and may break the consistency of progressive federated training.

To avoid this instability, EPR performs physical slicing in the original LoRA basis. Let $\bar{\mathbf{b}}_j$ denote the $j$-th physical, or canonical, column of $\bar{B}$ in the original LoRA basis. Without column reordering, $R_{\mathrm{spa}}$ is defined as the minimum prefix length whose accumulated energy reaches $\eta$:
\begin{equation}
    R_{\mathrm{spa}} = \arg\min_R \left\{ R \mid 
    \frac{\sum_{j=1}^R \|\bar{\mathbf{b}}_j\|_2^2}{\|\bar{B}\|_F^2} \geq \eta \right\}.
\end{equation}

This canonical-prefix criterion keeps the original LoRA parameter space intact and preserves the alignment between the retained columns of $B$ and the corresponding rows of $A$.

A remaining issue is that the column energy in the canonical basis can be scattered. 
In this case, $R_{\mathrm{spa}}$ may become overly large, weakening the communication benefit. 
We therefore introduce a density-aware slicing boundary to obtain a nominal candidate rank:
\begin{equation} 
    R_{\mathrm{nom}} = \max \Big(R_{\mathrm{spe}}, \min(R_{\mathrm{spa}}, \phi \cdot r) \Big),
\end{equation}
where $r$ is the original LoRA rank and $\phi \in (0,1]$ sets the nominal density cap $\phi \cdot r$. The nominal density cap is treated as a soft target. Before finalizing the transmitted rank, EPR checks the cumulative energy of the canonical prefix of the aggregated active $B$ parameters and extends the prefix within the active block until $\eta$ is met. We denote the resulting transmitted rank by $R^*$. 
 
In subsequent rounds, clients optimize and upload only the first $R^*$ columns of each sliced $B$ matrix, while omitted columns remain locally frozen. The server aggregates the uploaded prefixes and preserves the cached tails. Later rank decisions re-evaluate only the aggregated active block, yielding non-increasing ranks without additional uploads.

\input{sec/4_theory_main}

%% file: sec/4_theory_main.tex
\subsection{Convergence Analysis of AAFT}
We provide a convergence analysis of AAFT by viewing its communication-saving operations as controlled perturbations to standard federated LoRA fine-tuning.
Specifically, AAF and EPR in AAFT introduce two update errors: the freezing
error $e_t^{\mathrm{freeze}}$ and the slicing error
$e_t^{\mathrm{slice}}$. Let $\theta_t$ denote AAFT's LoRA parameters at round $t$, $d_t$ the standard federated LoRA update direction at $\theta_t$ without AAF or EPR, and $\gamma$ the update stepsize. AAFT performs
\begin{equation}
    \theta_{t+1}=\theta_t-\gamma
    \bigl(d_t+e_t^{\mathrm{freeze}}+e_t^{\mathrm{slice}}\bigr),
    \label{eq:main_aaft_update}
\end{equation}

\begin{lemma}[AAFT reduction errors]
\label{lem:main_aaft_errors}
Given the training history $\mathcal F_t$, the two errors satisfy
\begin{equation}
    \mathbb E[\|e_t^{\mathrm{freeze}}\|^2\mid\mathcal F_t]
    \le \delta_t^2,\qquad
    \mathbb E[\|e_t^{\mathrm{slice}}\|^2\mid\mathcal F_t]
    \le \chi_t^2,
    \label{eq:main_error_bounds}
\end{equation}
where $\delta_t^2$ bounds the freezing/trajectory effect, while
$\chi_t^2$ is the conditional energy discarded by EPR across sliced
LoRA $B$ updates.

\end{lemma}
\noindent\textit{Proof.} See Appendix Lemmas A.1--A.2.

\begin{theorem}[Controlled-error convergence]
\label{thm:main_aaft}
Let $\mathrm G_T$ denote the average squared gradient of the global
federated objective over $T$ rounds (smaller values indicate closer stationarity). Under standard smooth non-convex FedAvg assumptions,
\begin{equation}
    \mathrm G_T
    \le \mathcal R_{\mathrm{FL}}(T)
    +O\!\left(\bar\delta_T^2+\bar\chi_T^2\right),
    \label{eq:main_aaft_bound}
\end{equation}
where $\mathcal R_{\mathrm{FL}}(T)$ denotes the standard FedAvg convergence terms, and $\bar\delta_T^2$ and $\bar\chi_T^2$ are the expected averages of the
two error bounds over $T$ rounds.

\end{theorem}
\noindent\textit{Proof.} See Appendix Theorem A.1 and Corollary A.1.

\noindent\textbf{Remark 1.}
Under the stated assumptions, DFSG explicitly links its consensus threshold to the freezing-error bound, accounting for reference-update magnitude and subsequent drift, while EPR controls slicing error through discarded update energy. Hence, when the average error bounds are small, AAFT incurs a controlled stationarity penalty relative to standard FedAvg, while significantly reducing the communication cost.

%% file: sec/5_experiment.tex
\section{Experiments}
\label{sec:experiments}

\begin{figure}[t] 
    \centering
    \includegraphics[width=0.99\linewidth]{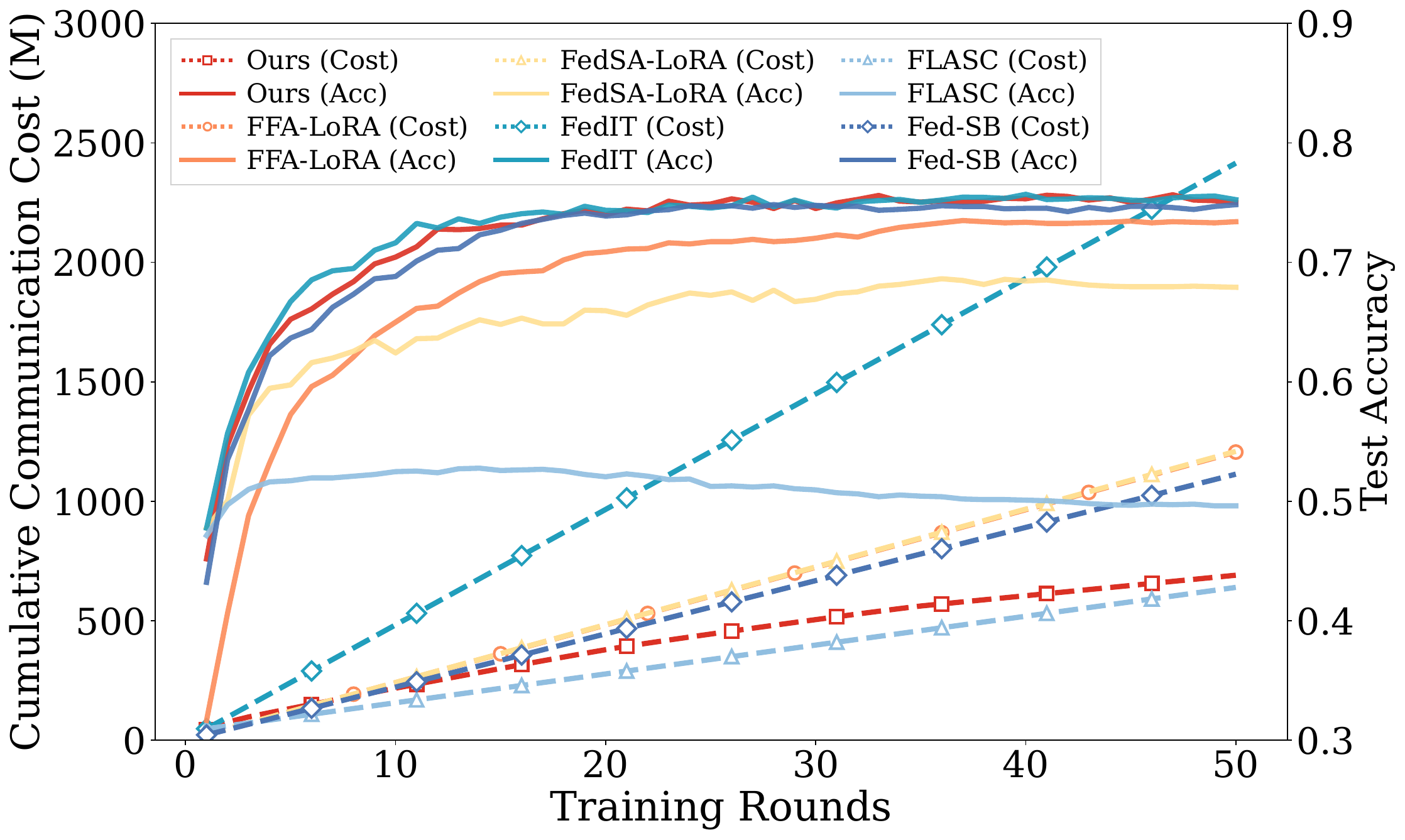}
\caption{Communication-accuracy trade-off on Fed-SLAKE dataset. Solid and dashed lines denote test accuracy and cumulative communication cost during fine-tuning, respectively. AAFT achieves near-SOTA performance with significantly reduced overhead.}
\label{Fig:comm_cost_acc} 
\end{figure}

\subsection{Experimental Setup}
\label{subsec:setup}
Following FedVLMBench~\cite{zheng2025fedvlmbench}, we evaluate on six multimodal datasets, including four single-task datasets (Fed-SLAKE, Fed-FGVC, Fed-RadGenome, and Fed-ScienceCap) and two multitask datasets (Fed-Nature and Fed-Med) based on Show-O. We use the task-specific metrics in FedVLMBench, i.e., accuracy, mIoU, and CIDEr, and additionally report the average communication cost, measured by the number of transmitted parameters (M) uploaded and downloaded per client per round. We compare with five representative federated fine-tuning methods: FedIT~\cite{zhang2024towards}, FFA-LoRA~\cite{sun2024improving}, FLASC~\cite{kuo2024federated}, Fed-SB~\cite{singhal2025fed}, and FedSA-LoRA~\cite{guo2025selective}. Results are averaged over three seeds. More details and results are provided in Appendix C.

\input{table/main/comparison_sota}

\subsection{Main Results}

We evaluate AAFT by examining both the test accuracy and the cumulative communication cost during training, as well as the performance--communication trade-off. 
Fig.~\ref{Fig:comm_cost_acc} shows the evolution of test accuracy and cumulative communication cost as training progresses on Fed-SLAKE (Fed-FGVC results are provided in the Appendix Fig.10 ). AAFT reaches accuracy comparable to the strongest baselines while accumulating much lower communication throughout training. In comparison, FedIT obtains strong accuracy but incurs the highest communication cost, whereas FLASC keeps communication low but suffers clear performance degradation. 
 
Tabs.~\ref{tab:method-comparison} and~\ref{tab:method-comparison-fedMulti}  further support the effectiveness of AAFT.  
On single-task benchmarks, AAFT reduces the average communication from $16.1$M to $5.4$M parameters compared with FedIT, while achieving the best results on Fed-SLAKE and Fed-ScienceCap and competitive results on the remaining datasets. 
Compared with FLASC, AAFT uses only slightly more communication but substantially improves performance, e.g., $0.627$ vs. $0.209$ on Fed-FGVC. On multitask benchmarks, AAFT also maintains a favorable communication cost-accuracy trade-off, reducing communication to $6.5$M while achieving strong results across varying tasks. 
Overall, AAFT maintains competitive performance across diverse multimodal tasks with approximately $63\%$ communication savings, averaged equally over single-task and multitask settings ($66.5\%$ and $59.6\%$, respectively).

Matched-budget results and communication costs including metadata are provided in Appendices D.4 and D.5.

\subsection{Ablation Study and Further Analysis}

\noindent \textbf{Ablation Study.} We conduct ablation studies on Fed-SLAKE and Fed-FGVC to validate the core modules of AAFT: AAF for synchronization redundancy reduction and EPR for rank-capacity reduction. Tab.~\ref{tab:ablation-study} demonstrates the complementary roles of AAF and EPR in balancing communication cost and task performance. Disabling AAF (enforcing continuous transmission of early-stabilized components) slightly increases Fed-SLAKE accuracy from 0.755 to 0.763, but substantially increases the average communication cost from $5.2$M to $13.8$M parameters. Removing EPR also increases communication cost but degrades Fed-FGVC accuracy from $0.627$ to $0.596$, suggesting that full-rank transmission of stable secondary components is not only inefficient but may also introduce unnecessary optimization noise. Together, AAF and EPR provide a favorable operating point for communication-constrained federated fine-tuning.

\noindent \textbf{Generalizability of Design Principles.} 
Across two VLM architectures (Show-O and Qwen2.5-VL~\cite{bai2025qwen25vltechnicalreport}) and two datasets(Fed-FGVC and Fed-SLAKE) under both IID and Non-IID settings, we consistently observe the same depth, component, and temporal asymmetries, supporting the generality of our anatomy-derived design principles. Complete results are provided in the Appendix B.

\noindent \textbf{Generalizability to Other Architectures and Non-IID Scenarios.} As shown in Tab.~\ref{tab:generalization}, AAFT generalizes well beyond Show-O and IID partitions. On Qwen2.5-VL-3B, AAFT maintains competitive accuracy on both datasets while reducing communication from $34.9$M (FedIT) to $11.0$M. Under Non-IID data, AAFT achieves $0.731$ accuracy on Fed-SLAKE, close to FedIT, while cutting average communication from $16.1$M to $5.3$M (see Appendix D.6 for isolated AAF results).

\noindent \textbf{Parameter Sensitivity Analysis.} AAFT introduces three main hyperparameters: the DFSG thresholds $\tau_{\rho}$ and $\tau_{\nu}$, and the energy fraction $\eta$ in EPR . As shown in Tab.6 in Appendix, AAFT is generally insensitive to $\tau_{\nu}$ and $\eta$, while $\tau_{\rho}$ is relatively more important since an overly small value may lead to premature freezing and harm convergence. Nevertheless, a conservative choice of $\tau_{\rho}$ provides stable performance in practice, and we use the same hyperparameter for all experiments in our paper. 

More detailed analysis is provided in Appendix D.

\input{table/main/generalization}
\input{table/main/ablation_study}

%% file: table/main/comparison_sota.tex
\begin{table}[t]
\centering
\setlength{\tabcolsep}{4pt}
\centering

\resizebox{0.99\linewidth}{!}{
\begin{tabular}{c|cccc|c}
\toprule
\multirow{2}{*}{\textbf{Method}} 
& \textbf{Fed-SLAKE} 
& \textbf{Fed-FGVC} 
& \textbf{Fed-RadG.} 
& \textbf{Fed-SciC.} 
& \multirow{2}{*}{\begin{tabular}[c]{@{}c@{}}\textbf{\# Avg.}\\ \textbf{Comm.}\end{tabular}} \\
& Acc$\uparrow$ & Acc$\uparrow$ & mIoU$\uparrow$ & CIDEr$\uparrow$ & \\ 
\midrule
FFA-LoRA   & 0.733 & 0.561 & \textbf{0.445} & 6.713 & 8.0 \\
FLASC      & 0.527 & 0.209 & 0.403 & 4.15 & \textbf{4.3} \\
Fed-SB     & 0.746 & 0.602 & \underline{0.441} & 7.240 & 7.4 \\
FedSA-LoRA & 0.685 & 0.523 & 0.411 & 6.220 & 8.0 \\
FedIT      & \underline{0.752} & \textbf{0.642} & 0.422 & \underline{7.324} & 16.1 \\
\textbf{AAFT} & \textbf{0.755} & \underline{0.627} & 0.429 & \textbf{7.326} & \underline{5.4} \\ 
\bottomrule
\end{tabular}
}
\caption{Performance comparison on four single-task datasets. Best/second-best results are in \textbf{bold}/\underline{underline}.}
\label{tab:method-comparison}
\end{table}

\begin{table}[t]
\centering
\setlength{\tabcolsep}{4pt}

\resizebox{0.99\linewidth}{!}{%
\begin{tabular}{c|cccc|ccc|c}
\toprule
\multirow{3}{*}{\textbf{Method}} &
\multicolumn{4}{c|}{\textbf{Fed-Nature}} &
\multicolumn{3}{c|}{\textbf{Fed-Med}} &
\multirow{3}{*}{\begin{tabular}[c]{@{}c@{}}\textbf{\# Avg.}\\ \textbf{Comm.}\end{tabular}}\\
& \textbf{VQA} & \textbf{CLS} & \textbf{Cap.} & \textbf{Grd.} 
& \textbf{VQA} & \textbf{Rep.} & \textbf{Det.} \\
& Acc$\uparrow$ & Acc$\uparrow$ & CIDEr$\uparrow$ & mIoU$\uparrow$  
& Acc$\uparrow$ & CIDEr$\uparrow$ & mIoU$\uparrow$ \\
\midrule

FFA-LoRA   & 0.738 & \underline{0.882} & \textbf{1.177} & 0.463 & \underline{0.607} & \textbf{1.861} & 0.445 & 8.0 \\
FLASC      & 0.444 & 0.862 & 0.723 & 0 & 0.020 & 0.455 & 0.171 & \textbf{4.3} \\
Fed-SB     & 0.744 & 0.881 & \underline{0.996} & \textbf{0.486} & \textbf{0.628} & 1.619 & 0.439 & 7.4 \\
FedSA-LoRA & 0.565 & 0.855 & 0.518 & 0 & 0.023 & 0.397 & 0 & 8.0 \\
FedIT      & \underline{0.760} & 0.876 & 0.887 & \underline{0.477} & 0.595 & 1.663 & \underline{0.451} & 16.1 \\
\textbf{AAFT} & \textbf{0.762} & \textbf{0.887} & 0.933 & 0.460 & 0.594 & \underline{1.841} & \textbf{0.460} & \underline{6.5} \\
\bottomrule
\end{tabular}
}

\caption{
Performance comparison on two multitask federated benchmarks. Avg. Comm. denotes the average number of transmitted parameters, in millions, per client per round.
}
\label{tab:method-comparison-fedMulti}
\end{table}

%% file: table/main/generalization.tex
\begin{table}[t]
\centering
\setlength{\tabcolsep}{2.2pt}
\resizebox{\linewidth}{!}{
\begin{tabular}{c|ccc|ccc}
\toprule
\multirow{3}{*}{\textbf{Method}}
& \multicolumn{3}{c|}{\textbf{Non-IID Setting}}
& \multicolumn{3}{c}{\textbf{Qwen-VL Generalization}} \\
\cmidrule(lr){2-4} \cmidrule(lr){5-7}
& SLAKE & FGVC & \# Avg.
& SLAKE & FGVC & \# Avg.\\
& Acc$\uparrow$ & Acc$\uparrow$ &  Comm.$\downarrow$
& Acc$\uparrow$ & Acc$\uparrow$ &  Comm.$\downarrow$ \\
\midrule
FFA-LoRA   
& 0.720 & 0.383 & 8.0
& \textbf{0.790} & 0.844 & 17.4 \\
FLASC      
& 0.385 & 0.201 & \textbf{4.3}
& 0.681 & 0.781 & \textbf{9.2} \\
Fed-SB     
& 0.724 & 0.441 & 7.4
& 0.763 & \underline{0.852} & 13.0 \\
FedSA-LoRA 
& 0.680 & 0.303 & 8.0
& 0.747 & 0.839 & 17.4 \\
FedIT      
& \textbf{0.747} & \textbf{0.477} & 16.1
& \underline{0.784} & 0.850 & 34.9 \\
\textbf{AAFT} 
& \underline{0.731} & \underline{0.472} & \underline{5.3}
& 0.776 & \textbf{0.855} & \underline{11.0} \\
\bottomrule
\end{tabular}
}
\caption{Robustness under the Non-IID setting and cross-architecture generalization on Qwen2.5-VL-3B.}
\label{tab:generalization}
\end{table}

%% file: table/main/ablation_study.tex
\begin{table}[t]
\centering
\setlength{\tabcolsep}{4pt}

\resizebox{0.9\columnwidth}{!}{%
\begin{tabular}{c|ccc|cc|c}
\toprule
\multirow{2}{*}{\textbf{Method}} & \multicolumn{3}{c|}{\textbf{Components}} & \textbf{SLAKE} & \textbf{FGVC} & \multirow{2}{*}{\begin{tabular}[c]{@{}c@{}}\textbf{\# Avg.}\\ \textbf{Comm.}\end{tabular}} \\
 & \textbf{DFSG} & \textbf{AAF} & \textbf{EPR} & Acc$\uparrow$ & Acc$\uparrow$ & \\ \midrule
Baseline & & & & 0.752 & {0.642} & 16.1 \\
Variant 1 & \checkmark &            &\checkmark   & \textbf{0.763}  & \textbf{0.643}   &   13.8  \\
Variant 2 & \checkmark & \checkmark  &             & 0.751  &  0.596  &   6.3  \\
\midrule
\textbf{AAFT} & \checkmark & \checkmark & \checkmark & {0.755} & {0.627} & {\textbf{5.2}} \\ 
\bottomrule
\end{tabular}
}
\caption{Ablation study of AAFT components on Fed-SLAKE and Fed-FGVC datasets.}
\label{tab:ablation-study}
\end{table}

%% file: sec/6_conclusion.tex
\section{Conclusion}
\label{sec:conclusion}
We propose Anatomy-Aware Federated Fine-Tuning (AAFT), a novel framework that introduces a new paradigm for communication-efficient FL. By being the first to intrinsically align communication strategies with the module-level adaptation dynamics of VLMs, AAFT moves firmly beyond conventional ``black-box'' approaches. Guided by our empirical anatomy, AAFT synergistically integrates three mechanisms: Dual-Factor Stability Gating (DFSG) for parameter stability estimation, Adaptive Asynchronous Freezing (AAF) for synchronization redundancy reduction, and Energy-Preserving Rank Slicing (EPR) for rank-capacity reduction. By concentrating communication on critical updates, AAFT reduces communication overhead by over 63\% while maintaining competitive performance.

%% file: sec/supp.tex
\appendix

\twocolumn[
\begin{center}
    \Large \bfseries{Supplementary Material for\\
AAFT: Anatomy-Aware Federated Fine-Tuning for
Communication-Efficient VLM Adaptation}
\vspace{2em}

\end{center}
\vspace{2em}
]

\input{sec/4_theory_supp}

\section{More Empirical Studies in Sec.3}
\label{appendix:Empirical Studies}

\subsection{Implementation Details of Empirical Studies}
As shown in Sec.3, we conduct a comprehensive empirical analysis on the Show-O model using LoRA-based federated fine-tuning with FedAvg aggregation. The goal is to identify communication-relevant redundancy and parameter sensitivities from both spatial and temporal perspectives. The detailed experimental configurations are summarized as follows.

\textbf{Layer Anatomy.} We uniformly partition the original model into three depth regions: Shallow Layers (first 33\%), Intermediate Layers (middle 33\%), and Deep Layers (last 33\%). In each ablation experiment, we freeze the LoRA parameters associated with one region and fine-tune the remaining parameters in the federated setting. This allows us to evaluate how adaptation sensitivity varies along model depth.

\textbf{Component Anatomy.} We further analyze the fine-grained structures inside Transformer blocks. 
At the module level, we separately freeze the Attention module, the FFN module, and the LLM head to evaluate their contributions to federated VLM adaptation. 
At the component level, we decompose Attention into $Q$, $K$, and $V$, and FFN into $W_{up}$ and $W_{down}$, then freeze each component independently. 
These experiments are used to identify which matrices serve as capacity-critical adaptation anchors and which ones contain rank-capacity redundancy.

\textbf{Temporal Anatomy.} To understand the temporal evolution of LoRA matrices $A$ and $B$, at each aggregation stage we compute the cosine
similarity between each client's LoRA parameters and the corresponding global parameters. We also measure the round-to-round relative change of
each global LoRA matrix $M\in\{A,B\}$ as $\|M_t-M_{t-1}\|_F/(\|M_{t-1}\|_F+\epsilon)$. The cosine similarities are averaged across clients and modules, while the relative changes are averaged across modules, to summarize their temporal dynamics.

\subsection{CKA Analysis}
\label{appnedix:CKA Analysis}
To further understand this depth asymmetry, we analyze the layer-wise representations using Centered Kernel Alignment 
(CKA)~\cite{kornblith2019similarity} between models adapted under IID and Non-IID partitions.

\textbf{Module-Level Sensitivity.} The CKA results in Fig.~\ref{fig:cka_macro}(c)(d) further support the observation in Sec.3.2: even when Attention modules are frozen, their representations remain closely aligned (CKA > $0.8$) with the full fine-tuning baseline. This suggests that the attention modules learned during pre-training exhibit sufficient generalization across heterogeneous domains. In contrast, FFNs are more responsible for absorbing new domain- and task-specific information. When FFNs are frozen, the representation mismatch becomes more evident in deeper layers, as shown in Fig.~\ref{fig:cka_macro}(e)(f).

\subsection{Generalization Experiments of the Proposed Insights}
\label{appendix:general_insights}

Since AAFT is motivated by the empirical anatomy in Sec.~\ref{sec:empirical_study}, we examine whether the identified patterns generalize across both VLM architectures and datasets.

\begin{figure*}[t]

  \centering
  \begin{minipage}[b]{0.32\textwidth}
    \centering
    \includegraphics[width=\linewidth]{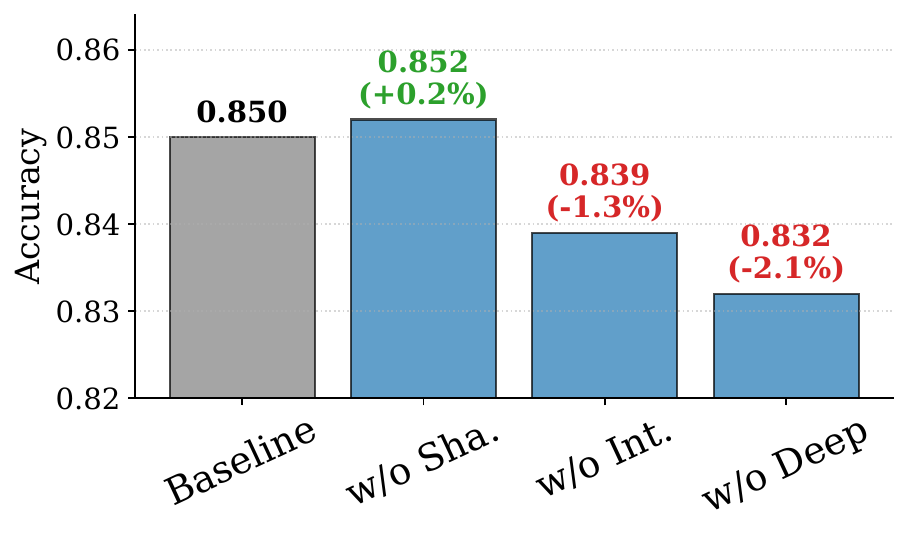}
    {\scriptsize (a) Layer-wise (IID)}
  \end{minipage}
  \hfill
  \begin{minipage}[b]{0.32\textwidth}
    \centering
    \includegraphics[width=\linewidth]{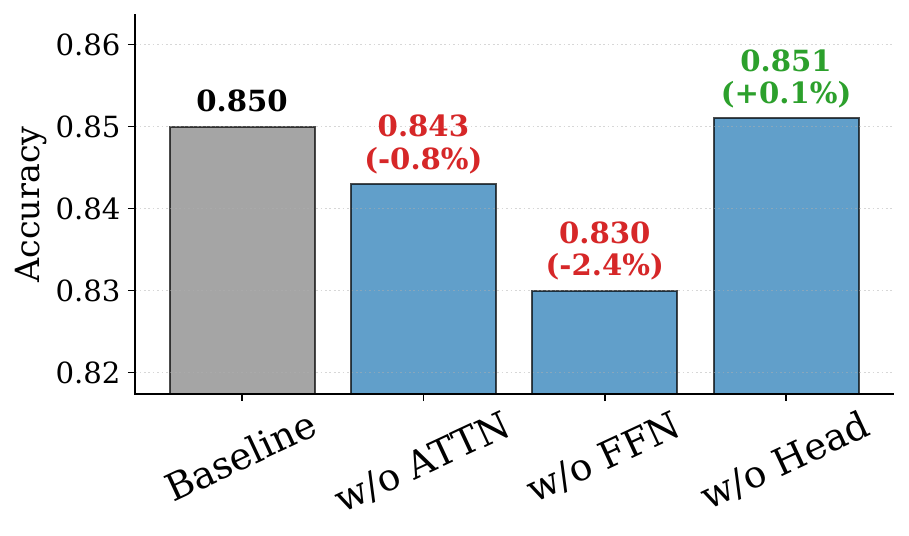}
    {\scriptsize (b) Module-wise (IID)}
  \end{minipage}
  \hfill
  \begin{minipage}[b]{0.32\textwidth}
    \centering
    \includegraphics[width=\linewidth]{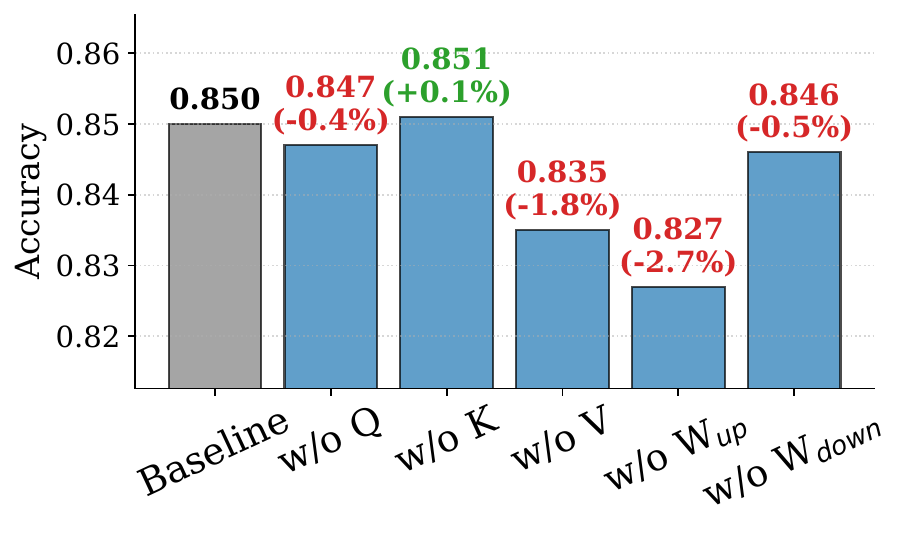}
    {\scriptsize (c) Component-wise (IID)}
  \end{minipage}

  \begin{minipage}[b]{0.32\textwidth}
    \centering
    \includegraphics[width=\linewidth]{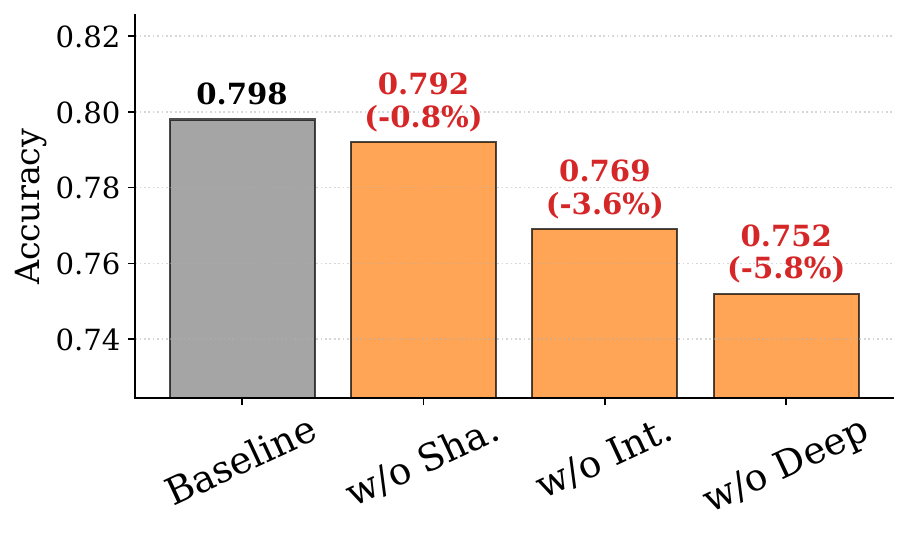}
    {\scriptsize (d) Layer-wise (Non-IID)}
  \end{minipage}
  \hfill
  \begin{minipage}[b]{0.32\textwidth}
    \centering
    \includegraphics[width=\linewidth]{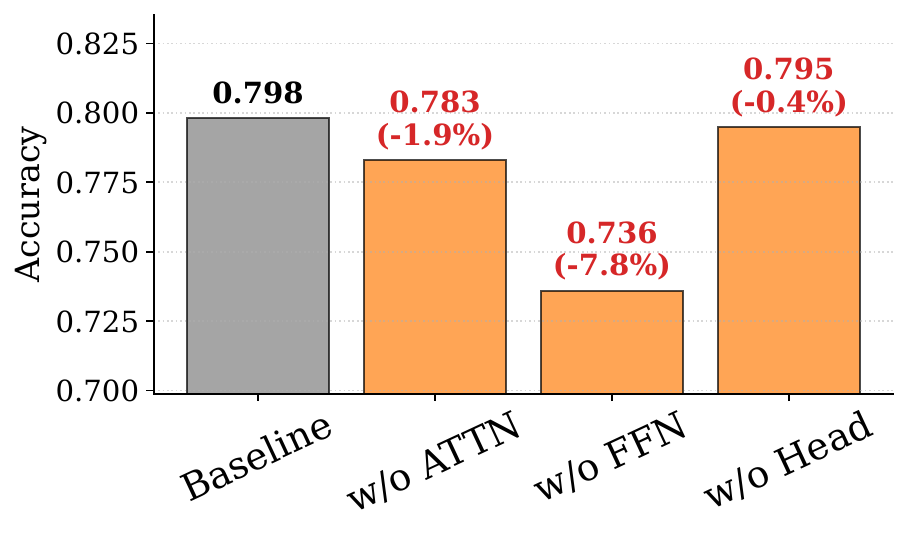}
    {\scriptsize (e) Module-wise (Non-IID)}
  \end{minipage}
  \hfill
  \begin{minipage}[b]{0.32\textwidth}
    \centering
    \includegraphics[width=\linewidth]{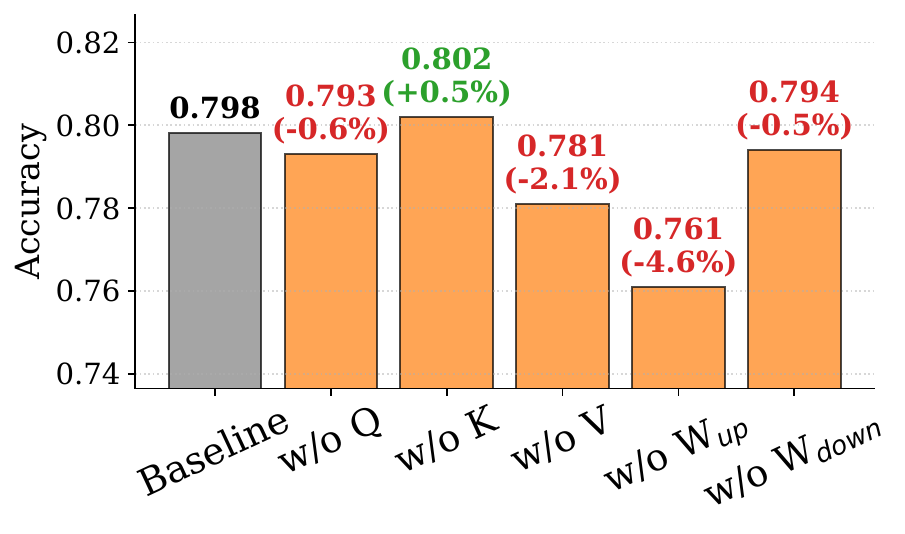}
    {\scriptsize (f) Component-wise (Non-IID)}
  \end{minipage}
  
  \caption{\textbf{Empirical ablation in federated VLM Fine-tuning on Qwen-VL-3B model.} Experiments are evaluated on Fed-FGVC dataset under IID (a-c) and Non-IID (d-f) settings. "w/o" indicates the corresponding parameters are frozen during FL fine-tuning. (a)(d) Layer-wise fine-tuning. (b)(e) Module-wise fine-tuning. (c)(f) Component-wise fine-tuning.}
  \label{fig:ablation_qwen}
\end{figure*}

\textbf{Cross-Architecture Generalization.}
We first repeat the layer-wise, component-wise, and temporal analyses on Qwen2.5-VL-3B using Fed-FGVC under the same federated fine-tuning setting. As shown in Fig.~\ref{fig:ablation_qwen}(a) and (d), freezing deeper layers causes greater performance degradation than freezing shallow layers, reproducing the depth-dependent pattern observed on Show-O. Moreover, Fig.~\ref{fig:ablation_qwen}(c) and (f) show that the FFN up-projection ($W_{up}$) and attention value projection ($V$) remain more sensitive to freezing, whereas components such as $Q$ and $K$ are more tolerant. These results support the cross-architecture generalizability of Insights 1 and 2.

\begin{figure*}[t]
  \centering
  \begin{minipage}[t]{0.49\textwidth}
    \centering
    \includegraphics[width=0.8\linewidth]{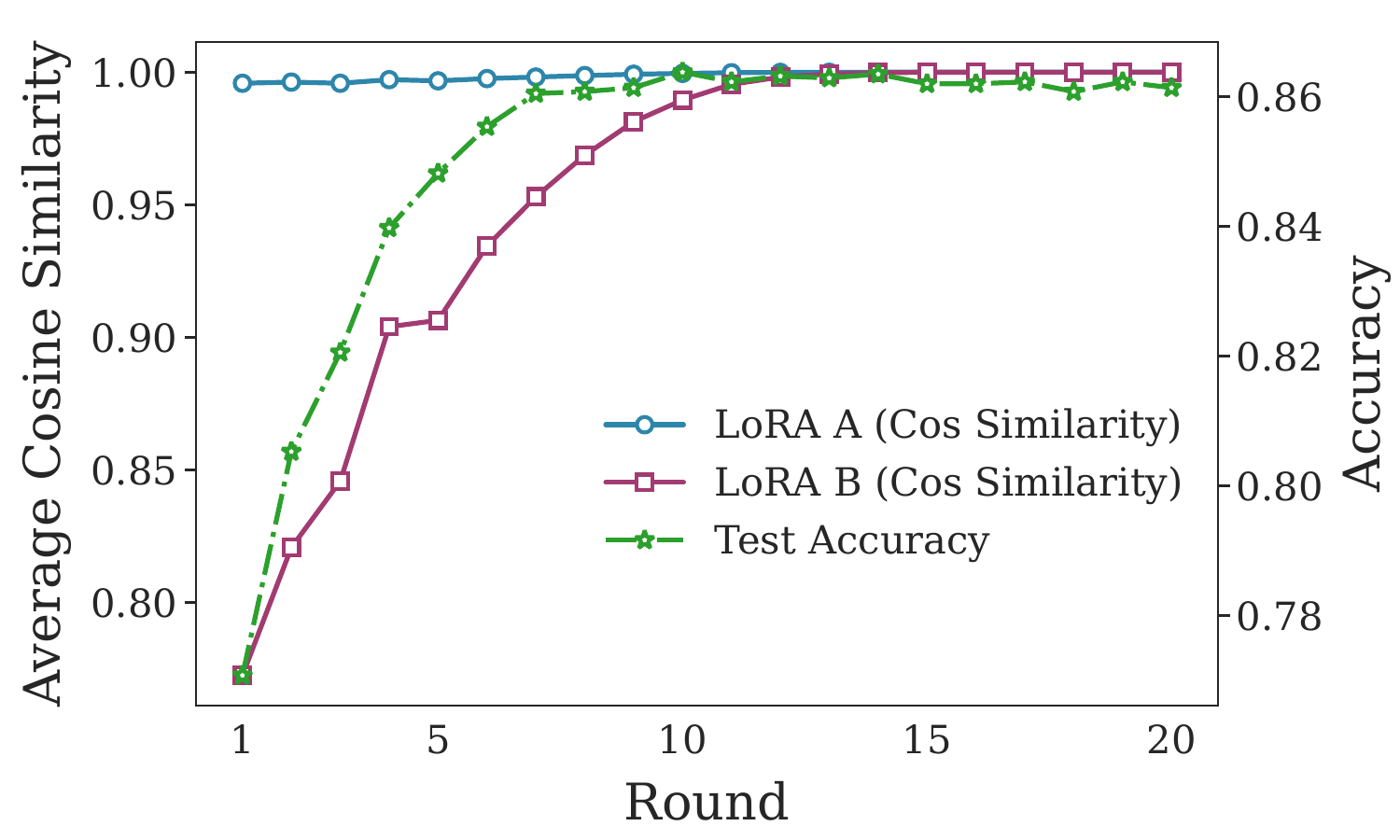}

  \end{minipage}
  \begin{minipage}[t]{0.49\textwidth}
    \centering
    \includegraphics[width=0.8\linewidth]{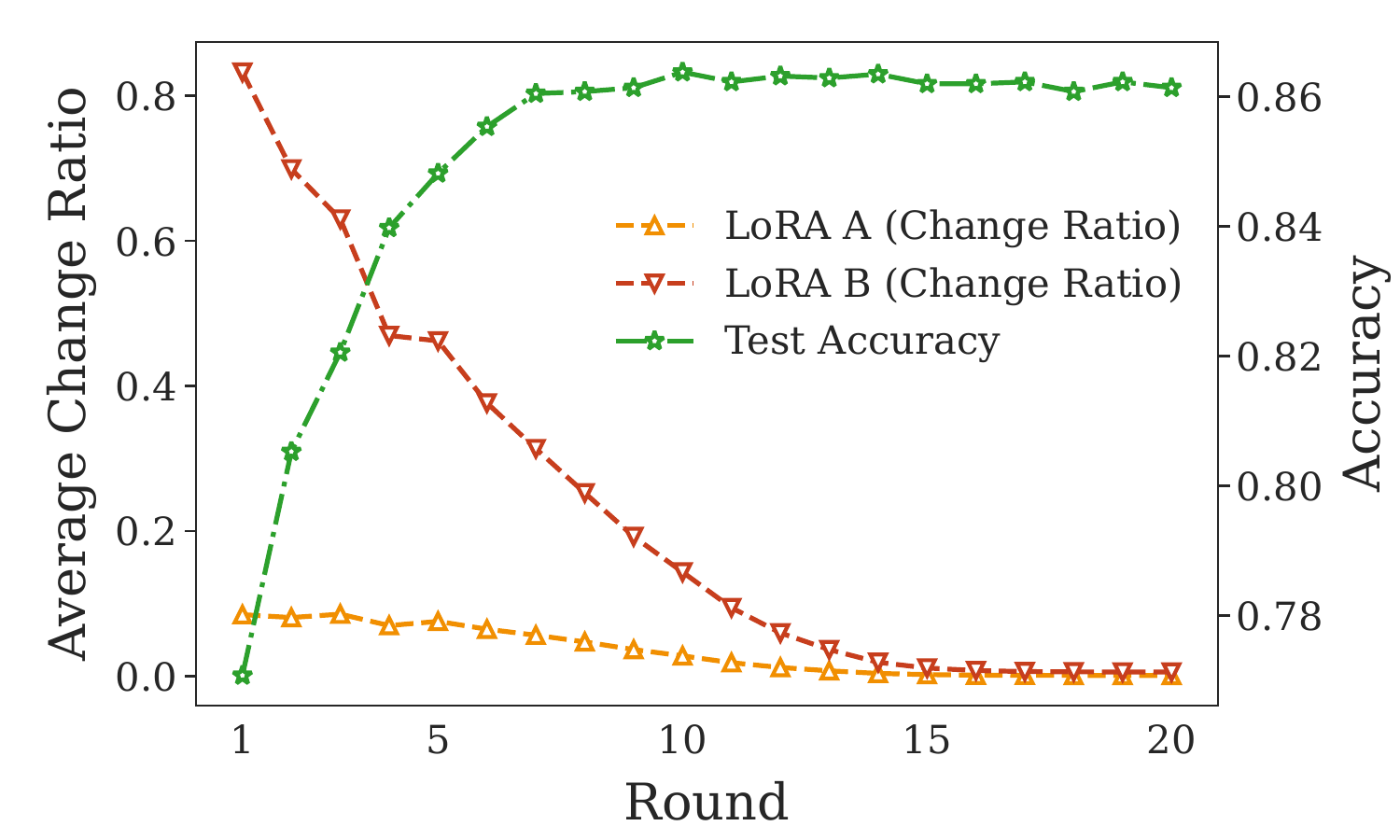}

  \end{minipage}
  \caption{Dynamics of the statistical properties of the LoRA A and B matrices throughout federated VLM fine‑tuning on Qwen-VL-3B model. \textbf{Left-figure}: Parameter cosine similarity and corresponding global accuracy. \textbf{Right-figure}: Parameter relative change ratio and corresponding global accuracy.}
  \label{fig:qwen_dynamics_view}
\end{figure*}

The temporal analysis in Fig.~\ref{fig:qwen_dynamics_view} further shows that LoRA $A$ stabilizes earlier than LoRA $B$ on Qwen2.5-VL-3B, consistent with the behavior observed on Show-O. This result supports the cross-architecture generalizability of Insight 3 and motivates the asynchronous freezing of LoRA $A$.

\begin{figure*}[t]

  \centering
  \begin{minipage}[b]{0.32\textwidth}
    \centering
    \includegraphics[width=\linewidth]{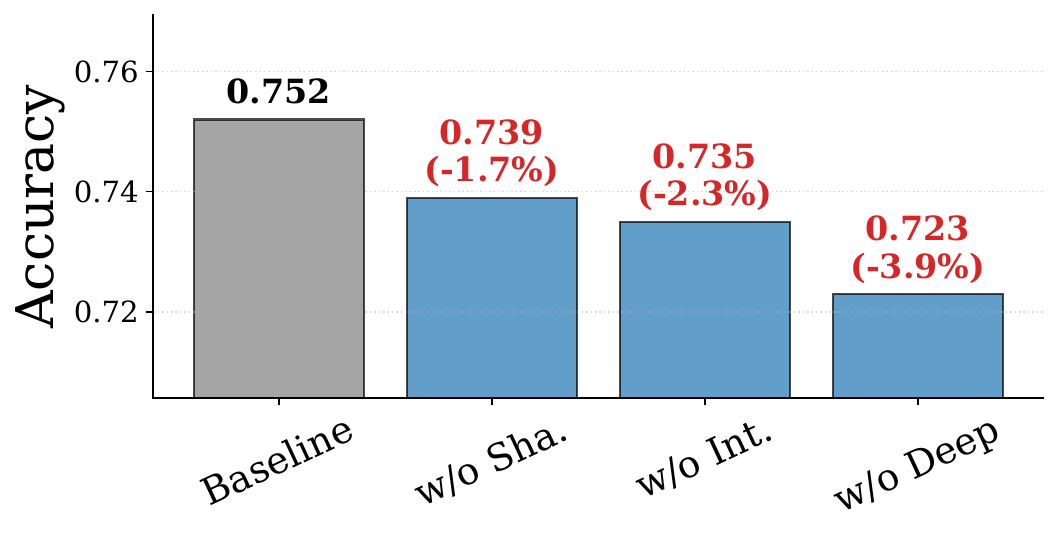}
    {\scriptsize (a) Layer-wise (IID)}
  \end{minipage}
  \hfill
  \begin{minipage}[b]{0.32\textwidth}
    \centering
    \includegraphics[width=\linewidth]{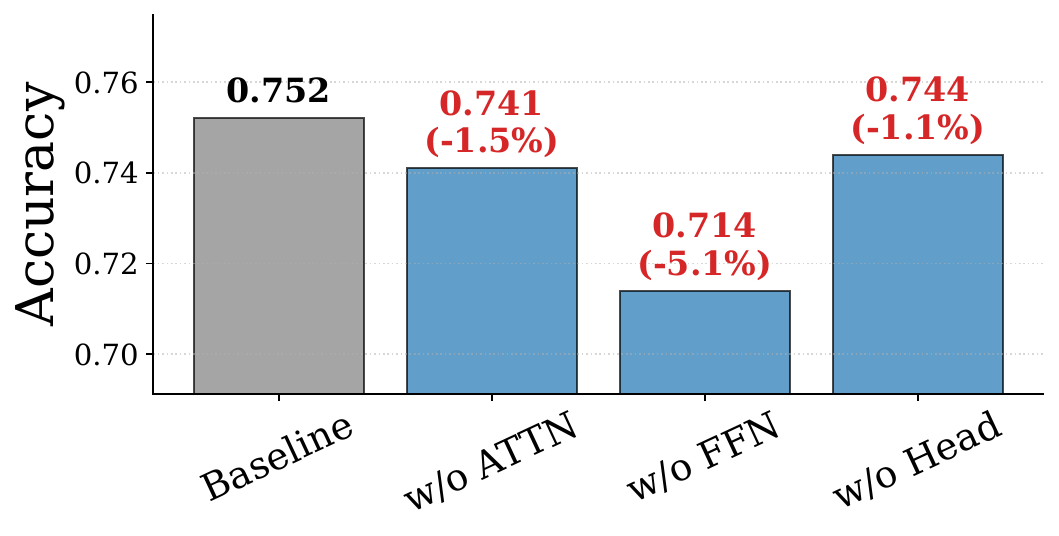}
    {\scriptsize (b) Module-wise (IID)}
  \end{minipage}
  \hfill
  \begin{minipage}[b]{0.32\textwidth}
    \centering
    \includegraphics[width=\linewidth]{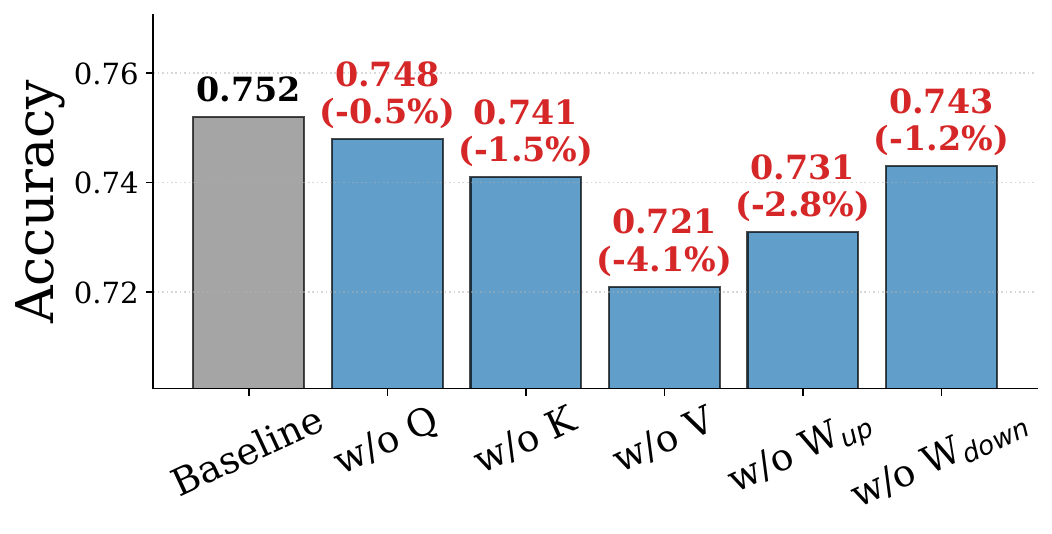}
    {\scriptsize (c) Component-wise (IID)}
  \end{minipage}

  \begin{minipage}[b]{0.32\textwidth}
    \centering
    \includegraphics[width=\linewidth]{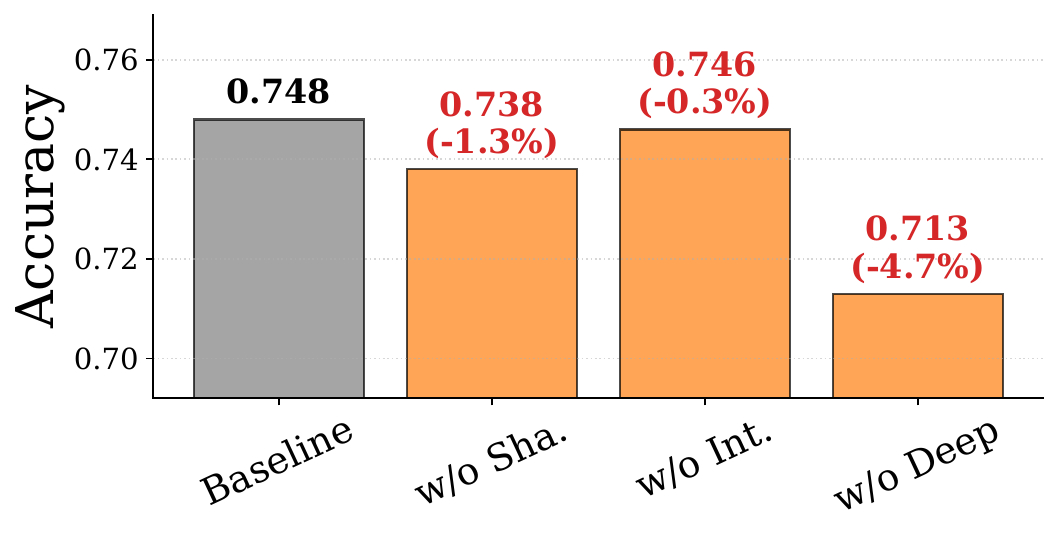}
    {\scriptsize (d) Layer-wise (Non-IID)}
  \end{minipage}
  \hfill
  \begin{minipage}[b]{0.32\textwidth}
    \centering
    \includegraphics[width=\linewidth]{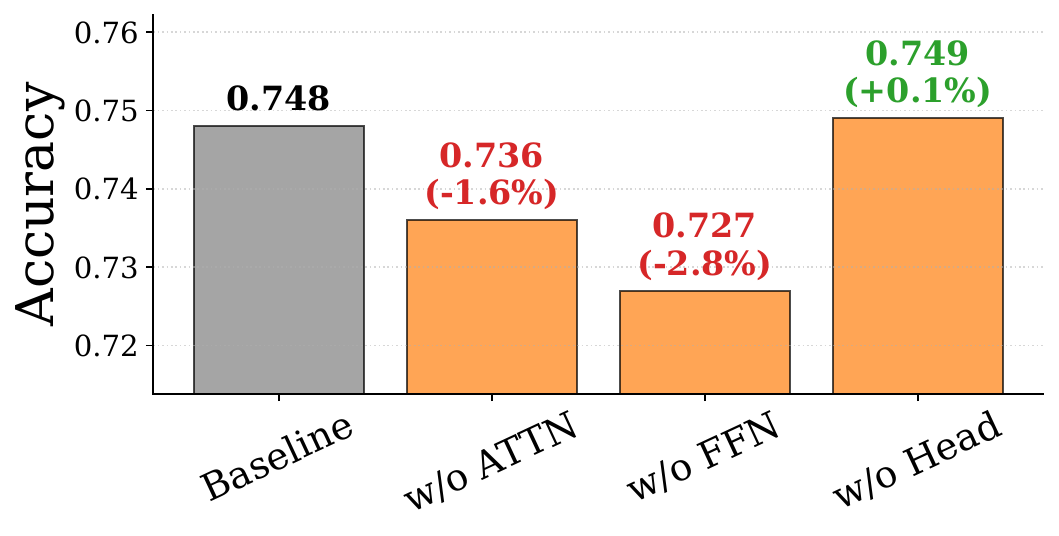}
    {\scriptsize (e) Module-wise (Non-IID)}
  \end{minipage}
  \hfill
  \begin{minipage}[b]{0.32\textwidth}
    \centering
    \includegraphics[width=\linewidth]{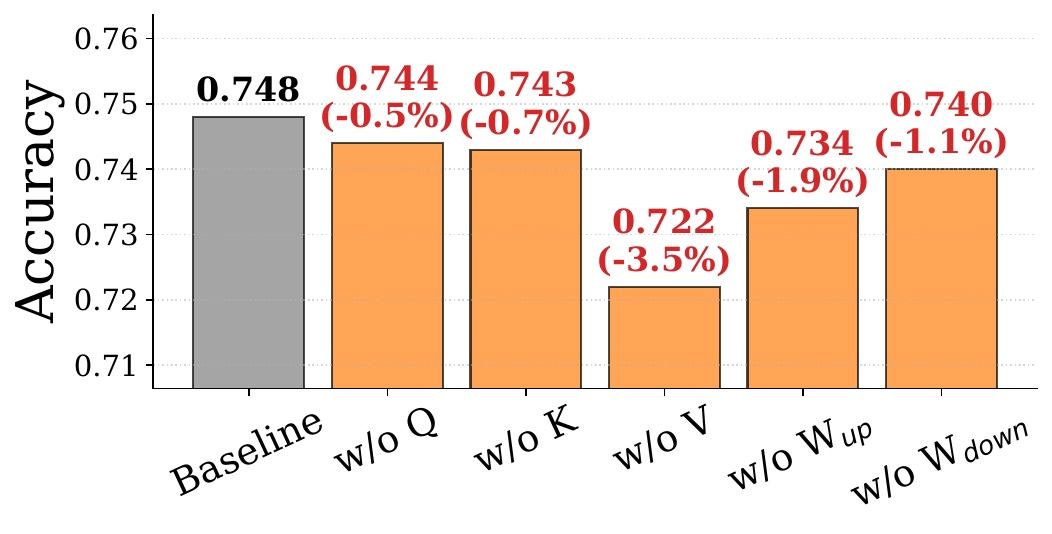}
    {\scriptsize (f) Component-wise (Non-IID)}
  \end{minipage}
  
  \caption{\textbf{Empirical ablation in federated VLM Fine-tuning on Show-O model.} Experiments are evaluated on Fed-SLAKE dataset under IID (a-c) and Non-IID (d-f) settings. "w/o" indicates the corresponding parameters are frozen during FL fine-tuning. (a)(d) Layer-wise fine-tuning. (b)(e) Module-wise fine-tuning. (c)(f) Component-wise fine-tuning.}
  \label{fig:ablation_showo_SLAKE}
\end{figure*}

\begin{figure*}[t]

  \centering
  \begin{minipage}[b]{0.32\textwidth}
    \centering
    \includegraphics[width=\linewidth]{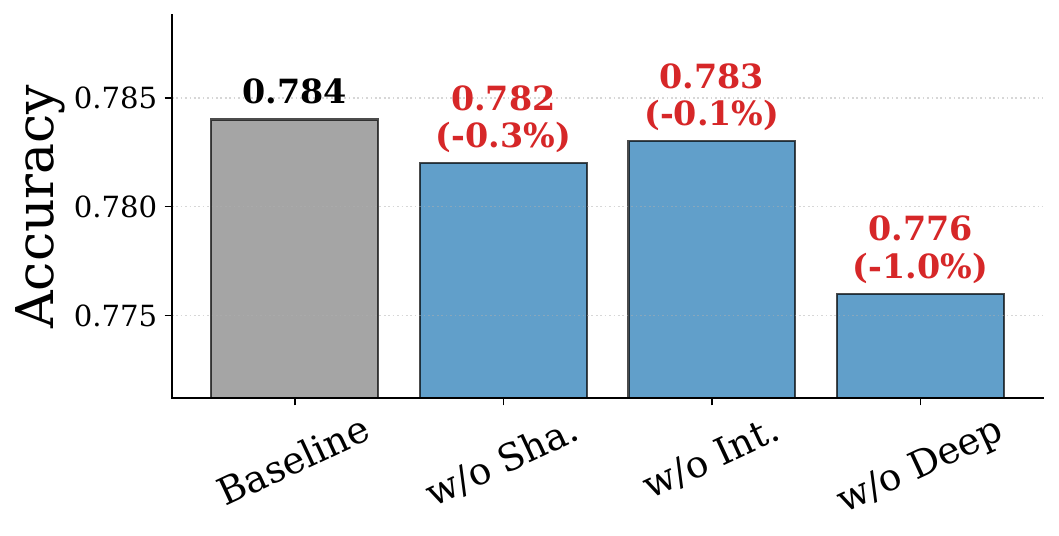}
    {\scriptsize (a) Layer-wise (IID)}
  \end{minipage}
  \hfill
  \begin{minipage}[b]{0.32\textwidth}
    \centering
    \includegraphics[width=\linewidth]{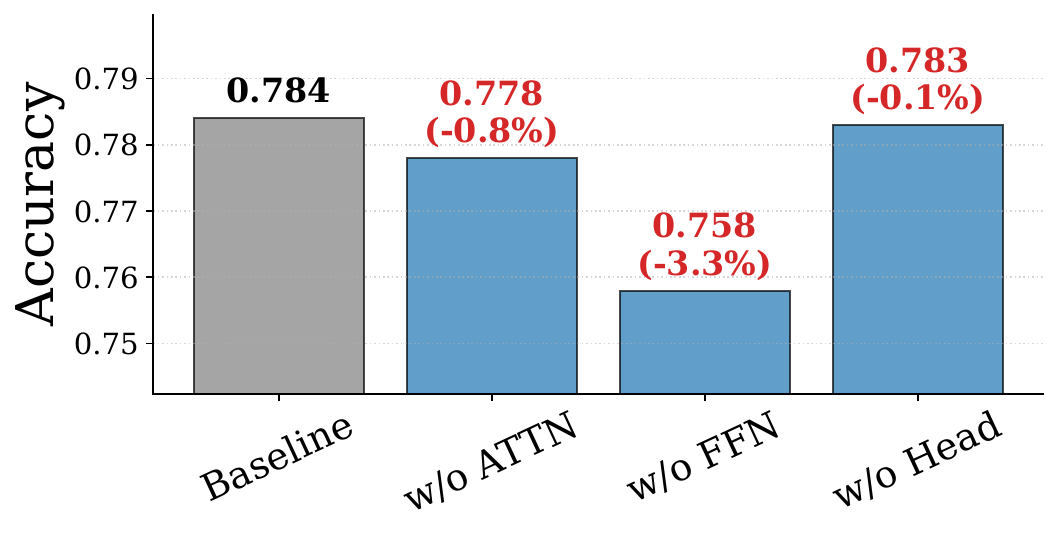}
    {\scriptsize (b) Module-wise (IID)}
  \end{minipage}
  \hfill
  \begin{minipage}[b]{0.32\textwidth}
    \centering
    \includegraphics[width=\linewidth]{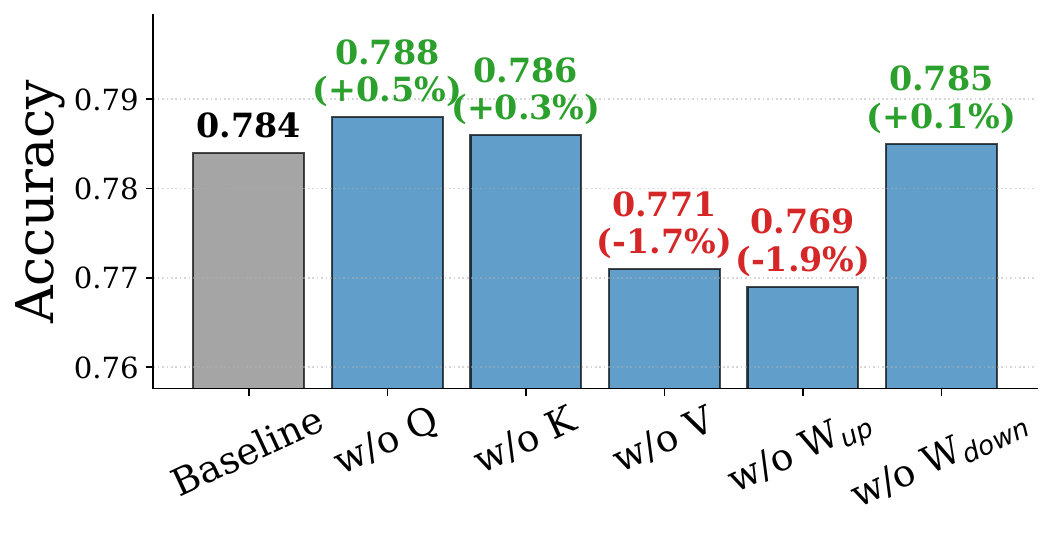}
    {\scriptsize (c) Component-wise (IID)}
  \end{minipage}

  \begin{minipage}[b]{0.32\textwidth}
    \centering
    \includegraphics[width=\linewidth]{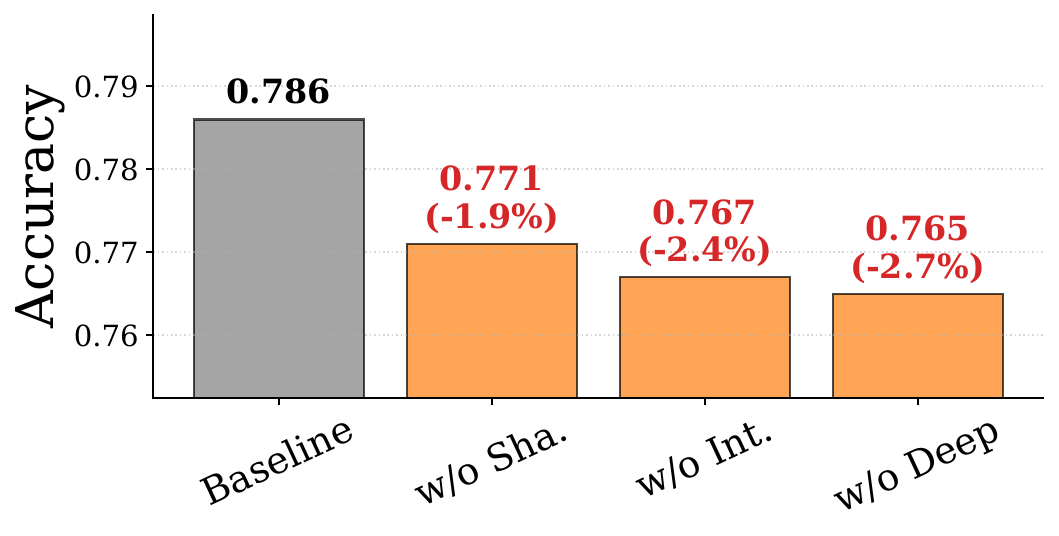}
    {\scriptsize (d) Layer-wise (Non-IID)}
  \end{minipage}
  \hfill
  \begin{minipage}[b]{0.32\textwidth}
    \centering
    \includegraphics[width=\linewidth]{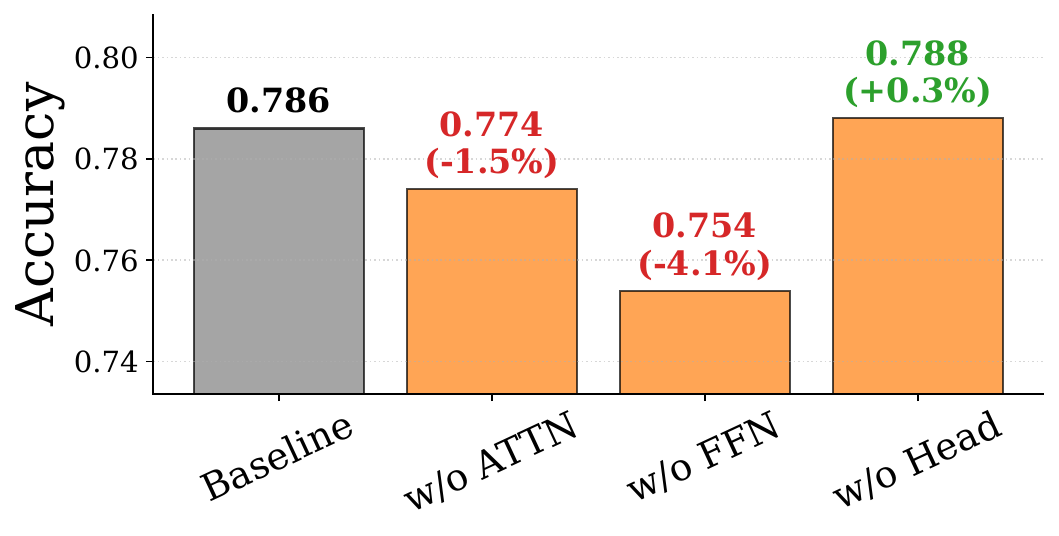}
    {\scriptsize (e) Module-wise (Non-IID)}
  \end{minipage}
  \hfill
  \begin{minipage}[b]{0.32\textwidth}
    \centering
    \includegraphics[width=\linewidth]{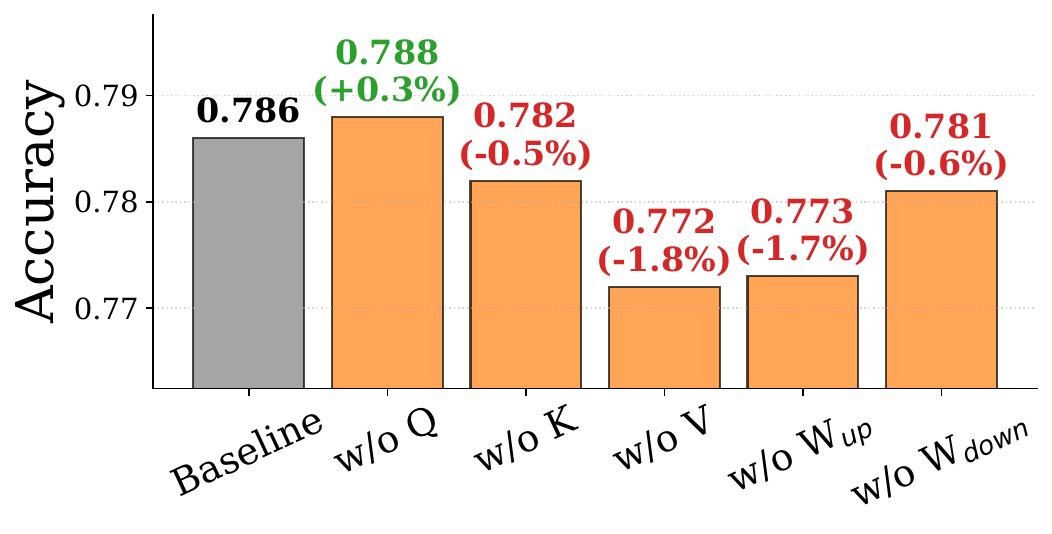}
    {\scriptsize (f) Component-wise (Non-IID)}
  \end{minipage}
  
  \caption{\textbf{Empirical ablation in federated VLM Fine-tuning on Qwen-VL-3B model.} Experiments are evaluated on Fed-SLAKE dataset under IID (a-c) and Non-IID (d-f) settings. "w/o" indicates the corresponding parameters are frozen during FL fine-tuning. (a)(d) Layer-wise fine-tuning. (b)(e) Module-wise fine-tuning. (c)(f) Component-wise fine-tuning.}
  \label{fig:ablation_qwen_SLAKE}
\end{figure*}

\textbf{Cross-Dataset Generalization.}
We further repeat the layer-wise and component-wise ablations on the Fed-SLAKE VQA dataset using both Show-O and Qwen2.5-VL-3B. As shown in Figs.~\ref{fig:ablation_showo_SLAKE} and \ref{fig:ablation_qwen_SLAKE}, the depth- and component-dependent patterns remain consistent under both IID and Non-IID settings. Freezing deeper layers generally causes larger performance degradation than freezing shallow layers, while $W_{up}$ and $V$ remain more sensitive than secondary components such as $Q$ and $K$. These results show that the identified depth and component asymmetries are not specific to Fed-FGVC and persist across datasets with different task characteristics.

Overall, the depth- and component-level asymmetries generalize across both architectures and datasets, while the different stabilization behaviors of LoRA $A$ and $B$ remain consistent across architectures.

\section{More Implementation Details}
\label{ref:more_imp_detail}
All experiments are conducted on NVIDIA L40S GPUs. We set the batch size to 4, adopt LoRA~\cite{hu2021lora} with a dropout rate of 0.05, and use AdamW as the optimizer.

\input{table/supp/ablation/ablation_dfsg}

\paragraph{\textbf{Model Specific Settings.}}
For the Show-O model~\cite{xie2024show}, we set the codebook size to 8192 and the learning rate to $5 \times 10^{-5}$.
For the Qwen-VL model~\cite{bai2025qwen25vltechnicalreport}, we use a learning rate of $1 \times 10^{-4}$. The image resolution is constrained with minimum pixels of 25,088 and maximum pixels of 125,440.

\paragraph{\textbf{Federated Learning Settings.}} We conduct federated training for 50 communication rounds across all datasets, during which all FL approaches exhibit little to no accuracy gain with more rounds. In each round, we adopt full client participation, and every client performs 1 local training epoch.

For datasets, we adopt the IID and Non-IID settings from the original datasets (Fed-FGVC and Fed-SLAKE), following FedVLMBench~\cite{zheng2025fedvlmbench}. Under the IID setting, client data are evenly distributed across categories or themes. In contrast, the Non-IID setting is constructed based on data categories (e.g., in Fed-FGVC) or themes differences (e.g., in Fed-SLAKE), representing an extremely heterogeneous scenario in which the data distributions across clients are entirely distinct.

\paragraph{\textbf{Baselines Implementation Details.}}
\begin{itemize}
    \item \textbf{FLASC}~\cite{kuo2024federated}: Since FLASC optimizes client-side upload parameters to update the server model rather than performing direct aggregation, it is unable to generate responses following predefined templates during the initial training phase, which can easily lead to optimization collapse. To address this issue, we employ FedAvg~\cite{mcmahan2017communication} in the first round to average client weights, ensuring the model acquires the capability to generate responses according to predefined templates. Subsequently, we adopt the original FLASC method for continuous optimization.
    \item \textbf{Fed-SB}~\cite{singhal2025fed}: As FedSB exhibits weaker performance at low ranks, we implement it with a rank of 160, following the setting in the original paper.
    \item \textbf{FedSA-LoRA}~\cite{guo2025selective}: FedSA-LoRA is a state-of-the-art method designed for personalized federated learning (PFL). To evaluate its performance of global model in traditional VLM federated fine-tuning, we follow the authors' advice and perform average aggregation of the LoRA B matrices after training to obtain the final global model.
    \item  \textbf{FedIT}~\cite{zhang2024towards} and \textbf{FFA‑LoRA}~\cite{sun2024improving}: We train both methods following their original implementation specifications.
\end{itemize}

\section{More Experiments}
\label{appendix:more_exp}
\subsection{Additional Ablation Study}
To further validate the specific roles of our proposed Dual-Factor Stability Gating (DFSG) module, which comprises Directional Maturity (DM) and Inter-Client Consensus Score (ICCS), we conduct an additional ablation experiment on the Fed-SLAKE and Fed-FGVC datasets. 

As shown in Tab.~\ref{tab:more_ablation_dfsg}, removing the Inter-Client Consensus Score leads to a noticeable performance drop from 0.627 to 0.572 on Fed-FGVC dataset. This demonstrates that relying solely on DM is insufficient for robust parameters stability detection. While DM ensures the geometric alignment of client updates towards a local minimum, it cannot distinguish between meaningful convergence and deceptive artifacts caused by shrinking update magnitudes. The ICCS plays a critical role by evaluating the signal-to-noise ratio of updates based on their magnitudes relative to inter-client variance. By incorporating ICCS, DFSG ensures that parameter reduction is only activated when updates are both directionally consistent and possess a strong consensus signal, thereby maintaining the stability of fine-tuning process and performance of the global model.

\input{table/supp/ablation/parameter_sensitivity}

\subsection{Parameter Sensitivity Analysis.}
\label{appendix:parameter_sensit}
Our method involves three key gating and energy-retention hyperparameters: the \textit{Directional Maturity} threshold $\tau_{\rho}$, the \textit{Inter-Client Consensus Score} threshold $\tau_{\nu}$, and the \textit{Energy Bound} $\eta$. To assess how sensitive the model performance is to these hyperparameters across different datasets, we conduct comprehensive parameter-sensitivity experiments on both the Fed-SLAKE and Fed-FGVC datasets.

As shown in Tab.~\ref{tab:param_sensitivity}, aside from the Directional Maturity threshold $\tau_{\rho}$, our method exhibits limited sensitivity to the remaining hyperparameters, as variations in $\tau_{\nu}$ and $\eta$ lead to minor performance fluctuations (within 2\% on Fed-SLAKE and 9\% on Fed-FGVC). In contrast, $\tau_{\rho}$ acts as a critical gatekeeper that determines when stable parameters should be frozen. A lower threshold (below 0.99) triggers premature freezing before parameters have fully converged, resulting in substantial performance degradation (nearly 60\% performance drop on Fed-FGVC dataset). In summary, these findings suggest that our hyperparameter settings align well with the general principles of VLM federated fine‑tuning and remain robust across different datasets.

\input{table/supp/efficiency/computational_cost}

\subsection{Computational Overhead Analysis}
\label{appendix:computation}
To evaluate the computational efficiency of our method, we compare the average single-round training and aggregation cost (time) between our method and baseline approaches on Fed-FGVC dataset. 

As shown in Tab.\ref{tab:comp_cost}, although our method increases the server-side aggregation time to 0.851s due to the need to continuously monitor parameter stability and perform freezing or rank slicing, this overhead remains negligible—less than 1\% of the total training computation cost per round. In contrast, our approach achieves a substantial reduction in communication cost, lowering the average transmission overhead by 66.5\% (see Tab.1 in our main paper). This further demonstrates the practical applicability of our method in real-world federated settings.

\subsection{Performance at a Matched Communication Budget}
\label{appendix:matched_budget}
To evaluate how effectively each method uses a fixed communication budget, we compare their existing Fed-SLAKE training trajectories at a shared cumulative budget of $300$M transmitted parameters. The budget counts uploads and downloads across all participating clients. For each method, we report the accuracy at the last evaluation whose cumulative communication does not exceed this budget, following the experimental settings in Sec.~\ref{subsec:setup} and Appendix~\ref{ref:more_imp_detail}.

\input{table/supp/efficiency/matched_budget}

As shown in Tab.~\ref{tab:matched_budget}, AAFT achieves the highest accuracy of $72.83\%$, exceeding Fed-SB, the strongest baseline at this budget, by $1.67$ percentage points. This comparison complements the final performance and average communication costs in the main paper: with the same cumulative transmission budget, AAFT attains stronger task performance, supporting the effectiveness of allocating communication according to module-level adaptation dynamics.

\subsection{Communication Cost Including Metadata}
\label{appendix:communication_bytes}
We further quantify communication in bytes by accounting for both numerical payloads and method-specific metadata. Numerical payloads are counted at FP32 precision, using four bytes per transmitted parameter. Metadata includes sparse support information for FLASC and freezing, rank-control, and monitoring information for AAFT. Following the single-task comparison in Tab.~\ref{tab:method-comparison}, we average uploads and downloads per client per round across the four single-task benchmarks. We use decimal units, with $1$ MB equal to $10^6$ bytes.

\input{table/supp/efficiency/communication_bytes}

Table~\ref{tab:communication_bytes} shows that AAFT requires approximately $21.60$ MB, compared with $64.40$ MB for FedIT, retaining a communication reduction of approximately $66.5\%$ after including metadata. AAFT's bitmap-encoded control and monitoring information averages $423$ bytes per client per round, approximately $0.002\%$ of its total traffic. For FLASC, support metadata accounts for $10.28\%$ of the total $19.17$ MB. These results show that AAFT implements adaptive communication allocation with lightweight control information while preserving substantial savings in total transmitted bytes.

\subsection{Adaptive Freezing under Non-IID Data}
\label{appendix:non_iid_aaf}
We examine the contribution of AAF under the Non-IID partitions of Fed-SLAKE and Fed-FGVC described in Appendix~\ref{ref:more_imp_detail}. We compare AAF enabled and disabled while keeping the remaining configuration unchanged. This ablation isolates the effect of stopping updates and synchronization for the parameters selected by AAF, while active LoRA $B$ channels remain trainable for continued client-specific adaptation. Communication is averaged across the two datasets, using the per-client, per-round parameter count defined in Sec.~\ref{subsec:setup}.

\input{table/supp/ablation/non_iid_aaf}

Enabling AAF reduces average communication from $14.6$M to $5.3$M parameters, a reduction of $63.7\%$, while attaining accuracies of $0.731$ on Fed-SLAKE and $0.472$ on Fed-FGVC. Relative to the corresponding runs without AAF, the accuracy changes are $-1.0$ and $-2.3$ percentage points, respectively. Together with the main-paper ablation in Tab.~\ref{tab:ablation-study}, these results establish that AAF's substantial communication benefit extends to heterogeneous client data and provides a favorable operating point for communication-constrained adaptation.

\subsection{Sensitivity to LoRA Channel Ordering}
\label{appendix:epr_ordering}
We evaluate how LoRA channel ordering affects EPR's communication decisions on Fed-FGVC under the IID setting. Using LoRA rank $r=8$ and a fixed training seed of $0$, we compare the original ordering with two fixed paired permutations, generated with permutation seeds $1$ and $2$. Each permutation is applied once after global initialization to the columns of $B$ and the corresponding rows of $A$. For a permutation matrix $P$, the transformed factors satisfy
\begin{equation}
    B'=BP,\qquad A'=P^\top A,\qquad B'A'=BA.
    \label{eq:paired_lora_permutation}
\end{equation}
All clients start from the same globally permuted factors, and the subsequent training follows the same configuration. We report final accuracy, average communication, and component-wise mean retained ranks for the secondary projections $Q$, $K$, and $W_{down}$.

\input{table/supp/ablation/epr_ordering}
\FloatBarrier

As shown in Tab.~\ref{tab:epr_ordering}, final accuracy ranges from $61.925\%$ to $62.701\%$ across the three orderings, a span of $0.776$ percentage points. Average communication changes by less than $0.44\%$ relative to the original ordering, and the largest cross-ordering span in component-wise mean retained rank is below $0.11$. Thus, the tested paired reorderings preserve similar performance and communication costs, providing direct empirical support for the stability of EPR's rank-allocation behavior across these equivalent initial parameterizations.

\input{fig/supp/cka/cka_fig}

\begin{figure}[t] 
    \centering
    \includegraphics[width=0.9\linewidth]{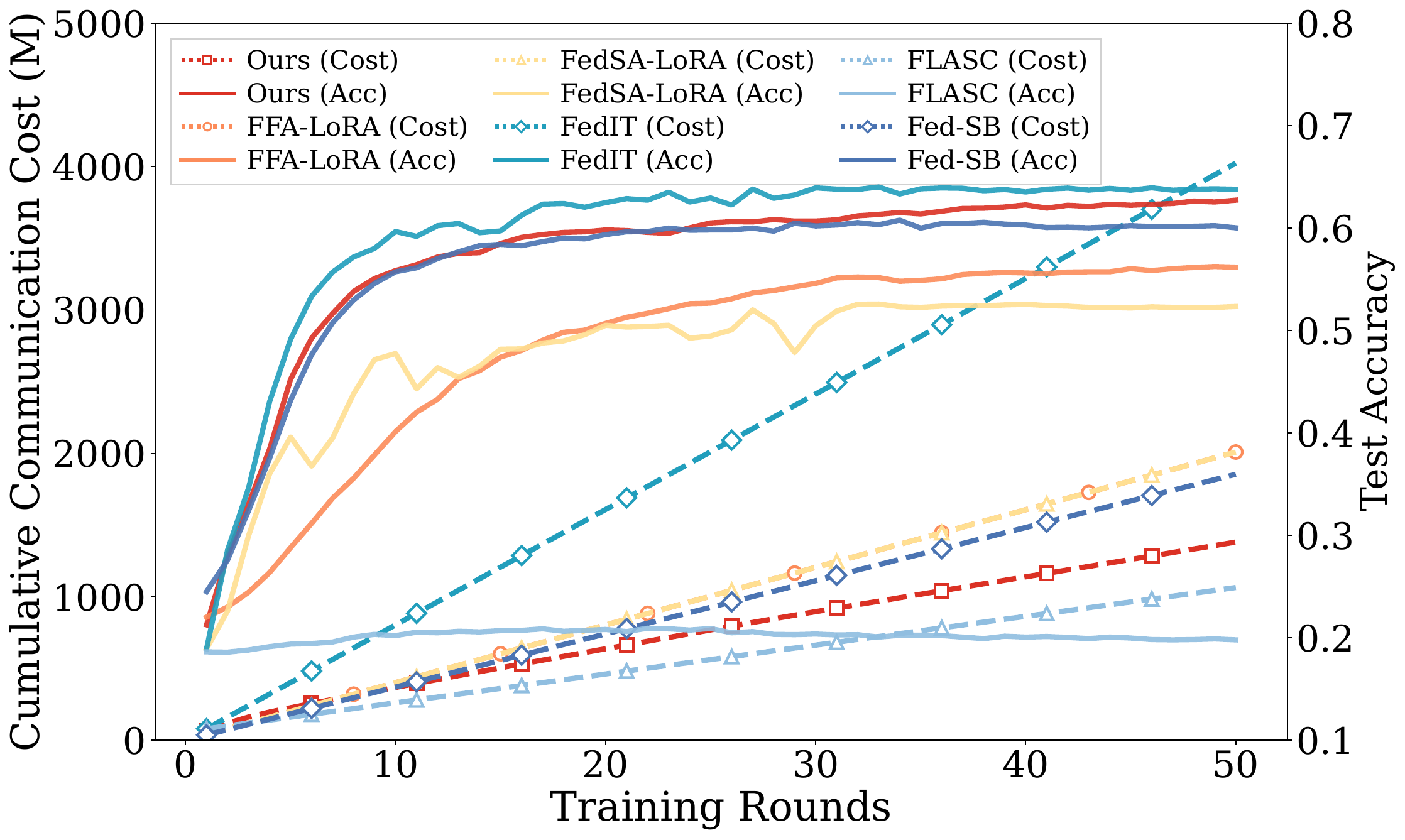}
   
\caption{Communication-accuracy trade-off on Fed-FGVC dataset. Solid and dashed lines denote test accuracy and cumulative communication cost during fine-tuning, respectively. AAFT achieves near-SOTA performance with significantly reduced overhead.}
\label{Fig:comm_cost_acc_fgvc} 
\end{figure}

\section{Discussion and Limitations}
The depth- and component-level asymmetries reflect the representational hierarchy of VLMs and can inform selective layer and module allocation beyond LoRA. The temporal asymmetry between $A$ and $B$ stems from low-rank factorization dynamics. Investigating analogous stabilization in other modular or factorized PEFT methods, such as DoRA's decoupled magnitude and direction, is a promising direction for future work.

AAFT relies on several stability-related hyperparameters and introduces additional server-side monitoring for adaptive freezing and rank slicing. Although our sensitivity and computational overhead analyses show that these costs are generally mild, transferring AAFT to substantially different datasets, architectures, or optimization settings may still require slight threshold adjustment. This reflects a common trade-off in adaptive communication-efficient federated fine-tuning methods, where improved communication efficiency is obtained at the cost of modest additional control logic.

%% file: sec/4_theory_supp.tex
\setcounter{secnumdepth}{2}
\section{Theoretical Analysis}
\label{appendix:theory}

\setcounter{lemma}{0}
\setcounter{assumption}{0}
\setcounter{theorem}{0}
\setcounter{corollary}{0}
\renewcommand{\thelemma}{\Alph{section}.\arabic{lemma}}
\renewcommand{\theassumption}{\Alph{section}.\arabic{assumption}}
\renewcommand{\thetheorem}{\Alph{section}.\arabic{theorem}}
\renewcommand{\thecorollary}{\Alph{section}.\arabic{corollary}}

\paragraph{Purpose and scope.}
This appendix connects AAFT's stability and energy-retention criteria to
its global stationarity bound. We first express freezing and rank slicing
as perturbations to a reference federated LoRA update. We then derive an
explicit freezing-error bound from the DFSG consensus condition under
reference-drift and local-response assumptions, and characterize the EPR
error through discarded update energy. Finally, we combine these results
in a single convergence analysis. For EPR, we analyze an idealized rule
that masks updates after local optimization and retains a target fraction
of their current energy.

\paragraph{Reference and actual update directions.}
Let $\theta_t$ be the vector of all shared LoRA parameters at communication
round $t$, including coordinates that have been frozen. We consider full
participation of $N>1$ clients with fixed weights $p_i\ge0$ satisfying
$\sum_{i=1}^N p_i=1$. Client $i$ has local objective $F_i$, and the global
objective is
\begin{equation}
    F(\theta)=\sum_{i=1}^N p_iF_i(\theta).
    \label{eq:global_objective}
\end{equation}
Let $\mathcal F_t$ denote the training history available before the new
randomness of round $t$. Conditioning on $\mathcal F_t$ fixes the current
model and all earlier decisions; the expectation then averages over the
randomness of the current local training. We use $\|\cdot\|$ for the
Euclidean norm of a vector and $\|\cdot\|_F$ for the Frobenius norm of a
matrix. The operator $\operatorname{vec}$ stacks the entries of a matrix
into a vector, preserving its norm. All squared update norms and error
bounds used below are assumed to have finite expectations.

Starting from the same current model and optimizer states, and using the
same local stochastic-gradient randomness, define three update directions:
\begin{enumerate}[leftmargin=1.2em]
    \item $d_t$ is the reference direction from FedAvg-based federated
    LoRA with all coordinates active;
    \item $d_t^{\mathrm{AAF}}$ is the direction after applying AAF
    freezing, before the EPR mask; and
    \item $\widetilde d_t$ is the AAFT direction after both operations.
\end{enumerate}
Each comparison is within the current round. The two signed errors are
\begin{equation}
\begin{aligned}
    e_t^{\mathrm{freeze}}&:=d_t^{\mathrm{AAF}}-d_t,\\
    e_t^{\mathrm{slice}}&:=\widetilde d_t-d_t^{\mathrm{AAF}}.
\end{aligned}
    \label{eq:aaft_signed_errors}
\end{equation}
Their sum is the total perturbation,
\begin{equation}
    e_t:=\widetilde d_t-d_t
    =e_t^{\mathrm{freeze}}+e_t^{\mathrm{slice}},
    \label{eq:aaft_error_split}
\end{equation}
and the actual update is
\begin{equation}
    \theta_{t+1}=\theta_t-\gamma\widetilde d_t
    =\theta_t-\gamma(d_t+e_t),
    \label{eq:aaft_inexact_update}
\end{equation}
where $\gamma>0$ is a fixed effective update stepsize. Throughout this
analysis, local and aggregated update tensors are expressed in the same
direction units as $d_t$: a parameter increment is $-\gamma$ times its
corresponding direction. The gate tensors and their numerical stabilizer
are scaled consistently in these units.

\paragraph{Reference FedAvg conditions.}
We separate the bias and variance already present in the reference
federated update from the two additional AAFT perturbations.

\begin{assumption}[Reference FedAvg update conditions]
\label{assump:inexact_fed}
Assume that the following hold for finite, non-negative,
$\mathcal F_t$-measurable quantities $\beta_t^2$ and $\sigma_t^2$.
\begin{enumerate}[leftmargin=1.2em]
    \item The global objective $F$ is lower bounded by $F^\star$ and is
    $L$-smooth for some $L>0$:
    \begin{equation}
        F(y)
        \le
        F(x)
        +
        \langle\nabla F(x),y-x\rangle
        +
        \frac{L}{2}\|y-x\|^2.
        \label{eq:smoothness_definition}
    \end{equation}
    \item The reference direction can be decomposed as
    \begin{equation}
        d_t
        =
        \nabla F(\theta_t)+b_t+\xi_t,
        \label{eq:reference_direction_decomposition}
    \end{equation}
    where $b_t$ is the $\mathcal F_t$-measurable bias caused by local
    training and client heterogeneity, and $\xi_t$ is zero-mean update
    noise satisfying
    \begin{equation}
    \begin{aligned}
        \mathbb E[\xi_t\mid\mathcal F_t]&=0,
        &\|b_t\|^2&\le\beta_t^2,\\
        \mathbb E[\|\xi_t\|^2\mid\mathcal F_t]
        &\le\sigma_t^2.
    \end{aligned}
        \label{eq:reference_bias_variance}
    \end{equation}
\end{enumerate}
\end{assumption}

Here $L$ is the smoothness constant of the global objective,
$\beta_t^2$ bounds standard client drift, and $\sigma_t^2$ bounds
stochastic-gradient noise. The latter two terms are already present in
standard FedAvg
analyses~\cite{li2019convergence,li2020federated,karimireddy2020scaffold}; they
are not introduced by AAFT.

\paragraph{AAF freezing error.}
Let $\mathcal M_t$ be the set of disjoint parameter blocks frozen before
round $t$, and let $P_t^{\mathrm{frz}}$ be the coordinate projection onto
their union. This projection keeps frozen coordinates and zeros all
others. It is $\mathcal F_t$-measurable because the freezing decisions
are already known. With $I$ denoting the identity operator, define
\begin{equation}
    o_t:=-P_t^{\mathrm{frz}}d_t,
    \label{eq:direct_freeze_error}
\end{equation}
\begin{equation}
    r_t:=d_t^{\mathrm{AAF}}-(I-P_t^{\mathrm{frz}})d_t.
    \label{eq:path_freeze_error}
\end{equation}
Here $o_t$ is the reference update removed from frozen coordinates, and
$r_t$ is the induced change in the updates of active coordinates. Since
the AAF direction is zero on frozen coordinates,
\begin{equation}
    e_t^{\mathrm{freeze}}=o_t+r_t.
    \label{eq:freeze_error_split}
\end{equation}
The path term $r_t$ captures coupling during local optimization. For
example, freezing a LoRA $A$ factor can affect the gradients of the active
$B$ factor at later local steps, even though $B$ remains trainable.

To connect DFSG with the freezing error, we track the update energy from
the freezing decision to the current round. Consider a block $m$ frozen after
its own gate is satisfied in round $s_m<t$. Let $u_{i,m}$ be its observed
update direction on client $i$ in that round, and let $v_m$ be the previous
aggregated direction used by the gate. Define the scalar update amplitude
$a_m$ and the weighted client bundle $\mathbf a_m$ by
\begin{equation}
    a_m:=\|v_m\|_F,\qquad
    \mathbf a_m:=(\sqrt{p_i}\,u_{i,m})_{i=1}^N.
    \label{eq:gate_update_bundle}
\end{equation}
The bundle is a concatenation of vectorized client updates, so
$\|\mathbf a_m\|^2=\sum_i p_i\|u_{i,m}\|_F^2$. This keeps local update
energy explicit even when updates from different clients cancel in the
aggregate. Write $p_{\max}:=\max_i p_i$. The consensus part of the DFSG
gate, with threshold $\tau_\nu>0$ and stabilizer $\epsilon_g>0$, is
\begin{equation}
    \nu_m:=
    \frac{a_m^2}
    {\frac{1}{N-1}\sum_{i=1}^N\|u_{i,m}-v_m\|_F^2+\epsilon_g}
    >\tau_\nu.
    \label{eq:dfsg_consensus_at_freeze}
\end{equation}
The directional-maturity test also determines the eligible blocks and
their freezing times. The energy estimate below uses the consensus
condition in Eq.~\eqref{eq:dfsg_consensus_at_freeze}.

For a later round $t$, let $d_{i,t}^m$ denote the reference local direction
on block $m$ when all coordinates are active. Its weighted bundle and
aggregate are
\begin{equation}
    \mathbf d_t^m:=(\sqrt{p_i}\,d_{i,t}^m)_{i=1}^N,
    \qquad d_t^m=\sum_{i=1}^N p_i d_{i,t}^m.
    \label{eq:reference_update_bundle}
\end{equation}
The gate constrains an observed update at $s_m$, whereas the freezing
error depends on reference updates at $t$. The following assumption
specifies how these quantities are related and how freezing affects
active coordinates.

\begin{assumption}[Reference drift, alignment, and local response]
\label{assump:dfsg_response}
For the analysis, let $z_t$ contain the current parameters, relevant optimizer states, and
schedule information needed to determine a reference update. For every
frozen block $m$, assume the following conditions on the training region
under consideration. All bounds are finite, non-negative, and
$\mathcal F_t$-measurable when used at round $t>s_m$.
\begin{enumerate}[leftmargin=1.2em]
    \item \emph{Reference update regularity.}
    There is a map $h_m(z)$ predicting the reference client bundle from
    state $z$, with Lipschitz constant $L_m$, such that
    \begin{equation}
    \begin{aligned}
        \|h_m(z)-h_m(z')\|&\le L_m\|z-z'\|,\\
        \mathbb E[\|\mathbf d_t^m-h_m(z_t)\|^2
        \mid\mathcal F_t]&\le\sigma_{t,m}^2.
    \end{aligned}
        \label{eq:reference_update_regularity}
    \end{equation}
    Here $\sigma_{t,m}$ bounds fluctuations of the local reference bundle
    around its state-based prediction.
    \item \emph{Gate-to-reference alignment.}
    The observed gate bundle satisfies
    \begin{equation}
        \|h_m(z_{s_m})-\mathbf a_m\|\le b_m,
        \label{eq:gate_reference_alignment}
    \end{equation}
    where $b_m$ bounds its mismatch with the reference prediction,
    including the influence of constraints already active at $s_m$.
    \item \emph{Local response to freezing.}
    For a sensitivity factor $\kappa_t$, the active-coordinate path term
    satisfies
    \begin{equation}
        \mathbb E[\|r_t\|^2\mid\mathcal F_t]
        \le\kappa_t^2\sum_{m\in\mathcal M_t}
        \mathbb E[\|\mathbf d_t^m\|^2\mid\mathcal F_t].
        \label{eq:local_response_to_freezing}
    \end{equation}
\end{enumerate}
\end{assumption}

Define the state displacement $D_{t,m}$ and the resulting reference-update
drift allowance $\Delta_{t,m}$ as
\begin{equation}
\begin{aligned}
    D_{t,m}&:=\|z_t-z_{s_m}\|,\\
    \Delta_{t,m}&:=L_mD_{t,m}+b_m+\sigma_{t,m}.
\end{aligned}
    \label{eq:reference_drift_allowance}
\end{equation}
Thus, $\Delta_{t,m}$ combines later state movement, gate mismatch, and
local update fluctuations. The displacement includes the full training
state, which can continue changing after block $m$ is frozen. The factor
$\kappa_t$ accounts for the response of active coordinates to the frozen
ones. It is zero for a single coordinate-masked gradient step evaluated
at a common state; multiple local steps retain an explicit response
condition. These are additional conditions for the DFSG specialization,
separate from the reference FedAvg conditions.

\begin{lemma}[AAF freezing-error bound]
\label{lem:aaf_error}
Suppose the direct and path terms have conditional second-moment bounds
\begin{equation}
\begin{aligned}
    \mathbb E[\|o_t\|^2\mid\mathcal F_t]
    &\le\delta_{t,\mathrm{direct}}^2,\\
    \mathbb E[\|r_t\|^2\mid\mathcal F_t]
    &\le\delta_{t,\mathrm{path}}^2,
\end{aligned}
    \label{eq:freeze_component_bounds}
\end{equation}
where the two bounds are finite, non-negative, and
$\mathcal F_t$-measurable. Then
\begin{equation}
\begin{aligned}
    \mathbb E[\|e_t^{\mathrm{freeze}}\|^2\mid\mathcal F_t]
    &\le\delta_t^2,\\
    \delta_t^2&:=2\delta_{t,\mathrm{direct}}^2
    +2\delta_{t,\mathrm{path}}^2.
\end{aligned}
    \label{eq:freeze_error_bound}
\end{equation}
If each block in $\mathcal M_t$ satisfies
Eq.~\eqref{eq:dfsg_consensus_at_freeze} at its freezing decision and
Assumption~\ref{assump:dfsg_response} holds, an admissible explicit choice
is $\delta_t^2=\widehat\delta_t^2$, where
\begin{equation}
\begin{aligned}
    \widehat\delta_t^2
    &:=2(1+\kappa_t^2)\sum_{m\in\mathcal M_t}
    (c_\nu a_m+\Delta_{t,m})^2,\\
    c_\nu&:=1+\sqrt{\frac{(N-1)p_{\max}}{\tau_\nu}}.
\end{aligned}
    \label{eq:dfsg_explicit_freezing_bound}
\end{equation}
\end{lemma}

\begin{proof}
The general bound follows from $e_t^{\mathrm{freeze}}=o_t+r_t$ and
$\|o_t+r_t\|^2\le2\|o_t\|^2+2\|r_t\|^2$.
For the DFSG specialization, we bound the reference updates first and
then control the two error components.

\noindent\emph{Step 1: Update energy at the freezing decision.}
The consensus condition and $\epsilon_g>0$ imply
\begin{equation}
\begin{aligned}
    \sum_i p_i\|u_{i,m}-v_m\|_F^2
    &\le p_{\max}\sum_i\|u_{i,m}-v_m\|_F^2\\
    &\le\frac{(N-1)p_{\max}}{\tau_\nu}a_m^2.
\end{aligned}
    \label{eq:consensus_dispersion_bound}
\end{equation}
The repeated-reference bundle $(\sqrt{p_i}v_m)_{i=1}^N$ has norm $a_m$.
The triangle inequality therefore yields
\begin{equation}
    \|\mathbf a_m\|\le
    a_m+\sqrt{\frac{(N-1)p_{\max}}{\tau_\nu}}a_m
    =c_\nu a_m.
    \label{eq:gate_bundle_energy_bound}
\end{equation}

\noindent\emph{Step 2: Reference drift after freezing.}
Decompose the difference between the current reference bundle and the
observed gate bundle as
\begin{equation}
\begin{aligned}
    \mathbf d_t^m-\mathbf a_m
    &=[\mathbf d_t^m-h_m(z_t)]\\
    &\quad+[h_m(z_t)-h_m(z_{s_m})]\\
    &\quad+[h_m(z_{s_m})-\mathbf a_m].
\end{aligned}
    \label{eq:reference_drift_decomposition}
\end{equation}
Conditional on $\mathcal F_t$, the previous gate bundle and the two states
are known. Applying the triangle inequality for the root-mean-square
norm and the first two parts of Assumption~\ref{assump:dfsg_response}
gives
\begin{equation}
\begin{aligned}
    \bigl(\mathbb E[\|\mathbf d_t^m-\mathbf a_m\|^2
    \mid\mathcal F_t]\bigr)^{1/2}
    &\le\Delta_{t,m},\\
    \bigl(\mathbb E[\|\mathbf d_t^m\|^2
    \mid\mathcal F_t]\bigr)^{1/2}
    &\le c_\nu a_m+\Delta_{t,m}.
\end{aligned}
    \label{eq:current_reference_energy_bound}
\end{equation}

\noindent\emph{Step 3: Direct and active-coordinate errors.}
Disjoint frozen blocks and Jensen's inequality for client aggregation
yield
\begin{equation}
\begin{aligned}
    \mathbb E[\|o_t\|^2\mid\mathcal F_t]
    &=\sum_{m\in\mathcal M_t}
    \mathbb E\!\left[\left\|\sum_i p_i d_{i,t}^m\right\|_F^2
    \middle|\mathcal F_t\right]\\
    &\le\sum_{m\in\mathcal M_t}
    \mathbb E[\|\mathbf d_t^m\|^2\mid\mathcal F_t]\\
    &\le\sum_{m\in\mathcal M_t}(c_\nu a_m+\Delta_{t,m})^2.
\end{aligned}
    \label{eq:explicit_direct_freezing_bound}
\end{equation}
The local-response condition gives the corresponding path bound,
\begin{equation}
    \mathbb E[\|r_t\|^2\mid\mathcal F_t]
    \le\kappa_t^2\sum_{m\in\mathcal M_t}
    (c_\nu a_m+\Delta_{t,m})^2.
    \label{eq:explicit_path_freezing_bound}
\end{equation}
Using these two quantities as $\delta_{t,\mathrm{direct}}^2$ and
$\delta_{t,\mathrm{path}}^2$ in the general bound proves
Eq.~\eqref{eq:dfsg_explicit_freezing_bound}.
\end{proof}

The lemma makes the update scale at the freezing decision explicit.
A higher consensus threshold reduces $c_\nu$ for fixed gate observations,
freezing history, and drift and response bounds. The resulting penalty
also depends on $a_m$, $\Delta_{t,m}$, and $\kappa_t$; consensus alone does
not imply that these quantities are small.

\paragraph{EPR slicing error.}
Having selected a prefix from the $B$ parameters, we quantify its
optimization effect through the update columns excluded by that prefix.
For a secondary LoRA $B$ matrix $m$, let
$X_t^m:=\Delta\bar B_t^m\in\mathbb R^{d_{\mathrm{out}}\times r}$
denote its aggregated update block in $d_t^{\mathrm{AAF}}$, expressed in
direction units, where $d_{\mathrm{out}}$ is the output dimension and $r$
is the original LoRA rank. We model EPR as applying a prefix mask to this
update after local optimization. For $R\in\{0,\ldots,r\}$, let
$\mathcal S_R(X)$ retain the first $R$ canonical columns of $X$ and
zero the remaining columns.
Define the retained-energy fraction
\begin{equation}
    \omega_R(X)
    =
    \begin{cases}
    \dfrac{\|\mathcal S_R(X)\|_F^2}{\|X\|_F^2},
    & X\neq0,\\[3pt]
    1, & X=0.
    \end{cases}
    \label{eq:retained_energy_fraction}
\end{equation}
Let $R_t^m\in\{0,\ldots,r\}$ denote the realized prefix length used for
block $m$ at round $t$.
The signed slicing perturbation on block $m$ is
\begin{equation}
    e_{t,m}^{\mathrm{slice}}
    :=
    \operatorname{vec}\!\left(
    \mathcal S_{R_t^m}(X_t^m)-X_t^m
    \right).
    \label{eq:block_slice_error}
\end{equation}
Under this mask-only model, EPR changes no other coordinates:
$e_t^{\mathrm{slice}}$ is the concatenation of these block
perturbations, with zeros on all unsliced coordinates.

\begin{lemma}[EPR slicing error]
\label{lem:epr_error}
For any $X$ and retained canonical-prefix length $R$,
\begin{equation}
    \|X-\mathcal S_R(X)\|_F^2
    =
    \bigl(1-\omega_R(X)\bigr)\|X\|_F^2.
    \label{eq:epr_exact_error}
\end{equation}
Let $\mathcal M_{\mathrm{slc},t}$ be the set of secondary LoRA $B$
blocks sliced at round $t$. Because these blocks occupy disjoint
coordinates in the full parameter vector,
\begin{equation}
    \|e_t^{\mathrm{slice}}\|^2
    =
    \sum_{m\in\mathcal M_{\mathrm{slc},t}}
    \bigl(1-\omega_{R_t^m}(X_t^m)\bigr)
    \|X_t^m\|_F^2.
    \label{eq:slice_error_sum}
\end{equation}
We therefore define its conditional squared magnitude by
\begin{equation}
    \chi_t^2
    :=
    \mathbb E\!\left[
    \|e_t^{\mathrm{slice}}\|^2
    \,\middle|\,\mathcal F_t
    \right].
    \label{eq:chi_definition}
\end{equation}
Thus, $\chi_t^2$ is the conditional total energy of the update columns
discarded by EPR, corresponding to the slicing-error quantity used in
the main text.
Under the idealized energy-retention condition, each realized prefix
satisfies $\omega_{R_t^m}(X_t^m)\ge\eta$, where $\eta\in(0,1]$ is the
target retained fraction of current pre-EPR update energy. Then
\begin{equation}
    \chi_t^2
    \le
    (1-\eta)
    \mathbb E\!\left[
    \sum_{m\in\mathcal M_{\mathrm{slc},t}}
    \|X_t^m\|_F^2
    \,\middle|\,\mathcal F_t
    \right].
    \label{eq:chi_eta_bound}
\end{equation}
\end{lemma}

\begin{proof}
The retained and discarded canonical columns have disjoint support, so
\begin{equation}
    \|X\|_F^2
    =
    \|\mathcal S_R(X)\|_F^2
    +
    \|X-\mathcal S_R(X)\|_F^2.
\end{equation}
Substituting the definition of $\omega_R(X)$ proves
Eq.~\eqref{eq:epr_exact_error}. Concatenating the signed block
perturbations in Eq.~\eqref{eq:block_slice_error} and using their
disjoint parameter coordinates gives Eq.~\eqref{eq:slice_error_sum}.
Taking conditional expectation gives Eq.~\eqref{eq:chi_definition}.
The final inequality follows from
$\omega_{R_t^m}(X_t^m)\ge\eta$ for every sliced block.
\end{proof}

Combining Lemmas~\ref{lem:aaf_error} and~\ref{lem:epr_error} with
Eq.~\eqref{eq:aaft_error_split} yields
\begin{equation}
\begin{aligned}
    \mathbb E[\|e_t\|^2\mid\mathcal F_t]
    &\le
    2\mathbb E[
    \|e_t^{\mathrm{freeze}}\|^2
    \mid\mathcal F_t]
    +
    2\mathbb E[
    \|e_t^{\mathrm{slice}}\|^2
    \mid\mathcal F_t]\\
    &\le
    2\delta_t^2+2\chi_t^2.
\end{aligned}
    \label{eq:aaft_error_decomposition}
\end{equation}

\begin{theorem}[Controlled-error convergence of AAFT]
\label{thm:aaft_convergence}
Let $T\ge1$ be the number of communication rounds. Assume the reference
FedAvg conditions in
Assumption~\ref{assump:inexact_fed}. Let the AAFT errors satisfy
the general bound in Lemma~\ref{lem:aaf_error} and the error definition
in Lemma~\ref{lem:epr_error}. If AAFT follows
Eq.~\eqref{eq:aaft_inexact_update} with $\gamma\le1/(8L)$, then
\begin{equation}
\begin{aligned}
    \frac{1}{T}
    \sum_{t=0}^{T-1}
    \mathbb E\|\nabla F(\theta_t)\|^2
    &\le
    \frac{4(F(\theta_0)-F^\star)}{\gamma T}\\
    &\quad+
    \frac{4(1+2L\gamma)}{T}
    \sum_{t=0}^{T-1}\mathbb E[\beta_t^2]\\
    &\quad+
    \frac{8(1+2L\gamma)}{T}
    \sum_{t=0}^{T-1}
    \mathbb E[\delta_t^2+\chi_t^2]\\
    &\quad+
    \frac{8L\gamma}{T}
    \sum_{t=0}^{T-1}\mathbb E[\sigma_t^2].
    \label{eq:aaft_convergence_bound}
\end{aligned}
\end{equation}
\end{theorem}

\begin{proof}
The proof has three steps. We first obtain a one-round descent
inequality, then substitute the reference FedAvg and AAFT error bounds,
and finally telescope the result over the communication rounds.

\noindent\emph{Step 1: One-round descent.}
Let $g_t=\nabla F(\theta_t)$. By $L$-smoothness and
Eq.~\eqref{eq:aaft_inexact_update},
\begin{equation}
    F(\theta_{t+1})
    \le
    F(\theta_t)
    -
    \gamma\langle g_t,d_t+e_t\rangle
    +
    \frac{L\gamma^2}{2}\|d_t+e_t\|^2.
    \label{eq:one_round_smoothness}
\end{equation}
Taking conditional expectation and using
Eq.~\eqref{eq:reference_direction_decomposition} together with
$\mathbb E[\xi_t\mid\mathcal F_t]=0$ gives
\begin{equation}
\begin{aligned}
    \mathbb E[
    F(\theta_{t+1})
    \mid\mathcal F_t]
    &\le
    F(\theta_t)-\gamma\|g_t\|^2
    -\gamma\langle g_t,b_t\rangle\\
    &\quad
    -\gamma\left\langle
    g_t,
    \mathbb E[e_t\mid\mathcal F_t]
    \right\rangle\\
    &\quad+
    \frac{L\gamma^2}{2}
    \mathbb E[
    \|g_t+b_t+\xi_t+e_t\|^2
    \mid\mathcal F_t].
\end{aligned}
    \label{eq:conditional_descent}
\end{equation}

\noindent\emph{Step 2: Bounding the perturbation terms.}
Young's and Jensen's inequalities imply
\begin{equation}
\begin{aligned}
    -\langle g_t,b_t\rangle
    -
    \left\langle
    g_t,
    \mathbb E[e_t\mid\mathcal F_t]
    \right\rangle
    &\le
    \frac12\|g_t\|^2
    +
    \|b_t\|^2\\
    &\quad+
    \mathbb E[
    \|e_t\|^2
    \mid\mathcal F_t].
\end{aligned}
    \label{eq:cross_term_bound}
\end{equation}
Moreover,
\begin{equation}
\begin{aligned}
    \mathbb E[
    \|g_t+b_t+\xi_t+e_t\|^2
    \mid\mathcal F_t]
    &\le
    4\|g_t\|^2+4\|b_t\|^2\\
    &\quad+
    4\mathbb E[
    \|\xi_t\|^2
    \mid\mathcal F_t]\\
    &\quad+
    4\mathbb E[
    \|e_t\|^2
    \mid\mathcal F_t].
\end{aligned}
    \label{eq:squared_direction_bound}
\end{equation}
Substituting Eqs.~\eqref{eq:cross_term_bound}
and~\eqref{eq:squared_direction_bound} into
Eq.~\eqref{eq:conditional_descent}, and then using
Eqs.~\eqref{eq:reference_bias_variance}
and~\eqref{eq:aaft_error_decomposition}, yields the one-round bound
\begin{equation}
\begin{aligned}
    \mathbb E[
    F(\theta_{t+1})
    \mid\mathcal F_t]
    &\le
    F(\theta_t)
    -
    \left(
    \frac{\gamma}{2}-2L\gamma^2
    \right)
    \|g_t\|^2\\
    &\quad+
    (\gamma+2L\gamma^2)
    \left(
    \beta_t^2+2\delta_t^2+2\chi_t^2
    \right)\\
    &\quad+
    2L\gamma^2\sigma_t^2.
\end{aligned}
    \label{eq:one_round_descent}
\end{equation}

\noindent\emph{Step 3: Telescoping over communication rounds.}
Since $\gamma\le1/(8L)$,
\begin{equation}
    \frac{\gamma}{2}-2L\gamma^2
    \ge
    \frac{\gamma}{4}.
\end{equation}
Taking total expectation in Eq.~\eqref{eq:one_round_descent},
rearranging, and summing from $t=0$ to $T-1$ gives
\begin{equation}
\begin{aligned}
    \frac{\gamma}{4}
    \sum_{t=0}^{T-1}
    \mathbb E\|g_t\|^2
    &\le
    F(\theta_0)-\mathbb E[F(\theta_T)]\\
    &\quad+
    (\gamma+2L\gamma^2)
    \sum_{t=0}^{T-1}
    \mathbb E[
    \beta_t^2+2\delta_t^2+2\chi_t^2
    ]\\
    &\quad+
    2L\gamma^2
    \sum_{t=0}^{T-1}
    \mathbb E[\sigma_t^2].
\end{aligned}
    \label{eq:telescope_bound}
\end{equation}
Finally, use $\mathbb E[F(\theta_T)]\ge F^\star$ and divide
Eq.~\eqref{eq:telescope_bound} by $\gamma T/4$ to obtain
Eq.~\eqref{eq:aaft_convergence_bound}.
\end{proof}

\begin{corollary}[Compact and explicit stationarity bounds]
\label{cor:aaft_compact}
For $T\ge1$ communication rounds, define the average stationarity measure
and the expected average error bounds as
\begin{equation}
    \mathrm G_T:=\frac1T\sum_{t=0}^{T-1}
    \mathbb E\|\nabla F(\theta_t)\|^2,
    \label{eq:average_stationarity}
\end{equation}
\begin{equation}
    \bar\delta_T^2:=\frac1T\sum_{t=0}^{T-1}\mathbb E[\delta_t^2],
    \qquad
    \bar\chi_T^2:=\frac1T\sum_{t=0}^{T-1}\mathbb E[\chi_t^2].
    \label{eq:average_aaft_errors}
\end{equation}
Collect the reference FedAvg terms in
\begin{equation}
\begin{aligned}
    \mathcal R_{\mathrm{FL}}(T)
    &:=\frac{4(F(\theta_0)-F^\star)}{\gamma T}\\
    &\quad+\frac{4(1+2L\gamma)}{T}
    \sum_{t=0}^{T-1}\mathbb E[\beta_t^2]\\
    &\quad+\frac{8L\gamma}{T}
    \sum_{t=0}^{T-1}\mathbb E[\sigma_t^2].
\end{aligned}
    \label{eq:reference_fedavg_terms}
\end{equation}
Under Theorem~\ref{thm:aaft_convergence},
\begin{equation}
    \mathrm G_T\le\mathcal R_{\mathrm{FL}}(T)
    +8(1+2L\gamma)(\bar\delta_T^2+\bar\chi_T^2).
    \label{eq:aaft_compact_bound}
\end{equation}
In particular, $\gamma\le1/(8L)$ gives $8(1+2L\gamma)\le10$, yielding
\begin{equation}
    \mathrm G_T\le\mathcal R_{\mathrm{FL}}(T)
    +O(\bar\delta_T^2+\bar\chi_T^2).
    \label{eq:aaft_main_text_form}
\end{equation}
If, additionally, the DFSG conditions of Lemma~\ref{lem:aaf_error} hold
and the idealized EPR prefixes satisfy $\omega_{R_t^m}(X_t^m)\ge\eta$
for every sliced block and round, then
\begin{equation}
\begin{aligned}
    \mathrm G_T
    &\le\mathcal R_{\mathrm{FL}}(T)\\
    &\quad+\frac{8(1+2L\gamma)}{T}\sum_{t=0}^{T-1}
    \mathbb E\Biggl[\widehat\delta_t^2\\
    &\hspace{26mm}
    +(1-\eta)\sum_{m\in\mathcal M_{\mathrm{slc},t}}
    \|X_t^m\|_F^2\Biggr],
\end{aligned}
    \label{eq:aaft_explicit_stationarity_bound}
\end{equation}
where $\widehat\delta_t^2$ is the explicit DFSG quantity in
Eq.~\eqref{eq:dfsg_explicit_freezing_bound}.
\end{corollary}

\begin{proof}
The compact bound follows by collecting the terms in
Eq.~\eqref{eq:aaft_convergence_bound}. For the explicit specialization,
choose $\delta_t^2=\widehat\delta_t^2$ using Lemma~\ref{lem:aaf_error}
and substitute the idealized EPR bound in Eq.~\eqref{eq:chi_eta_bound}.
Taking total expectations uses
$\mathbb E[\mathbb E[Y\mid\mathcal F_t]]=\mathbb E[Y]$ for each
integrable random quantity $Y$ and gives
Eq.~\eqref{eq:aaft_explicit_stationarity_bound}.
\end{proof}

\paragraph{Interpretation.}
The explicit bound links both reduction criteria to the global
stationarity measure. The consensus threshold $\tau_\nu$ enters through
$c_\nu$, while the gate-time update amplitude $a_m$ and the later drift
allowance $\Delta_{t,m}$ determine the reference energy removed by AAF.
The factor $\kappa_t$ accounts for the associated change in active
updates. The directional-maturity threshold $\tau_\rho$ influences which
blocks are selected, their freezing times, and hence their update and
drift terms. Under idealized EPR, increasing the retained-energy target
$\eta$ reduces the allowed discarded fraction for a fixed current update.
Thus, controlled update amplitudes, reference drift, and local response,
together with energy retention, give a controlled additive stationarity
penalty. This is a conditional guarantee linking DFSG to the residual;
it does not assert that passing the gate alone makes freezing harmless.
The quantity $\mathrm G_T$ measures average squared gradient norm, so the
result concerns stationarity of the federated objective rather than a
specific downstream accuracy.

%% file: table/supp/ablation/ablation_dfsg.tex
\begin{table}[t]
\centering
\footnotesize
\setlength{\tabcolsep}{4pt}
\resizebox{0.9\columnwidth}{!}{%
    \begin{tabular}{c|cc|cc}
    \toprule
    \multirow{2}{*}{\textbf{Method}} & \multicolumn{2}{c|}{\textbf{Components}} & \textbf{Fed-SLAKE} & \textbf{Fed-FGVC}  \\
     & \textbf{DM} & \textbf{ICCS} &  Acc$\uparrow$ & Acc$\uparrow$  \\ \midrule
    Variant 3 & \checkmark &            & 0.735  & 0.572     \\
    \midrule
    \textbf{AAFT (Ours)} & \checkmark & \checkmark &  {0.755} & {0.627}  \\ 
    \bottomrule
    \end{tabular}
}
\caption{Additional ablation analysis on Fed-SLAKE and Fed-FGVC datasets.}
\label{tab:more_ablation_dfsg}
\end{table}

%% file: table/supp/ablation/parameter_sensitivity.tex
\begin{table}[t]
    \centering
    \begin{minipage}[t]{\linewidth}
        \centering
        \footnotesize
        {\footnotesize DM thresholds $\tau_{\rho}$\par}
        \begin{tabular}{c|c|c}
            \toprule
            $\tau_{\rho}$ & Fed-SLAKE & Fed-FGVC\\
            \midrule
            0.95 & 0.516 & 0.237\\
            0.97 & 0.618 & 0.258\\
            \textbf{0.99$^*$} & \textbf{0.755} & \textbf{0.627}\\
            \bottomrule
        \end{tabular}
    \end{minipage}
    \hfill
    \begin{minipage}[t]{\linewidth}
        \centering
        \footnotesize
        {\footnotesize ICCS thresholds $\tau_{\nu}$\par}
        \begin{tabular}{c|c|c}
            \toprule
            $\tau_{\nu}$ & Fed-SLAKE & Fed-FGVC\\
            \midrule
            0.1 & 0.747 & 0.572\\
            \textbf{0.3$^*$} & \textbf{0.755} & \textbf{0.627}\\
            0.5 & 0.745 & 0.590 \\
            \bottomrule
        \end{tabular}
    \end{minipage}
    \hfill
    \begin{minipage}[t]{\linewidth}
        \centering
        \footnotesize
        {\footnotesize Energy Bound thresholds $\eta$\par}
        \begin{tabular}{c|c|c}
            \toprule
            $\eta$ & Fed-SLAKE & Fed-FGVC\\
            \midrule
            0.4 & 0.744 & 0.578\\
            \textbf{0.6$^*$} & \textbf{0.755} & \textbf{0.627}\\
            0.8 & 0.746 & 0.610\\
            \bottomrule
        \end{tabular}
    \end{minipage}
      \caption{Parameter sensitivity analysis on the key hyperparameters: Directional Maturity (DM, $\tau_{\rho}$), Inter-Client Consensus Score (ICCS, $\tau_{\nu}$), and Energy Bound ($\eta$). The performance is reported in accuracy on Fed-SLAKE and Fed-FGVC datasets. The best results are marked with \textbf{bold} and *. }
    \label{tab:param_sensitivity}
\end{table}

%% file: table/supp/efficiency/computational_cost.tex
\begin{table}[t]
    \centering
    \resizebox{\columnwidth}{!}{%
    \begin{tabular}{c|c|c}
        \toprule
        Method & Per-round Training Cost (s) & Per-round Aggregation Cost (s) \\
        \midrule
        FedIT & 156 & 0.049 \\
        FFA-LoRA & 154 & 0.042 \\
        FLASC & 160 & 2.332 \\
        Fed-SB & 164 & 0.034 \\
        FedSA-LoRA & 155 & 0.043 \\
        \textbf{AAFT} & 158 & 0.851 \\
        \bottomrule
    \end{tabular}
    }
     \caption{Comparison of per-round training and aggregation computation costs on Fed-FGVC dataset. The training cost represents the time consumed by a client for one epoch of local training, while the aggregation cost refers to the time taken by the server to aggregate parameters from all clients in one round.}
    \label{tab:comp_cost}
\end{table}

%% file: table/supp/efficiency/matched_budget.tex
\begin{table}[htbp]
    \centering
    \begin{tabular}{@{}lc@{}}
        \toprule
        Method & Accuracy (\%) $\uparrow$ \\
        \midrule
        FFA-LoRA & 66.33 \\
        FLASC & 52.29 \\
        Fed-SB & \underline{71.16} \\
        FedSA-LoRA & 63.66 \\
        FedIT & 68.53 \\
        \textbf{AAFT} & \textbf{72.83} \\
        \bottomrule
    \end{tabular}
    \caption{Accuracy on Fed-SLAKE at a shared cumulative budget of $300$M transmitted parameters, counting uploads and downloads across all clients. Each result uses the last evaluation within the budget.}
    \label{tab:matched_budget}
\end{table}

%% file: table/supp/efficiency/communication_bytes.tex
\begin{table}[htbp]
    \centering
    \begin{tabular}{@{}lc@{}}
        \toprule
        Method & Total communication (MB) $\downarrow$ \\
        \midrule
        FFA-LoRA & 32.00 \\
        FLASC & \textbf{19.17} \\
        Fed-SB & 29.60 \\
        FedSA-LoRA & 32.00 \\
        FedIT & 64.40 \\
        \textbf{AAFT} & \underline{21.60} \\
        \bottomrule
    \end{tabular}
    \caption{FP32 communication accounting including method-specific metadata. Values are averaged per client per round across the four single-task benchmarks and rounded to two decimal places; $1$ MB $=10^6$ bytes.}
    \label{tab:communication_bytes}
\end{table}

%% file: table/supp/ablation/non_iid_aaf.tex
\begin{table}[htbp]
    \centering
    \setlength{\tabcolsep}{5pt}
    \begin{tabular}{@{}lccc@{}}
        \toprule
        Setting & \makecell{Fed-SLAKE\\Acc. $\uparrow$} & \makecell{Fed-FGVC\\Acc. $\uparrow$} & \makecell{Avg. comm.\\(M) $\downarrow$} \\
        \midrule
        Without AAF & 0.741 & 0.495 & 14.6 \\
        With AAF & 0.731 & 0.472 & \textbf{5.3} \\
        \bottomrule
    \end{tabular}
    \caption{AAF ablation under Non-IID data. Average communication counts uploaded and downloaded parameters per client per round, averaged over Fed-SLAKE and Fed-FGVC.}
    \label{tab:non_iid_aaf}
\end{table}

%% file: table/supp/ablation/epr_ordering.tex
\begin{table}[htbp]
    \centering
    \small
    \setlength{\tabcolsep}{4pt}
    \begin{tabular}{@{}lccccc@{}}
        \toprule
        Ordering & \makecell{Acc.\\(\%)} & \makecell{Avg. comm.\\(M)} & $\bar R_Q$ & $\bar R_K$ & $\bar R_{W_{down}}$ \\
        \midrule
        Original & 62.701 & 5.402 & 4.040 & 4.073 & 4.288 \\
        Permutation 1 & 61.925 & 5.415 & 4.007 & 3.966 & 4.270 \\
        Permutation 2 & 62.575 & 5.425 & 4.094 & 4.040 & 4.295 \\
        \bottomrule
    \end{tabular}
    \caption{Channel-ordering comparison on Fed-FGVC (IID) with training seed fixed at $0$. Communication follows the per-client, per-round parameter metric in Sec.~\ref{subsec:setup}; $\bar R$ denotes the component-wise mean retained rank. Communication and retained ranks are rounded to three decimal places.}
    \label{tab:epr_ordering}
\end{table}

%% file: fig/supp/cka/cka_fig.tex
\begin{figure*}[t]
  \centering

  \setlength{\tabcolsep}{2pt}
  \begin{tabular}{ccc c}
    \begin{minipage}[t]{0.3\textwidth}
      \centering
      \includegraphics[width=\linewidth]{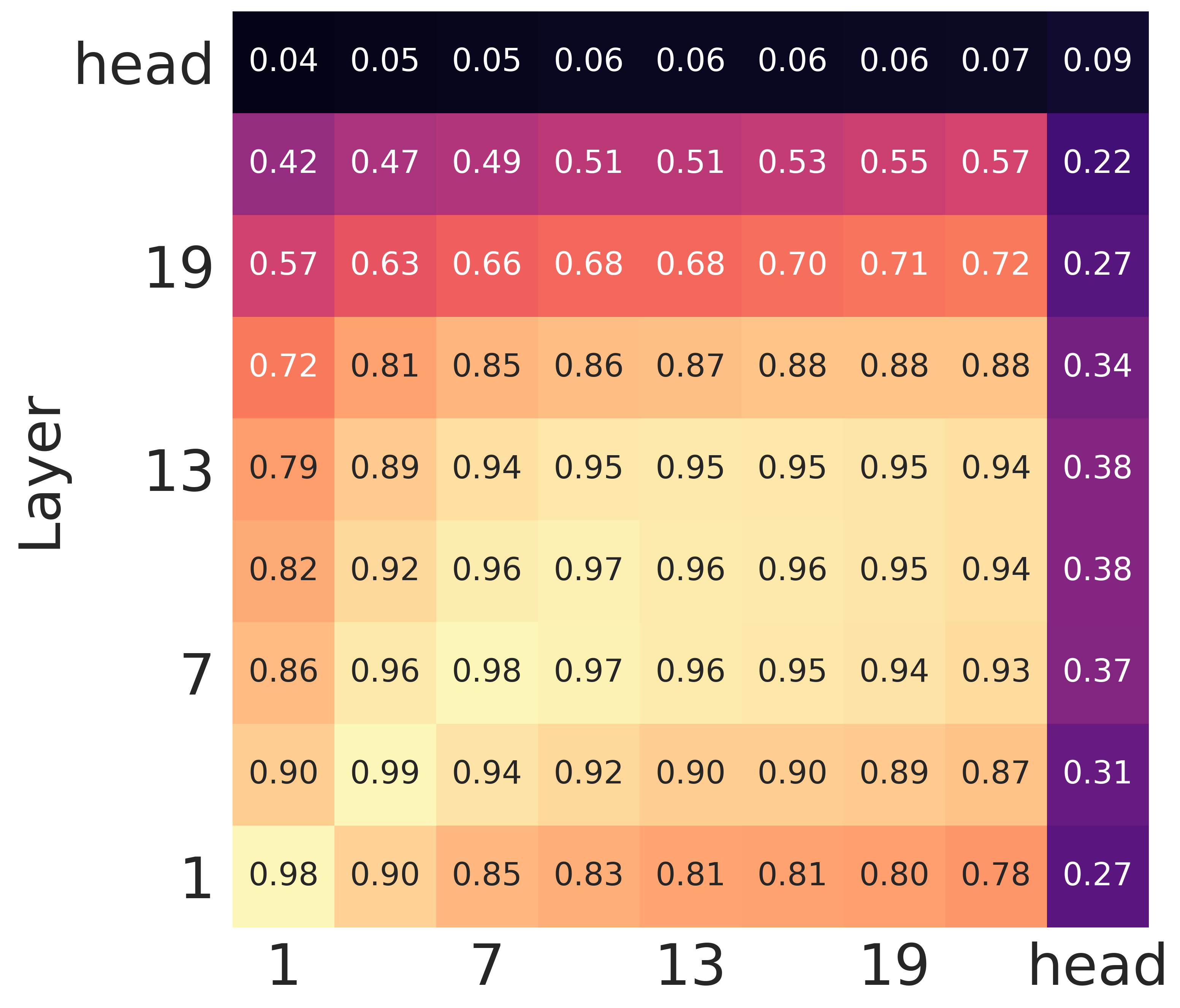}
      {\scriptsize (a) Base. vs Pret.(Non)}
    \vspace{5pt}
    \end{minipage} &
    \begin{minipage}[t]{0.3\textwidth}
      \centering
      \includegraphics[width=\linewidth]{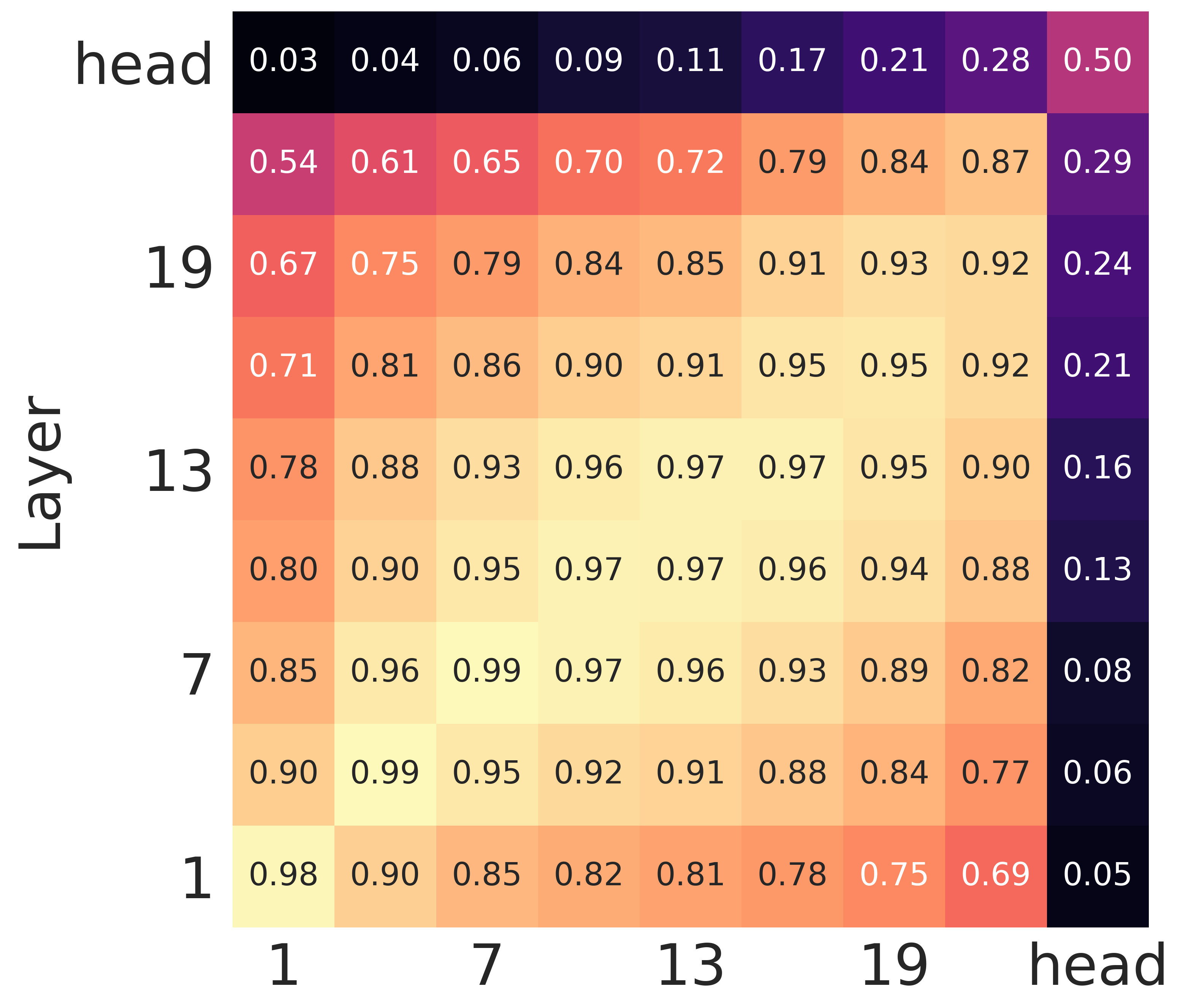}
      {\scriptsize (c) Base. vs Frz-Attn.(IID)}
    \end{minipage} &
    \begin{minipage}[t]{0.3\textwidth}
      \centering
      \includegraphics[width=\linewidth]{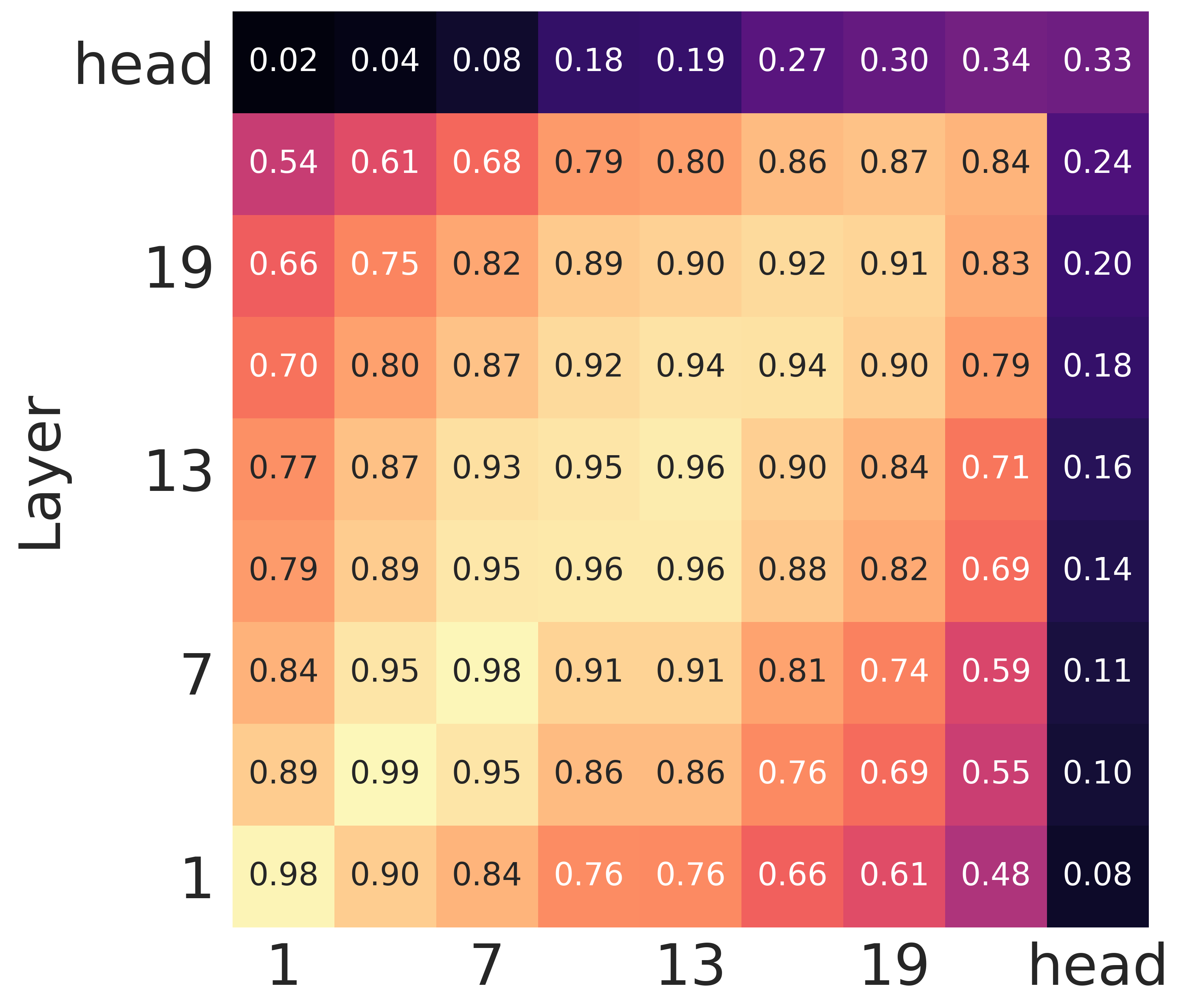}
      {\scriptsize (e) Base. vs Frz-FFN.(IID)}
    \end{minipage} &
    \multirow{2}{*}{\raisebox{0.5cm}{\includegraphics[height=0.25\textwidth]{fig/main/empirical/dynamics_cka/cka_colorbar.png}}} \\
    \vspace{10pt}
    \begin{minipage}[t]{0.3\textwidth}
      \centering
      \includegraphics[width=\linewidth]{fig/main/empirical/dynamics_cka/cka_b_iid_vs_non_iid_baseline.png}
      {\scriptsize (b) Base.(IID) vs Base.(Non)}
    \end{minipage} &
    \begin{minipage}[t]{0.3\textwidth}
      \centering
      \includegraphics[width=\linewidth]{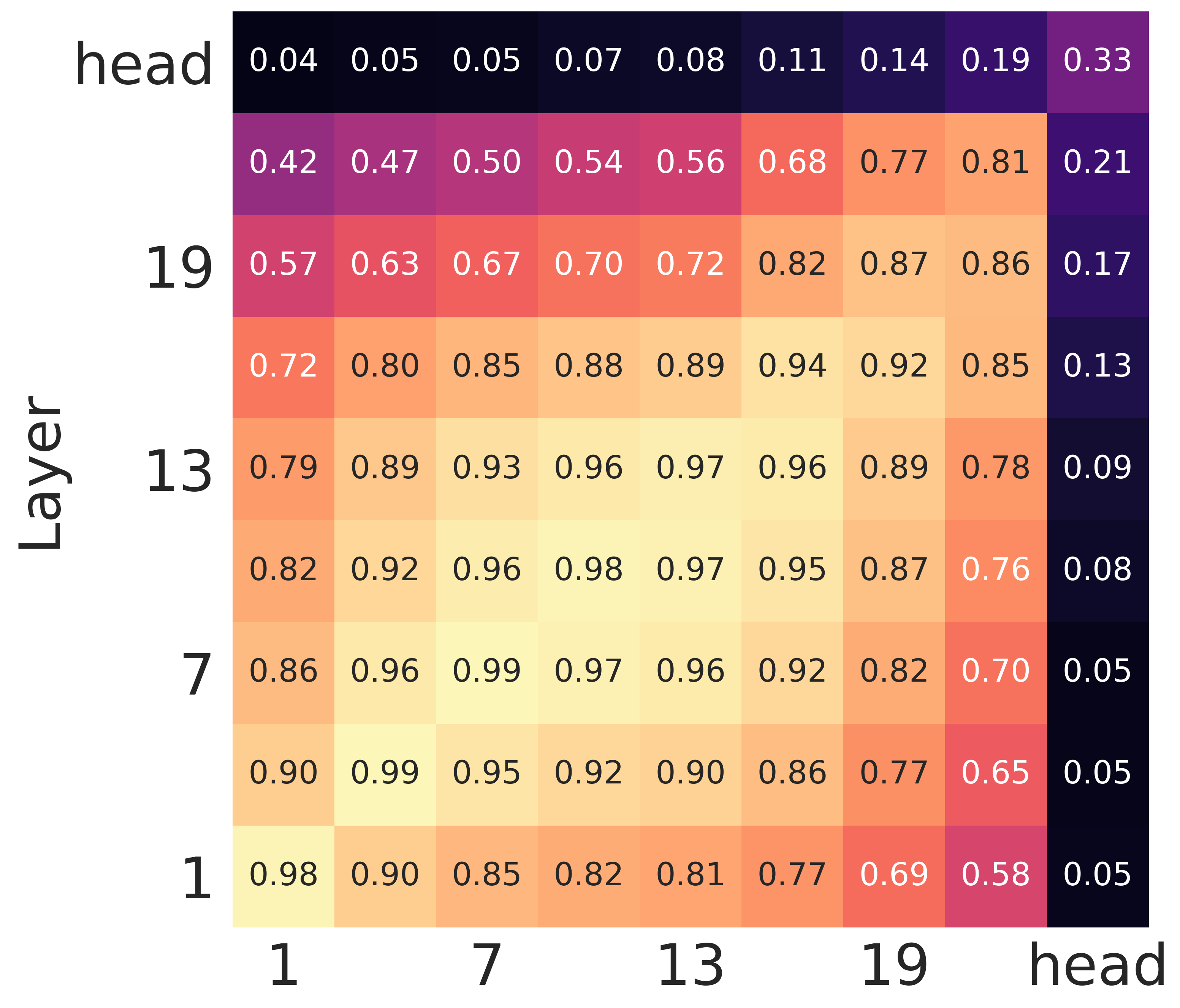}
      {\scriptsize (d) Base. vs Frz-Attn.(Non)}
    \end{minipage} &
    \begin{minipage}[t]{0.3\textwidth}
      \centering
      \includegraphics[width=\linewidth]{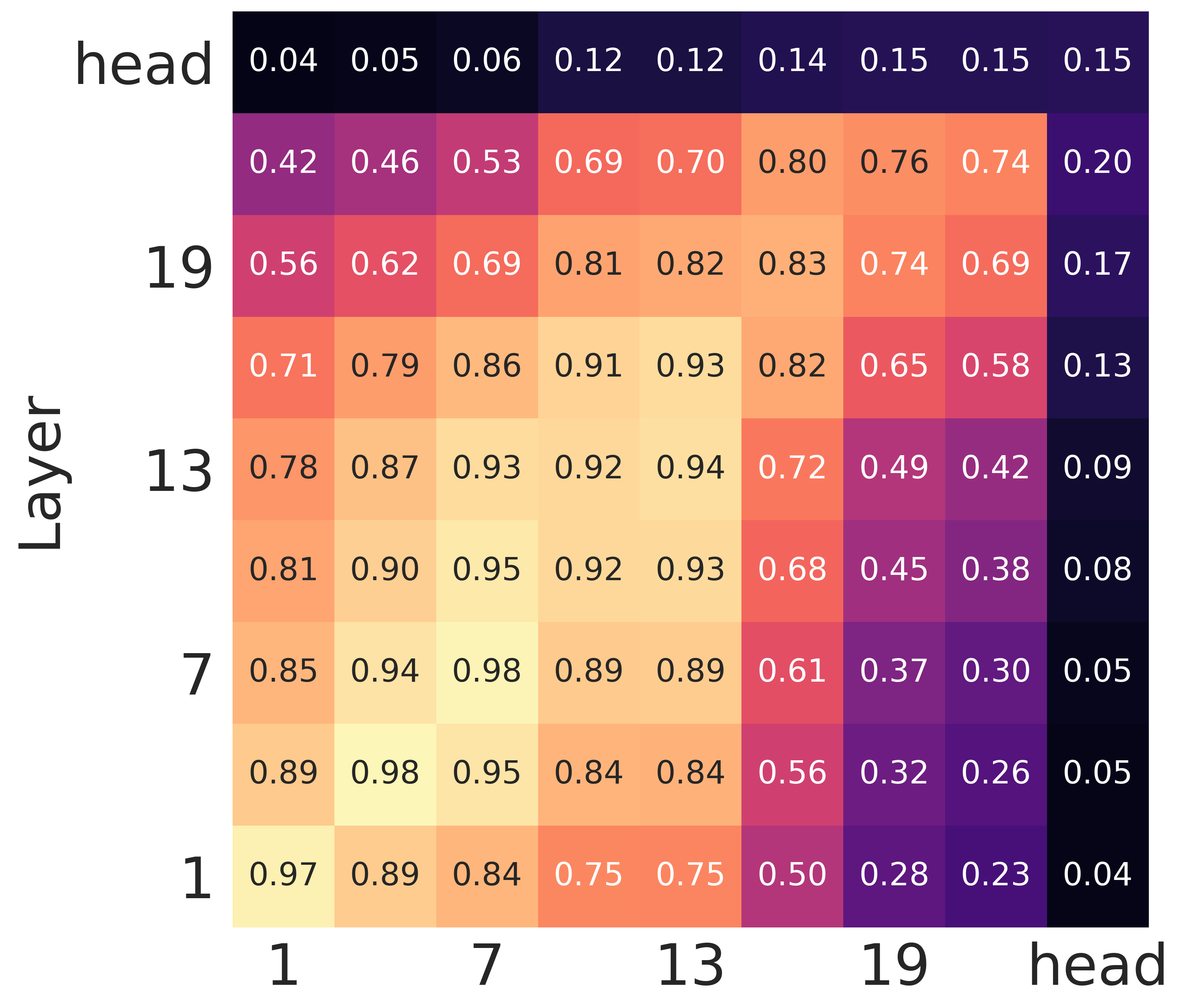}
      {\scriptsize (f) Base. vs Frz-FFN.(Non) }
    \end{minipage}
  \end{tabular}
\vspace{-5pt}

  \caption{\textbf{Layer-wise Centered Kernel Alignment (CKA) }feature similarity. Experiments are conducted on Fed-FGVC. \emph{Base.} denotes the full-tuning baseline, \emph{Pre.} is the pretrained model, and \emph{Frz-} indicates freezing specific modules. \textbf{Key finding:} Compared to the robust Attention layers, freezing FFNs induces severe representational drift in deep layers, proving FFNs are the primary carriers for absorbing knowledge.}
  \label{fig:cka_macro}

\end{figure*}

%% file: aaai2027.bib
@String(PAMI  = {IEEE Trans. Pattern Anal. Mach. Intell.})

@String(CVPR  = {IEEE Conf. Comput. Vis. Pattern Recog.})

@String(ECCV  = {Eur. Conf. Comput. Vis.})

@String(NeurIPS = {Adv. Neural Inform. Process. Syst.})

@String(ICML  = {Int. Conf. Mach. Learn.})

@String(ICLR  = {Int. Conf. Learn. Represent.})

@String(AAAI  = {AAAI})

@String(ICASSP=	{ICASSP})

@String(TMLR  = {Trans. Mach. Learn Res.})

@String(PR    = {Pattern Recognition})

@String(PAMI  = {IEEE TPAMI})

@String(CVPR  = {CVPR})

@String(ECCV  = {ECCV})

@String(NeurIPS = {NeurIPS})

@String(ICML  = {ICML})

@String(ICLR  = {ICLR})

@String(TMLR  = {TMLR})

@String(PR    = {PR})

@inproceedings{hu2021lora,
  title={LoRA: Low-Rank Adaptation of Large Language Models},
  author={Hu, Edward J and Shen, Yelong and Wallis, Phil and Allen-Zhu, Zeyuan and Li, Yuanzhi and Wang, Shean and Wang, Lu and Chen, Weizhu},
  booktitle=ICLR,
  year={2022}
}

@inproceedings{guo2025selective,
  title={Selective aggregation for low-rank adaptation in federated learning},
  author={Guo, Pengxin and Zeng, Shuang and Wang, Yanran and Fan, Huijie and Wang, Feifei and Qu, Liangqiong},
  booktitle=ICLR,
  year={2025}
}

@article{han2024parameter,
  title={Parameter-efficient fine-tuning for large models: A comprehensive survey},
  author={Han, Zeyu and Gao, Chao and Liu, Jinyang and Zhang, Jeff and Zhang, Sai Qian},
  journal={arXiv preprint arXiv:2403.14608},
  year={2024}
}

@inproceedings{guo2025new,
  title={A new federated learning framework against gradient inversion attacks},
  author={Guo, Pengxin and Zeng, Shuang and Chen, Wenhao and Zhang, Xiaodan and Ren, Weihong and Zhou, Yuyin and Qu, Liangqiong},
  booktitle=AAAI,
  year={2025}
}

@article{guo2025exploring,
  title={Exploring the vulnerabilities of federated learning: A deep dive into gradient inversion attacks},
  author={Guo, Pengxin and Wang, Runxi and Zeng, Shuang and Zhu, Jinjing and Jiang, Haoning and Wang, Yanran and Zhou, Yuyin and Wang, Feifei and Xiong, Hui and Qu, Liangqiong},
  journal=PAMI,
  year={2025},
  publisher={IEEE}
}

@inproceedings{fu2023effectiveness,
  title={On the effectiveness of parameter-efficient fine-tuning},
  author={Fu, Zihao and Yang, Haoran and So, Anthony Man-Cho and Lam, Wai and Bing, Lidong and Collier, Nigel},
  booktitle=AAAI,
  year={2023}
}

@article{ding2023parameter,
  title={Parameter-efficient fine-tuning of large-scale pre-trained language models},
  author={Ding, Ning and Qin, Yujia and Yang, Guang and Wei, Fuchao and Yang, Zonghan and Su, Yusheng and Hu, Shengding and Chen, Yulin and Chan, Chi-Min and Chen, Weize and others},
  journal={Nature machine intelligence},
  volume={5},
  number={3},
  pages={220--235},
  year={2023},
  publisher={Nature Publishing Group UK London}
}

@article{xu2026parameter,
  title={Parameter-efficient fine-tuning methods for pretrained language models: A critical review and assessment},
  author={Xu, Lingling and Xie, Haoran and Qin, S Joe and Tao, Xiaohui and Wang, Fu Lee},
  journal={IEEE Transactions on Pattern Analysis and Machine Intelligence},
  year={2026},
  publisher={IEEE}
}

@article{zhang2023adalora,
  title={Adalora: Adaptive budget allocation for parameter-efficient fine-tuning},
  author={Zhang, Qingru and Chen, Minshuo and Bukharin, Alexander and Karampatziakis, Nikos and He, Pengcheng and Cheng, Yu and Chen, Weizhu and Zhao, Tuo},
  journal=ICLR,
  year={2023}
}

@inproceedings{zanella2024low,
  title={Low-rank few-shot adaptation of vision-language models},
  author={Zanella, Maxime and Ben Ayed, Ismail},
  booktitle=CVPR,
  year={2024}
}

@article{wang2025vision,
  title={Vision as lora},
  author={Wang, Han and Ye, Yongjie and Li, Bingru and Nie, Yuxiang and Lu, Jinghui and Tang, Jingqun and Wang, Yanjie and Huang, Can},
  journal={arXiv preprint arXiv:2503.20680},
  year={2025}
}

@article{nguyen2024flora,
  title={Flora: Enhancing vision-language models with parameter-efficient federated learning},
  author={Nguyen, Duy Phuong and Munoz, J Pablo and Jannesari, Ali},
  journal={arXiv preprint arXiv:2404.15182},
  year={2024}
}

@article{yi2024fedcomloc,
  title={Fedcomloc: Communication-efficient distributed training of sparse and quantized models},
  author={Yi, Kai and Meinhardt, Georg and Condat, Laurent and Richt{\'a}rik, Peter},
  journal=TMLR,
  year={2024}
}

@article{sarfi2025communication,
  title={Communication efficient llm pre-training with sparseloco},
  author={Sarfi, Amir and Th{\'e}rien, Benjamin and Lidin, Joel and Belilovsky, Eugene},
  journal={arXiv preprint arXiv:2508.15706},
  year={2025}
}

@article{sun2024improving,
  title={Improving lora in privacy-preserving federated learning},
  author={Sun, Youbang and Li, Zitao and Li, Yaliang and Ding, Bolin},
  journal=ICLR,
  year={2024}
}

@article{singhal2025fed,
  title={Fed-sb: A silver bullet for extreme communication efficiency and performance in (private) federated lora fine-tuning},
  author={Singhal, Raghav and Ponkshe, Kaustubh and Vartak, Rohit and Varshney, Lav R and Vepakomma, Praneeth},
  journal=TMLR,
  year={2025}
}

@article{kuo2024federated,
  title={Federated lora with sparse communication},
  author={Kuo, Kevin and Raje, Arian and Rajesh, Kousik and Smith, Virginia},
  journal={arXiv preprint arXiv:2406.05233},
  year={2024}
}

@article{zheng2025fedvlmbench,
  title={Fedvlmbench: Benchmarking federated fine-tuning of vision-language models},
  author={Zheng, Weiying and Lin, Ziyue and Guo, Pengxin and Zhou, Yuyin and Wang, Feifei and Qu, Liangqiong},
  journal={arXiv preprint arXiv:2506.09638},
  year={2025}
}

@article{liu2023visual,
  title={Visual instruction tuning},
  author={Liu, Haotian and Li, Chunyuan and Wu, Qingyang and Lee, Yong Jae},
  journal=NeurIPS,
  year={2023}
}

@article{zhang2024vision,
  title={Vision-language models for vision tasks: A survey},
  author={Zhang, Jingyi and Huang, Jiaxing and Jin, Sheng and Lu, Shijian},
  journal=PAMI,
  year={2024},
  publisher={IEEE}
}

@article{bai2023qwen,
  title={Qwen technical report},
  author={Bai, Jinze and Bai, Shuai and Chu, Yunfei and Cui, Zeyu and Dang, Kai and Deng, Xiaodong and Fan, Yang and Ge, Wenbin and Han, Yu and Huang, Fei and others},
  journal={arXiv preprint arXiv:2309.16609},
  year={2023}
}

@article{team2023gemini,
  title={Gemini: a family of highly capable multimodal models},
  author={Team, Gemini and Anil, Rohan and Borgeaud, Sebastian and Alayrac, Jean-Baptiste and Yu, Jiahui and Soricut, Radu and Schalkwyk, Johan and Dai, Andrew M and Hauth, Anja and Millican, Katie and others},
  journal={arXiv preprint arXiv:2312.11805},
  year={2023}
}

@article{kairouz2021advances,
  title={Advances and open problems in federated learning},
  author={Kairouz, Peter and McMahan, H Brendan},
  journal={Foundations and trends in machine learning},
  volume={14},
  number={1-2},
  pages={1--210},
  year={2021},
  publisher={Emerald Publishing Limited}
}

@inproceedings{li2021model,
  title={Model-contrastive federated learning},
  author={Li, Qinbin and He, Bingsheng and Song, Dawn},
  booktitle=CVPR,
  year={2021}
}

@inproceedings{liu2025ecolora,
  title={Ecolora: Communication-efficient federated fine-tuning of large language models},
  author={Liu, Han and Wen, Ruoyao and Nair, Srijith and Liu, Jia and Lou, Wenjing and Zhang, Chongjie and Yeoh, William and Vorobeychik, Yevgeniy and Zhang, Ning},
  booktitle={EMNLP},
  year={2025}
}

@inproceedings{zhang2024towards,
  title={Towards building the federatedgpt: Federated instruction tuning},
  author={Zhang, Jianyi and Vahidian, Saeed and Kuo, Martin and Li, Chunyuan and Zhang, Ruiyi and Yu, Tong and Wang, Guoyin and Chen, Yiran},
  booktitle=ICASSP,
  year={2024},
  organization={IEEE}
}

@article{li2019convergence,
  title={On the convergence of fedavg on non-iid data},
  author={Li, Xiang and Huang, Kaixuan and Yang, Wenhao and Wang, Shusen and Zhang, Zhihua},
  journal=ICLR,
  year={2020}
}

@article{johnson2019mimic,
  title={MIMIC-CXR-JPG, a large publicly available database of labeled chest radiographs},
  author={Johnson, Alistair EW and Pollard, Tom J and Greenbaum, Nathaniel R and Lungren, Matthew P and Deng, Chih-ying and Peng, Yifan and Lu, Zhiyong and Mark, Roger G and Berkowitz, Seth J and Horng, Steven},
  journal={arXiv preprint arXiv:1901.07042},
  year={2019}
}

@article{xie2024show,
  title={Show-o: One single transformer to unify multimodal understanding and generation},
  author={Xie, Jinheng and Mao, Weijia and Bai, Zechen and Zhang, David Junhao and Wang, Weihao and Lin, Kevin Qinghong and Gu, Yuchao and Chen, Zhijie and Yang, Zhenheng and Shou, Mike Zheng},
  journal=ICLR,
  year={2025}
}

@article{hu2025fedqlora,
  title={Fedqlora: Federated quantization-aware lora for large language models},
  author={Hu, Zhiwei and Zhang, Liang and Dai, Shan and Gong, Shihua and Shi, Qingjiang},
  year={2025}
}

@article{guan2024federated,
  title={Federated learning for medical image analysis: A survey},
  author={Guan, Hao and Yap, Pew-Thian and Bozoki, Andrea and Liu, Mingxia},
  journal=PR,
  year={2024},
  publisher={Elsevier}
}

@article{wang2022accelerating,
  title={Accelerating decentralized federated learning in heterogeneous edge computing},
  author={Wang, Lun and Xu, Yang and Xu, Hongli and Chen, Min and Huang, Liusheng},
  journal={IEEE Transactions on Mobile Computing},
  volume={22},
  number={9},
  pages={5001--5016},
  year={2022},
  publisher={IEEE}
}

@article{wang2019adaptive,
  title={Adaptive federated learning in resource constrained edge computing systems},
  author={Wang, Shiqiang and Tuor, Tiffany and Salonidis, Theodoros and Leung, Kin K and Makaya, Christian and He, Ting and Chan, Kevin},
  journal={IEEE journal on selected areas in communications},
  volume={37},
  number={6},
  pages={1205--1221},
  year={2019},
  publisher={IEEE}
}

@article{yu2021toward,
  title={Toward resource-efficient federated learning in mobile edge computing},
  author={Yu, Rong and Li, Peichun},
  journal={Ieee Network},
  volume={35},
  number={1},
  pages={148--155},
  year={2021},
  publisher={IEEE}
}

@article{pfitzner2021federated,
  title={Federated learning in a medical context: a systematic literature review},
  author={Pfitzner, Bjarne and Steckhan, Nico and Arnrich, Bert},
  journal={ACM Transactions on Internet Technology (TOIT)},
  year={2021},
  publisher={ACM New York, NY}
}

@inproceedings{cho2024heterogeneous,
  title={Heterogeneous lora for federated fine-tuning of on-device foundation models},
  author={Cho, Yae Jee and Liu, Luyang and Xu, Zheng and Fahrezi, Aldi and Joshi, Gauri},
  booktitle={EMNLP},
  year={2024}
}

@article{bai2024federated,
  title={Federated fine-tuning of large language models under heterogeneous tasks and client resources},
  author={Bai, Jiamu and Chen, Daoyuan and Qian, Bingchen and Yao, Liuyi and Li, Yaliang},
  booktitle=NeurIPS,
  year={2024}
}

@article{yi2023pfedlora,
  title={pFedLoRA: Model-heterogeneous personalized federated learning with LoRA tuning},
  author={Yi, Liping and Yu, Han and Wang, Gang and Liu, Xiaoguang and Li, Xiaoxiao},
  journal={arXiv preprint arXiv:2310.13283},
  year={2023}
}

@misc{bai2025qwen25vltechnicalreport,
      title={Qwen2.5-VL Technical Report}, 
      author={Shuai Bai and Keqin Chen and Xuejing Liu and Jialin Wang and Wenbin Ge and Sibo Song and Kai Dang and Peng Wang and Shijie Wang and Jun Tang and Humen Zhong and Yuanzhi Zhu and Mingkun Yang and Zhaohai Li and Jianqiang Wan and Pengfei Wang and Wei Ding and Zheren Fu and Yiheng Xu and Jiabo Ye and Xi Zhang and Tianbao Xie and Zesen Cheng and Hang Zhang and Zhibo Yang and Haiyang Xu and Junyang Lin},
      year={2025},
      eprint={2502.13923},
      archivePrefix={arXiv},
      primaryClass={cs.CV},
      url={https://arxiv.org/abs/2502.13923}, 
}

@inproceedings{geva2021transformer,
  title={Transformer feed-forward layers are key-value memories},
  author={Geva, Mor and Schuster, Roei and Berant, Jonathan and Levy, Omer},
  booktitle={EMNLP},
  year={2021}
}

@inproceedings{mcmahan2017communication,
  title={Communication-efficient learning of deep networks from decentralized data},
  author={McMahan, Brendan and Moore, Eider and Ramage, Daniel and Hampson, Seth and y Arcas, Blaise Aguera},
  booktitle={Artificial intelligence and statistics},
  pages={1273--1282},
  year={2017},
  organization={Pmlr}
}

@inproceedings{kornblith2019similarity,
  title={Similarity of neural network representations revisited},
  author={Kornblith, Simon and Norouzi, Mohammad and Lee, Honglak and Hinton, Geoffrey},
  booktitle=ICML,
  year={2019},
  organization={PMlR}
}

@article{eckart1936approximation,
  title={The approximation of one matrix by another of lower rank},
  author={Eckart, Carl and Young, Gale},
  journal={Psychometrika},
  volume={1},
  number={3},
  pages={211--218},
  year={1936},
  publisher={Springer-Verlag}
}

@article{mirsky1960symmetric,
  title={Symmetric gauge functions and unitarily invariant norms},
  author={Mirsky, Leon},
  journal={The quarterly journal of mathematics},
  volume={11},
  number={1},
  pages={50--59},
  year={1960},
  publisher={Oxford University Press}
}

@inproceedings{jia2022visual,
  title={Visual prompt tuning},
  author={Jia, Menglin and Tang, Luming and Chen, Bor-Chun and Cardie, Claire and Belongie, Serge and Hariharan, Bharath and Lim, Ser-Nam},
  booktitle=ECCV,
  year={2022},
}

@inproceedings{li2024vision,
  title={Vision-language model fine-tuning via simple parameter-efficient modification},
  author={Li, Ming and Zhong, Jike and Li, Chenxin and Li, Liuzhuozheng and Lin, Nie and Sugiyama, Masashi},
  booktitle={EMNLP},
  year={2024}
}

@inproceedings{karimireddy2020scaffold,
  title={Scaffold: Stochastic controlled averaging for federated learning},
  author={Karimireddy, Sai Praneeth and Kale, Satyen and Mohri, Mehryar and Reddi, Sashank and Stich, Sebastian and Suresh, Ananda Theertha},
  booktitle=ICML,
  year={2020},
  organization={PMLR}
}

@article{li2020federated,
  title={Federated optimization in heterogeneous networks},
  author={Li, Tian and Sahu, Anit Kumar and Zaheer, Manzil and Sanjabi, Maziar and Talwalkar, Ameet and Smith, Virginia},
  journal={Proceedings of Machine learning and systems},
  volume={2},
  pages={429--450},
  year={2020}
}

@article{zhang2026coupled,
  title={Coupled tensor train decomposition in federated learning},
  author={Zhang, Xiangtao and Kofidis, Eleftherios and Wu, Ruituo and Zhu, Ce and Zhang, Le and Liu, Yipeng},
  journal=PR,
  year={2026},
  publisher={Elsevier}
}

@inproceedings{zhang2025subspace,
  title={Subspace constraint and contribution estimation for heterogeneous federated learning},
  author={Zhang, Xiangtao and Li, Sheng and Li, Ao and Liu, Yipeng and Zhang, Fan and Zhu, Ce and Zhang, Le},
  booktitle=CVPR,
  year={2025},
  organization={IEEE}
}

@inproceedings{
  zhang2026geometryaware,
  title={Geometry-Aware Subspace Perturbation for Heterogeneous Federated Learning},
  author={Xiangtao Zhang and Hailong Yan and Obed Irihose and Joey Tianyi Zhou and Chee Seng Chan and Ce Zhu and Le Zhang},
  booktitle=NeurIPS,
  year={2026}
}
